\pdfoutput=1
\documentclass[10pt,twocolumn,letterpaper]{article}

\usepackage[pagenumbers]{cvpr}

\usepackage{amsmath}
\usepackage{amssymb}
\usepackage{booktabs}
\usepackage{multirow}
\usepackage{graphicx}
\usepackage{tikz}
\usepackage{xcolor}
\usepackage{xspace}
\usepackage{pifont}
\usepackage{colortbl}
\definecolor{darkgreen}{RGB}{0,100,0}
\definecolor{darkred}{RGB}{140,0,0}

\newcommand{\parag}[1]{\vspace{0.2em}\noindent\textbf{#1}}

\newcommand{\bc}{\mathbf{c}}

\newcommand{\bx}{\mathbf{x}}

\newcommand{\acron}{{\it CountField}\xspace}

\usepackage{tabularx}

\definecolor{cvprblue}{rgb}{0.21,0.49,0.74}
\usepackage[pagebackref,breaklinks,colorlinks,allcolors=cvprblue]{hyperref}

\def\confName{CVPR}
\def\confYear{2027}

\title{
    CountField: Counting Occluded Objects via 3D Density Field
}

\author{
Corentin Dumery$^{1}$\hspace{0.5em}%
Peiyu Liu$^{1}$\hspace{0.5em}%
Aoxiang Fan$^{1}$\hspace{0.5em}%
Niki Amini-Naieni$^{2}$\hspace{0.5em}%
Oliver Heinimann$^{1}$\hspace{0.5em}%
Pascal Fua$^{1}$\\[0.4em]
$^{1}$EPFL \qquad $^{2}$University of Oxford
}

\begin{document}
\maketitle

\begin{abstract}
Most visual counting methods assume that every object is at least partially visible. This is not true for objects stored in bulk, which are packed into containers or piled into stacks so that most of them are hidden. We introduce a feed-forward method that can count such objects from even a single image, without knowing {\it a priori} the volume of an individual object. We reformulate counting as the estimation of a 3D density field, expressed in objects per unit volume, whose integral is the total count. We supervise this field directly in 3D, producing an interpretable estimate of where objects lie. When additional views or object exemplars are available, they can be used to refine the prediction. Trained only on physically simulated scenes, our approach generalizes to real images and unseen object categories. It outperforms the previous 3D counting method, a feed-forward variant of it, state-of-the-art vision-language models, and human annotators, while being faster and requiring far fewer views.
\end{abstract}

\section{Introduction}
\label{sec:intro}

Visual object counting is a long-standing problem in computer vision~\cite{Lempitsky10,Arteta14}, with applications in inventory monitoring~\cite{Farago26}, calorie estimation~\cite{liang2017computer}, and manufacturing~\cite{Dumery26a}. When objects number in the hundreds or thousands, manual counting is slow and error-prone, making automation necessary. 
However, most existing methods require each object to be at least partially visible. This is restrictive for bulk storage, where many objects are packed into containers or piled into stacks: only those at the top can be seen, while those underneath are completely hidden. This issue has been largely ignored by previous methods and counting datasets~\cite{Ranjan21,Mondal25}. The few methods that attempt to infer the presence of occluded objects make strong assumptions that limit their applicability. For example, the approach of~\cite{Jenkins23} assumes a closed set of product classes, each with a known volume, inside a full vending machine. More recently, vision-language models (VLMs) have been used to count potentially occluded objects, but they rely on strong structural priors, such as boxes on a regular grid~\cite{Arib25,Rim26}. 

\begingroup
\newcommand{\teaserimage}[2]{%
  \begin{tikzpicture}
    \node[anchor=south west,inner sep=0] (im) at (0,0)
      {\includegraphics[width=\linewidth]{images/teaser/#1.png}};
    \begin{scope}[x={(im.south east)},y={(im.north west)}]
      \clip (0,0) rectangle (1,1);
      #2
    \end{scope}
  \end{tikzpicture}%
}
\newcommand{\teaseroverlay}[2]{%
  \begin{tikzpicture}
    \node[anchor=south west,inner sep=0] (rgb) at (0,0)
      {\includegraphics[width=\linewidth]{images/teaser/#1_rgb_#2.png}};
    \node[anchor=south west,inner sep=0] at (rgb.south west)
      {\includegraphics[width=\linewidth]{images/teaser/#1_density_#2.png}};
  \end{tikzpicture}%
}
\newcommand{\teasertile}[1]{%
  \begin{minipage}{\dimexpr.5\linewidth-.5pt\relax}#1\end{minipage}%
}
\newcommand{\teasergrid}[4]{%
  \begin{tikzpicture}[baseline=(current bounding box.center)]
    \node[anchor=south west,inner sep=0] (bl) at (0,0) {\teasertile{#3}};
    \node[anchor=south west,inner sep=0] at ([xshift=1pt]bl.south east) {\teasertile{#4}};
    \node[anchor=south west,inner sep=0] (tl) at ([yshift=1pt]bl.north west) {\teasertile{#1}};
    \node[anchor=south west,inner sep=0] at ([xshift=1pt]tl.south east) {\teasertile{#2}};
  \end{tikzpicture}%
}
\newcommand{\teaserpanel}[3]{%
  \begin{minipage}[c]{\dimexpr.5\linewidth-1pt\relax}
    \centering #1\par\vspace{#3}
    {\small\ensuremath{#2}}
  \end{minipage}%
}
\newcommand{\teaserrow}[5]{%
  \noindent\teaserpanel{#1}{#3}{#5}%
  \hspace{2pt}%
  \teaserpanel{#2}{#4}{#5}\par%
}
\newcommand{\teaserCornRGBa}{\teaserimage{one_view_one_exemplar/corn_rgb_0}{\draw[draw=yellow,line width=.7pt] (0.619662,0.549469) rectangle (0.660577,0.509450);}}
\newcommand{\teaserCornGT}{N_{\mathrm{gt}}=680}
\newcommand{\teaserCornPred}{N_{\mathrm{pred}}=722}
\newcommand{\teaserGumsFiveRGBa}{\teaserimage{one_view_no_exemplar/gums5_rgb_0}{}}
\newcommand{\teaserGumsFiveGT}{N_{\mathrm{gt}}=185}
\newcommand{\teaserGumsFivePred}{N_{\mathrm{pred}}=181}
\newcommand{\teaserPongRGBa}{\teaserimage{four_views_two_exemplars/pong_rgb_0}{\draw[draw=yellow,line width=.7pt] (0.123835,0.615067) rectangle (0.371846,0.365417);\draw[draw=yellow,line width=.7pt] (0.401617,0.406659) rectangle (0.656331,0.161667);}}
\newcommand{\teaserPongRGBb}{\teaserimage{four_views_two_exemplars/pong_rgb_1}{}}
\newcommand{\teaserPongRGBc}{\teaserimage{four_views_two_exemplars/pong_rgb_2}{}}
\newcommand{\teaserPongRGBd}{\teaserimage{four_views_two_exemplars/pong_rgb_3}{}}
\newcommand{\teaserPongGT}{N_{\mathrm{gt}}=19}
\newcommand{\teaserPongPred}{N_{\mathrm{pred}}=18}

\begin{figure}[!t]
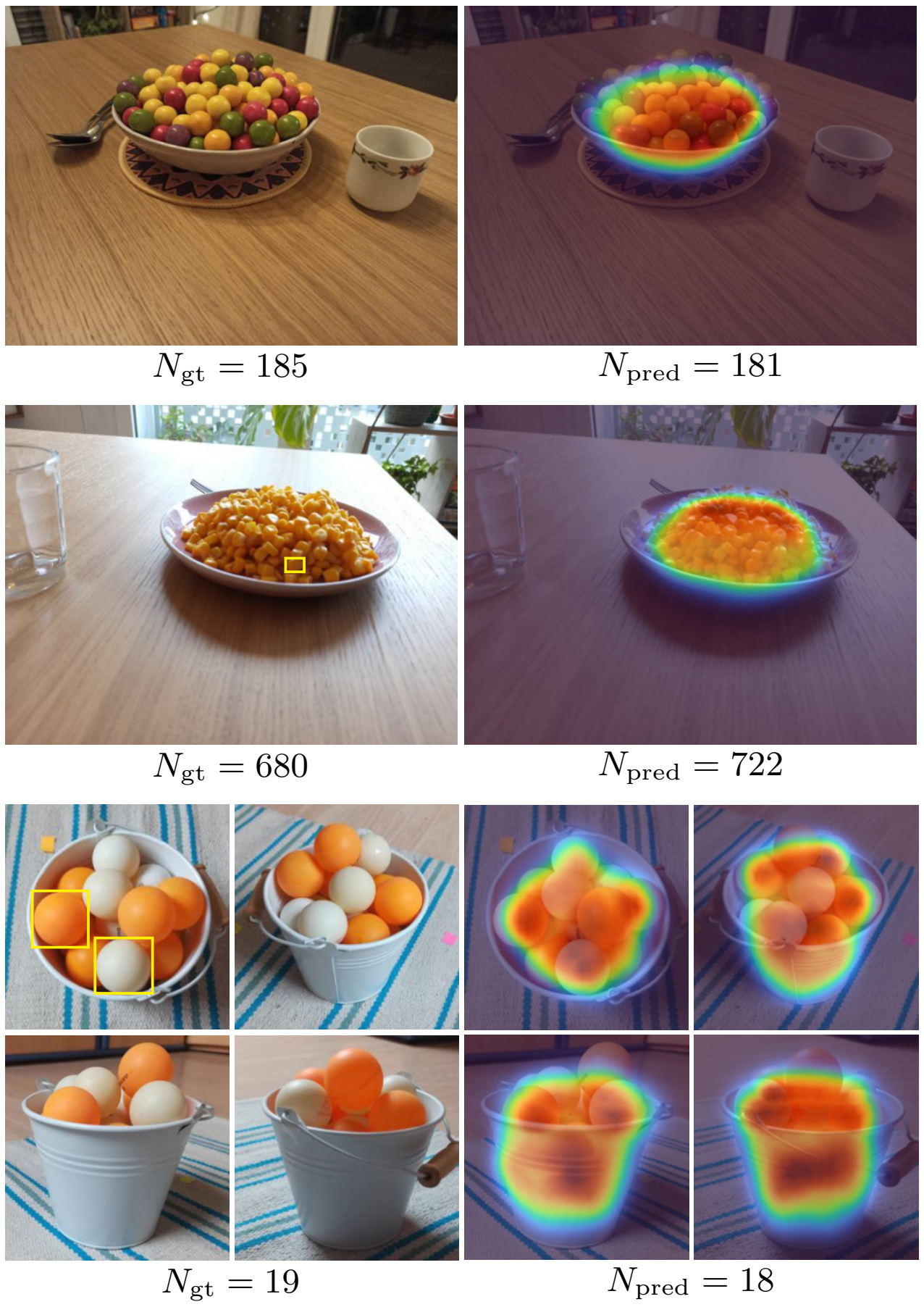

\centering
\teaserrow{\teaserGumsFiveRGBa}{\teaseroverlay{one_view_no_exemplar/gums5}{0}}{\teaserGumsFiveGT}{\teaserGumsFivePred}{-4pt}
\vspace{4pt}
\teaserrow{\teaserCornRGBa}{\teaseroverlay{one_view_one_exemplar/corn}{0}}{\teaserCornGT}{\teaserCornPred}{-4pt}
\vspace{4pt}
\teaserrow{\teasergrid{\teaserPongRGBa}{\teaserPongRGBb}{\teaserPongRGBc}{\teaserPongRGBd}}%
  {\teasergrid{\teaseroverlay{four_views_two_exemplars/pong}{0}}{\teaseroverlay{four_views_two_exemplars/pong}{1}}{\teaseroverlay{four_views_two_exemplars/pong}{2}}{\teaseroverlay{four_views_two_exemplars/pong}{3}}}%
  {\teaserPongGT}{\teaserPongPred}{1pt}
\captionsetup{skip=3pt}
\caption{\textbf{CountField.} From as few as a single image, our method predicts the total count, including occluded objects. Optional additional views and exemplars (\textit{yellow}) refine the estimate.
}
\label{fig:teaser}
\end{figure}
\endgroup

Thus, these approaches are confined to very specific settings. 3DC~\cite{Dumery25b} considerably broadened their scope by building on the following observation: if enough objects are visible at the top of a stack, the fraction of its volume they occupy, or {\it occupancy ratio}, can be inferred from one or more top views of the stack, even when many more objects are hidden. Hence, if the volume of the stack can also be estimated, which is often possible, the total count follows. While the concept is sound, 3DC suffers from severe practical limitations. It assumes a uniform object density within the stack, it requires the volume of a single object to be known at least approximately, and it measures the volume of the stack from a 3D reconstruction that requires dozens of images and stack masks in every view.

In this paper, we introduce \acron, a feed-forward method that counts all objects in a stack, including fully occluded ones, without any of these assumptions. It operates from at least a single image and requires no prior knowledge of the individual objects' volume. When additional views or object exemplars are available, \acron uses them to refine its prediction.
Where 3DC estimates the occupancy ratio, stack volume, and object volume separately, \acron directly predicts a 3D density field expressed in objects per unit volume. The total count is obtained by integrating this field, so that none of these quantities need be measured. We supervise the field's spatial distribution and magnitude separately, learning both where object mass lies and its total amount.

Since hidden objects cannot be annotated in real images, we train \acron on the $120{,}000$-scene training split of our synthetic dataset, comprising $600{,}000$ images with complete 3D annotations. The trained model generalizes to real images and to object categories unseen during training. \acron outperforms 3DC~\cite{Dumery25b}, state-of-the-art VLMs~\cite{anthropic2026opus55,team2026gemma,bai2025qwen3}, and human annotators, while being faster and able to operate given as few as a single view. In short, our contributions are:

\begin{itemize} 
    \item We draw inspiration from previous 2D counting methods that regressed density heatmaps in pixel space, and reformulate the task of visual object counting as the estimation of a 3D density field that includes hidden instances and is expressed in objects-per-unit-volume.
    \item We propose \acron, the first 3D object counting method that requires no prior-knowledge on the shape of the object and can count occluded objects from as little as a single view.
    \item We build a photorealistic large-scale synthetic dataset with $132{,}000$ physically simulated scenes that can be used to train and evaluate stack counting models.
\end{itemize}

\noindent We deliver state-of-the-art performance on real and synthetic data, outperforming dedicated counting methods, state-of-the-art VLMs, and human annotators in both counting accuracy and speed. Our predictions further  improve when given additional views or exemplars, and provide interpretable 3D density visualizations.

\section{Related Work}
\label{sec:related}

\begin{figure*}[t]
  \centering
  \includegraphics[width=\textwidth]{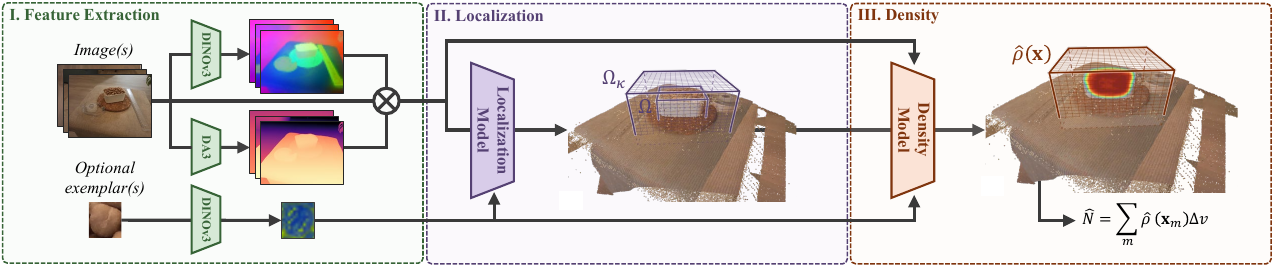}
  \captionsetup{skip=3pt}
  \caption{\textbf{CountField pipeline.}
  Inputs are encoded to extract 2D and 3D features, then processed by a localization model to predict a 3D region of interest. This volume is discretized into a voxel grid, where a density model predicts the field $\hat{\rho}$, whose integral is the count $\hat{N}$.
  }
  \label{fig:pipeline}
\end{figure*}

\parag{Visual Counting.}
Since the first learning-based approaches~\cite{Lempitsky10,Arteta14,Arteta16}, many specialized methods have been proposed to count cells~\cite{Phelan97,Flaccavento11,Xie18b,Huang20,Guo21a}, cars~\cite{Mundhenk16}, fish~\cite{Kay22}, construction components~\cite{Farago26}, or moving objects in videos~\cite{AminiNaieni26a}. More recently, counting has been combined with natural language for referring expression counting (REC)~\cite{Dai24,Wang25,Triaridis26} and visual question answering (VQA)~\cite{Zhang18,Zou26}.
To generalize to object classes unseen during training, a common strategy is to provide \textit{object exemplars} as input~\cite{Lu18,Nguyen22a,DJukic23}, that is, bounding boxes that identify individual instances in the image. Many methods then rely on object detection to find and count image regions similar to these exemplars~\cite{Jiang23,Pelhan24a,Pelhan24,Pelhan26}. Recent works automate exemplar selection~\cite{Xu23d,Liu25}, or specify the class with negative exemplars~\cite{Huang26a,AminiNaieni26} or text prompts~\cite{AminiNaieni23,AminiNaieni24}.

\parag{Density-Based Counting.}
When objects are numerous and small, detecting them individually becomes unreliable. Many methods instead regress a density map whose integral over any image region yields the number of objects it contains~\cite{Lempitsky10,Yang21f,Shi22a,Liu22}. This approach has been particularly popular for crowd counting~\cite{Zhang15c,Zhang16c,Ranjan18,Sindagi17,Sindagi19a,Shi19b,Wang19a,Liu19a,Sindagi19,Sindagi20b,Zhang25,Xu19a,Cheng19a,Liu19d}, where density maps are built from dot annotations, a construction that can itself be learned adaptively~\cite{Wan19b}. Alternatively, large numbers of objects can be enumerated sequentially with a chain-of-look strategy~\cite{Bhyri26}. Multi-view crowd counting methods~\cite{Zhang20b,Zhang22e} fuse several views to estimate the density of people on a ground plane. In all these cases, however, the density is defined over the image or over a ground plane and only accounts for objects that are visible in at least one view. By contrast, our density field is defined over the 3D space in which the objects lie, which lets it count completely hidden objects.

\parag{Handling Occlusions.}
While the methods discussed above mostly ignore occlusions, a few have explicitly sought to handle them.
In~\cite{Arib25,pothiraj2025capture}, a model infers the total object count by extrapolating a regular spatial pattern, such as a grid, from a partially masked image. However, this relies on highly structured object arrangements and image masking, rather than addressing real-world occlusions. 
VLMs have also been used to count cardboard boxes stacked on a regular 3D grid~\cite{Rim26}, where the presence of a box implies that of the boxes supporting it. In~\cite{Nie26}, a remote-sensing image is given as input to help the VLM reason in space. These methods all rely on strong structural priors that do not hold in general settings such as in \cref{fig:teaser}.

Like \acron, the method of~\cite{Jenkins23} exploits 3D information to infer the total count. It uses LiDAR to measure depth inside vending machines and estimates the number of instances of each product.
However, it relies on the strong assumptions that the objects belong to a closed set of classes with known sizes, such as \textit{20-ounce bottle}, and that the vending machine is full. 

Our approach builds on an insight first proposed in 3DC~\cite{Dumery25b}: counting stacked objects can be achieved by estimating the occupancy ratio from top views of the stack. However, 3DC requires the volume of single objects to be known, at least approximately, along with stack masks and dozens of views to reconstruct the stack and measure its volume. This limits its practicality and prevents it from generalizing to new objects of unknown volume. In contrast, \acron needs neither object volume nor stack masks. It predicts a 3D density field from as little as a single image and can exploit additional views and exemplars when they are available.

\parag{Synthetic Training Data.} 
All supervised learning-based methods require annotated training sets, which are difficult to come by. 
In widely used datasets such as FSC-147~\cite{Ranjan21} and OmniCount~\cite{Mondal25}, the annotations of partially-occluded objects are often incomplete and inconsistent. As a result, models trained and evaluated on such data are penalized for correctly counting partially visible objects. Thus, many researchers rely on image synthesis, either to generate training images that are ranked to provide auxiliary supervision~\cite{DAlessandro23,DAlessandro25} or to create positive and negative samples~\cite{DAlessandro25a}.
In this work, we develop a dedicated data generator by extending the pipeline of~\cite{Dumery26b}, which uses physics-based simulation to generate scenes of objects dropped onto a plane while ensuring that all labeled objects remain sufficiently visible. We add containers, increase the number of objects, and keep fully occluded ones, yielding multi-view scenes of filled containers whose annotations include hidden objects. We show that networks trained on this synthetic data generalize well to real images, benefiting from the scale and photorealism of the generated data.

\section{Method}
\label{sec:method}

Given one or more images of a stack and, optionally, exemplars of the object to count, \acron returns the total number $\hat{N}$ of objects, including fully hidden ones, without initially knowing their volume or geometry, and without camera calibration or segmentation masks. Each stack is seen in $K \geq 1$ RGB images $\mathcal{I} = \{I_k\}_{k=1}^{K}$, with $I_k \in \mathbb{R}^{H \times W \times 3}$. Our approach is predicated on the observation that, although the exact arrangement of hidden objects inside the stack cannot be faithfully recovered, their presence and density can still be approximately inferred from the size, shape, and locations of the visible instances. We therefore do not regress $\hat{N}$ directly, but predict a 3D density field of the objects whose integral over space is the count.

\subsection{Overview}
\label{sec:overview}

As shown in \cref{fig:pipeline}, \acron first lifts the input images to 3D using Depth Anything 3 (DA3)~\cite{Lin25}, which provides camera parameters and per-pixel 3D coordinates, and extracts per-pixel semantic features using DINOv3~\cite{Simeoni25}. From these and from optional object exemplars, a localization model predicts a 3D region-of-interest (ROI) $\Omega$ that encloses all objects, whether visible or hidden. 
This region is dilated and discretized into a voxel grid, and processed by a density model that predicts a density for each voxel, expressed in objects per unit volume. This 3D density field can then be integrated over $\Omega$ to retrieve the total count $\hat{N}$.

\parag{Assumptions. } Our approach is predicated on the assumption that the distribution of unobserved instances can be inferred from  the instances that can be seen, along with contextual information such as the presence of a container and its surroundings. 
Thus, \acron requires that at least a small fraction of the objects be directly visible, without being obstructed by packaging.
The container, if present, is not modeled explicitly and is treated as scene context.
As in previous works~\cite{Dumery25b,Jenkins23}, we further assume that all objects to be counted are approximately identical and only have small variations in shape and size. Unlike earlier approaches, we assume no prior knowledge about the objects, so as to generalize to new objects from images alone.

\parag{Training.} Under these assumptions, our models are trained on the large-scale synthetic dataset described in~\cref{sec:dataset}. It features annotations for the 3D position of all objects, hidden or not, which allows us to define the ground-truth density field described in the following section.

\begin{figure*}[t]
  \centering
  \begin{minipage}[t]{0.48\textwidth}
    \centering
    \includegraphics[width=\linewidth]{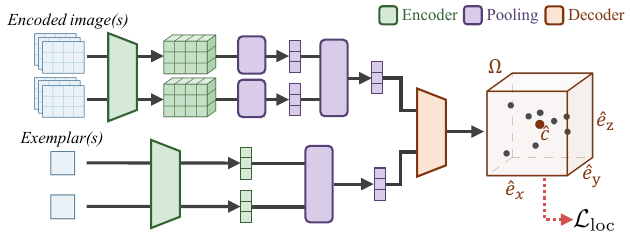}
    \par\small (a) Localization model
  \end{minipage}\hfill
  \begin{tikzpicture}[baseline=0pt]
    \draw[dashed, line width=0.4pt] (0,0) -- (0,0.18\textwidth);
  \end{tikzpicture}\hfill
  \begin{minipage}[t]{0.48\textwidth}
    \centering
    \includegraphics[width=\linewidth]{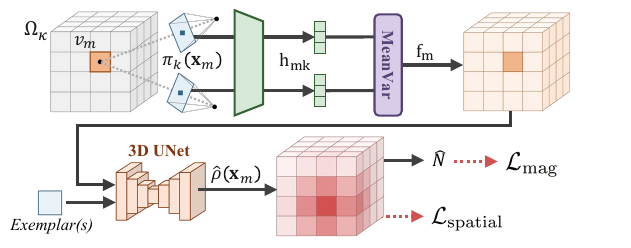}
    \par\small (b) Density model
  \end{minipage}
  \vspace{-0.75em}
  \caption{\textbf{Model architectures.} (a) The localization model pools a variable number of image features across views, combines the resulting scene descriptor with an exemplar descriptor, and predicts the ROI center $\hat{\bc}_\Omega$ and extents $\hat{\mathbf{e}}$. (b) Subdividing this ROI into voxels $v_m$, the density model projects voxel centers $\bx_m$ into the input views and aggregates their features. A 3D U-Net conditioned on exemplars predicts the density field, which is then integrated to obtain the total count $\hat{N}$.
  }
  \label{fig:models}
\end{figure*}
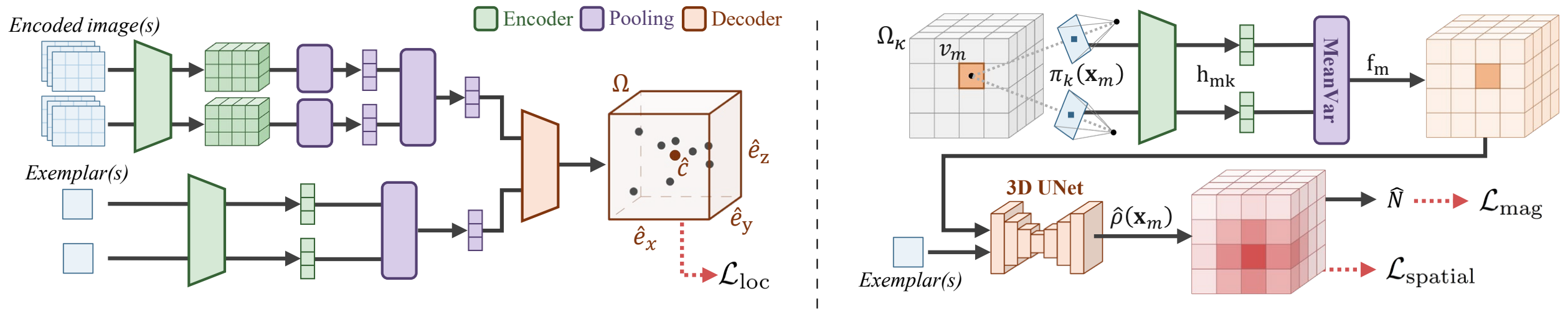

\subsection{3D Object Density Field}
\label{sec:field}

Let $\mathcal{O} = \{o_1, o_2, \ldots, o_{N}\}$ be the set of $N$ objects we are trying to count.
We define the \emph{object density field} $\rho : \mathbb{R}^3 \to \mathbb{R}_{\ge 0}$ to be the sum of 3D isotropic Gaussians centered at the center of mass $p_i = (x_i, y_i, z_i)$ of each object $o_i$. We write 
\begin{equation}
  \rho(\mathbf{x}) \;=\; \sum_{i=1}^{N}
  \mathcal{N}\!\left(\mathbf{x}; p_i, \sigma^2 \mathbf{I}_3\right) \; ,
  \label{eq:density}
\end{equation}
where $\rho(\mathbf{x})$ is a density expressed in objects per unit volume, and $\sigma$ controls the spatial spread of the Gaussians. Since each one integrates to one, the count can be recovered exactly by integrating $\rho$, yielding
\begin{equation}
  N \;=\; \int_{\mathbb{R}^3} \rho(\mathbf{x})\, d\mathbf{x} \; .
  \label{eq:integral}
\end{equation}
Thus, if one can provide an estimate $\hat{\rho}$ of $\rho$, we can compute $\hat{N}$ by integration. In this scenario, the task of the \acron model becomes regressing $\hat{\rho}$ along with a 3D volume within which the integration needs to be performed. In the seminal work of~\cite{Lempitsky10}, the density was defined over a 2D image. Here, $\hat{\rho}$ is defined over the 3D space where the objects reside and does not depend on any object appearing in any view. This enables us to infer hidden objects, and makes the final prediction interpretable.

In practice, $\rho$ is approximately zero far from the objects. Thus, we only need to estimate $\hat{\rho}$ within a bounding box $\Omega \subset \mathbb{R}^3$ expected to contain all the objects of interest and their support. To integrate over $\Omega$, we divide it into a 3D voxel grid $\mathcal{V} = \{v_m\}_{m=1}^{M}$ with 3D centers $\{\bx_m\}_{m=1}^{M}$ and equal cell volume $\Delta v$. The value assigned to cell $v_m$ is the mean density $\rho_{m} = \frac{1}{\Delta v}\int_{v_m} \rho(\bx)\, d\bx$, which is separable for isotropic Gaussians and cheap to compute.
This discretization conserves mass at any resolution and $\sigma$, so if $\Omega$ holds nearly all the Gaussian support (supp.~\cref{sup:mass}), we have
\begin{equation}
 \sum_{m} \rho_{m} \Delta v = \int_{{\Omega}} \rho(\bx)\, d\bx \;\approx\; N \; .
  \label{eq:discrete}
\end{equation}
The \acron network predicts $\Omega$, which we discretize into cells, and then $\hat{\rho}(\bx_m)$ for each cell.   $\hat{N}$ is estimated as $\sum_m \hat{\rho}(\bx_m)\,\Delta v$. 
{Since DA3 reconstructs each scene at an arbitrary scale, $\sigma$ cannot be an absolute length. We therefore set $\sigma = \alpha\,\lVert \mathbf{r} \rVert$, where $\mathbf{r}$ holds the predicted half-extents of the bounding box of the object centers, and use $\alpha = 0.04$ with a grid of $M = 32^3$ voxels. Both values were selected on the validation set, and the sweep is reported in the supplementary \cref{sup:hyperparameters}.}

\subsection{CountField Model}\label{sec:model}

\parag{Feature Extraction.}
Each pixel $(i,j)$ of the input images $\mathcal{I}$ holds a color $\bc_{ij} = (r,g,b)$. We apply DA3~\cite{Lin25} to compute per-view camera parameters and per-pixel 3D coordinates $\bx_{ij} = (x, y, z)$, and extract $D$-dimensional semantic features $\mathbf{f}_{ij}$ with a DINOv3~\cite{Simeoni25} encoder, which we keep frozen since we train exclusively on synthetic data. Each pixel thus holds a vector $(\bc_{ij}, \bx_{ij}, \mathbf{f}_{ij}) \in \mathbb{R}^{3+3+D}$.

The optional exemplars are bounding boxes around single instances of the target object in any input view. Each exemplar's appearance is encoded with the same DINOv3 encoder and pooled, then concatenated with its position and relative size, producing an object descriptor $\mathbf{f}_e$ that captures the object's size and shape.

\parag{Localization Model.}
From the encoded images $\mathcal{I}$ and exemplars $\mathbf{f}_e$, the localization model predicts the ROI $\Omega$ of \cref{sec:field} as the bounding box of all object positions $\mathcal{P}=\{p_1, \ldots, p_N\}$, as illustrated in \cref{fig:models}(a).

The localization model relies on a Deep Sets~\cite{Zaheer17} architecture, using shared encoders and permutation-invariant pooling to accommodate variable numbers of views and exemplars. For each image patch, a shared two-layer MLP fuses its appearance and  geometric features. Attention and max pooling aggregate these embeddings first within each view and then across views, producing a descriptor with fixed dimensionality. In parallel, the exemplar embeddings are pooled into a fixed-dimensional descriptor. The two descriptors are concatenated and passed to a final MLP, which predicts the ROI center $\hat{\bc}_\Omega$, per-axis extents $\hat{\mathbf{e}} = (\hat{e}_x, \hat{e}_y, \hat{e}_z)$, and gravity $\hat{\mathbf{g}}$, which sets the vertical box axis.
To ensure that the integration volume also contains the Gaussian support of all objects, we grow each extent by $\kappa\sigma$, with $\kappa = 4$ and $\sigma$ computed from the predicted extents. We discretize $\Omega_\kappa$ into $M$ voxels for the density model.

\parag{Density model.}
Given the 3D positions $\{\bx_m\}_{m=1}^{M}$ as input and the encoded images $\mathcal{I}$, the density model is tasked with regressing $\hat{\rho}$. It first assigns an initial feature vector $\mathbf{f}_m$ to each voxel, and then decodes these features into voxel-aligned density values $\hat\rho(\bx_m)$, as illustrated in \cref{fig:models}(b). To build the features $\mathbf{f}_m$  assigned to a voxel, we project its center $\bx_m$ into each input image. For a given view $I_k$ where $\bx_m$ lands on pixel $(i,j) = \pi_k(\bx_m)$, the quantities $(\bc_{ij}, \bx_{ij}, \mathbf{f}_{ij})$ stored at that pixel are encoded by a convolutional model into a per-view embedding $\mathbf{h}_{mk}$.
To distinguish free space from occluded regions, we also compare the voxel's depth with the observed surface in each view, $\delta_{mk} = d_k(\bx_m) - D_k\big(\pi_k(\bx_m)\big)$, where $d_k(\bx_m)$ is the camera-space depth of the voxel center and $D_k$ is the DA3 depth
map~\cite{Lin25} of view $k$.
Both are pooled across all $K$ views into the voxel descriptor
\begin{equation}
  \mathbf{f}_m = \operatorname{MeanVar}\big(\{[\mathbf{h}_{mk} \,;\, \delta_{mk}]\}_{k=1}^{K}\big),
\end{equation}
where $\operatorname{MeanVar}$ concatenates the element-wise mean and variance of its inputs.

The resulting feature volume is processed by a three-level 3D U-Net~\cite{Cicek16} with skip connections and channel widths of 32, 64, and 128. The optional exemplars condition the bottleneck and decoder through FiLM modulation~\cite{Perez18}.
A final $1\times1\times1$ convolution predicts the per-voxel density $\hat{\rho}(\bx_m)$, and the total count is obtained by integrating this density over the voxel grid, as in \cref{eq:discrete}.

\begingroup
\newcommand{\syntheticpanel}[2]{%
  \vbox{%
    \hsize=\dimexpr(\textwidth-12pt)/7\relax
    \offinterlineskip
    \hbox{\includegraphics[width=\hsize]{images/synthetic_dataset/#1/cam_000.jpg}}%
    \vskip2pt
    \hbox{\includegraphics[width=\hsize]{images/synthetic_dataset/#1/cam_002.jpg}}%
    \vskip2pt
    \hbox to \hsize{\hfil\small $N_{\mathrm{GT}}=#2$\hfil}%
  }%
}
\begin{figure*}[t]
  \centering
  \hbox to \textwidth{%
  \syntheticpanel{train/D2_scene_25408}{2011}%
  \hskip2pt%
  \syntheticpanel{test/D3_scene_1311}{575}%
  \hskip2pt%
  \syntheticpanel{test/D1_scene_1581}{390}%
  \hskip2pt%
  \syntheticpanel{train/D2_scene_34847}{1703}%
  \hskip2pt%
  \syntheticpanel{train/D3_scene_18971}{264}%
  \hskip2pt%
  \syntheticpanel{train/D1_scene_10428}{15}%
  \hskip2pt%
  \syntheticpanel{val/D1_scene_1077}{587}%
  }%
  \captionsetup{skip=3pt}
  \caption{\textbf{The CountField dataset.} It contains $132{,}000$ synthetic scenes of varying complexity and occlusion, each with five views.}
  \label{fig:synthetic_dataset}
\end{figure*}
\endgroup

\subsection{Model supervision}\label{sec:supervision}
We {train for 10 epochs and} begin with a warmup phase of 4,000 steps in which only the localization model is trained.
We supervise the predicted ROI center $\hat{\bc}_\Omega$ with an L1 loss, its extents $\hat{\mathbf{e}}$ with a pinball loss, and $\hat{\mathbf{g}}$ with a cosine loss
\begin{equation}
\mathcal{L}_{\mathrm{loc}}
=
\lambda_c
\|\hat{\bc}_\Omega-\bc_\Omega\|_1
+ \lambda_e \|\ell_{\tau}(\mathbf{e}-\hat{\mathbf{e}})\|_1
+ \lambda_g (1-\hat{\mathbf{g}}^{\top}\mathbf{g}) ,
\label{eq:localization_loss}
\end{equation}
where $\bc_\Omega$ and $\mathbf{e}$ are the center and extents of the bounding box of the object centers $\mathcal{P}$ aligned with the true gravity $\mathbf{g}$, and $\ell_{\tau}(r)=\max(\tau r,(\tau-1)r)$ is the pinball loss, applied element-wise. We set $\tau=0.83$ on the validation set, penalizing underestimation more to encourage coverage.

After the warmup phase, we train the localization and density models jointly by minimizing the loss $\mathcal{L}$ written as
\begin{equation}
\lambda_{\mathrm{loc}}\mathcal{L}_{\mathrm{loc}}
+
\lambda_{\mathrm{spatial}}
D_{\mathrm{KL}}(q\|p)
+
\lambda_{\mathrm{mag}}
\left|\log\hat{N}-\log N\right| .
\end{equation}
The spatial term compares the normalized target and predicted fields via KL divergence, with $q_m=\rho_m/\sum_j\rho_j$ and $p_m=\hat{\rho}(\bx_m)/\sum_j\hat{\rho}(\bx_j)$, and thus supervises where object mass lies independently of its total amount, which the magnitude term supervises. We use the log-count to avoid over-emphasizing predictions for scenes with very large numbers of objects, and an $L1$ norm to increase robustness. We set $\lambda_c = \lambda_e = 1$, $\lambda_g = 0.1$, $\lambda_{\mathrm{loc}} = 0.3$, $\lambda_{\mathrm{spatial}} = 0.1$, and $\lambda_{\mathrm{mag}} = 1$. Optimization details are in supp.~\cref{sup:training-details}.

\section{CountField Dataset}\label{sec:dataset}

Annotated counting data is scarce, particularly with a ground-truth count that includes occluded objects. Prior work manually annotates images collected online~\cite{Ranjan21,Mondal25}, but this is not possible in our setting because the true count cannot be recovered without access to the physical scene.
We therefore turn to large-scale synthetic data. In order to generalize to real images, this data should be photorealistic, come with exact annotations, and scalable. 

To our knowledge, MixCount~\cite{Dumery26b} is the only existing counting dataset that meets these requirements. It features not only total counts $N$ but also the object centers $\mathcal{P} = \{p_1, p_2, \ldots, p_N\}$ needed to estimate a ground-truth density $\rho$ as described in \cref{sec:field}. Its pipeline combines captured 3D assets, physical simulation, randomized environments, and physically based rendering to produce photorealistic images with visual exemplars and image-space annotations. Before rendering, MixCount measures the visibility of each instance and removes those below a fixed threshold. This ensures that every annotated object is visible in the image, as standard counting benchmarks expect, but it also discards the hidden objects we aim to count.

Thus, to produce the $\rho$ values we need to train our network, we build upon MixCount's data generator and keep its asset sampling, materials, and rendering components, but replace its placement and visibility filtering stages with an iterative stack generation process. For each scene, we sample one object class and a container from the Digital Twin Catalog~\cite{Dong25}, or at random generate a pile without container. We repeatedly drop batches of $n\sim\mathcal{U}\{1,n_{\max}\}$ instances with small variations in size, and run physical simulation to naturally let them fall in the container. Filling stops after a random number of batches or when the stack reaches a delimiter placed above the container, producing stacks with varied counts and fill levels. Objects that fall outside the container are discarded, but unlike~\cite{Dumery26b}, we do not remove occluded objects. We record every retained object's 3D location and render the same scene from $K=5$ viewpoints sampled on a hemisphere. The resulting supervision is independent of which objects appear in a given image, enabling the model to learn the relationship between visible evidence and the full 3D distribution of objects. 

We generate $132{,}000$ scenes, split into $120{,}000$ for training and $6{,}000$ each for validation and testing, each with five RGB images (\cref{fig:synthetic_dataset}). As per~\cite{Dumery26b}, object assets are divided into categories and are disjoint across splits, such that no two similar objects can be found in different train-val-test splits. The filling process and dataset statistics are detailed in the supplementary.

During training, we use DA3 depth rather than the simulated one, so that training matches inference conditions. However, DA3 reconstructs the scene in its own coordinate frame, so the simulated object centers no longer align with the estimated geometry. We therefore estimate the similarity transform from simulation to DA3 frame with an Umeyama fit~\cite{Umeyama91} on the camera centers, and use it to map the object centers into DA3 coordinates. We then derive $\rho$ from the aligned object centers $\mathcal{P}$ as in~\cref{sec:field}.

\section{Experiments}
\label{sec:experiments}

We compare \acron to 3DC~\cite{Dumery25b}, to open-weight and proprietary VLMs~\cite{team2026gemma,anthropic2026opus55,bai2025qwen3}, and to human annotators. For a fair comparison, we also evaluate 3DC$^*$, a feed-forward re-implementation of 3DC that shares our backbone and training data. \acron outperforms all of them on real and synthetic data, from either one or five views (\cref{sec:quantitative}). We further show qualitative results (\cref{sec:qualitative}), ablate our design choices for counting and localization (\cref{sec:ablations}), and analyze the impact of input views, occlusion, and unseen objects (\cref{sec:limitations}).

\subsection{Experimental Setup}

\parag{Datasets.} We evaluate on the real test set released by 3DC~\cite{Dumery25b} and extended in~\cite{Dumery26a}, with manually checked counts (\textit{3DC-Real}), and on the synthetic test split (\textit{CountField-Synth}) of Section~\ref{sec:dataset}, which we did {\it not} use for training. We restrict it to 200 random scenes because VLM evaluation is costly, particularly for~\cite{anthropic2026opus55}, and report the full split in supp.~\cref{sup:full-test}.

\begingroup
\newcommand{\qualimage}[2]{%
  \begin{tikzpicture}
    \node[anchor=south west,inner sep=0] (im) at (0,0)
      {\includegraphics[width=\linewidth]{images/qualitative/#1.png}};
    \begin{scope}[x={(im.south east)},y={(im.north west)}]
      \clip (0,0) rectangle (1,1);
      #2
    \end{scope}
  \end{tikzpicture}%
}
\newcommand{\qualoverlay}[2]{%
  \begin{tikzpicture}
    \node[anchor=south west,inner sep=0] (rgb) at (0,0)
      {\includegraphics[width=\linewidth]{images/qualitative/#1/rgb_#2.png}};
    \node[anchor=south west,inner sep=0] at (rgb.south west)
      {\includegraphics[width=\linewidth]{images/qualitative/#1/density_#2.png}};
  \end{tikzpicture}%
}
\newcommand{\qualtile}[1]{%
  \begin{minipage}{\dimexpr.5\linewidth-.5pt\relax}#1\end{minipage}%
}
\newcommand{\qualgrid}[4]{%
  \begin{tikzpicture}[baseline=(current bounding box.south)]
    \node[anchor=south west,inner sep=0] (bl) at (0,0) {\qualtile{#3}};
    \node[anchor=south west,inner sep=0] at ([xshift=1pt]bl.south east) {\qualtile{#4}};
    \node[anchor=south west,inner sep=0] (tl) at ([yshift=1pt]bl.north west) {\qualtile{#1}};
    \node[anchor=south west,inner sep=0] at ([xshift=1pt]tl.south east) {\qualtile{#2}};
  \end{tikzpicture}%
}
\newcount\qualpanelindex
\qualpanelindex=0
\newcommand{\qualvisual}[2]{%
  \begin{tikzpicture}[baseline=0pt]
    \node[inner sep=0,outer sep=0,anchor=south west] (visual) at (0,0)
      {\raisebox{\depth}{\resizebox*{\linewidth}{.75\linewidth}{#1}}};
    \ifnum\qualpanelindex=1
      \node[overlay,rotate=90,font=\small\bfseries,inner sep=0]
        at ([xshift=-5.5pt]visual.west) {#2};
    \fi
  \end{tikzpicture}%
}
\newcommand{\qualpanel}[5]{%
  \advance\qualpanelindex by 1
  \begin{minipage}[t]{.192\textwidth}
    \centering\vspace{0pt}
    \qualvisual{#2}{Inputs}\par\vspace{-3pt}
    {\small $N_{\mathrm{gt}}=#4$\par}\vspace{2pt}
    \qualvisual{#3}{Outputs}\par\vspace{-3pt}
    {\small $N_{\mathrm{pred}}=#5$\par}
  \end{minipage}%
}
\begin{figure*}[t]
  \centering
  \hspace*{10pt}%
  \begin{minipage}{\dimexpr\textwidth-10pt\relax}
    \input{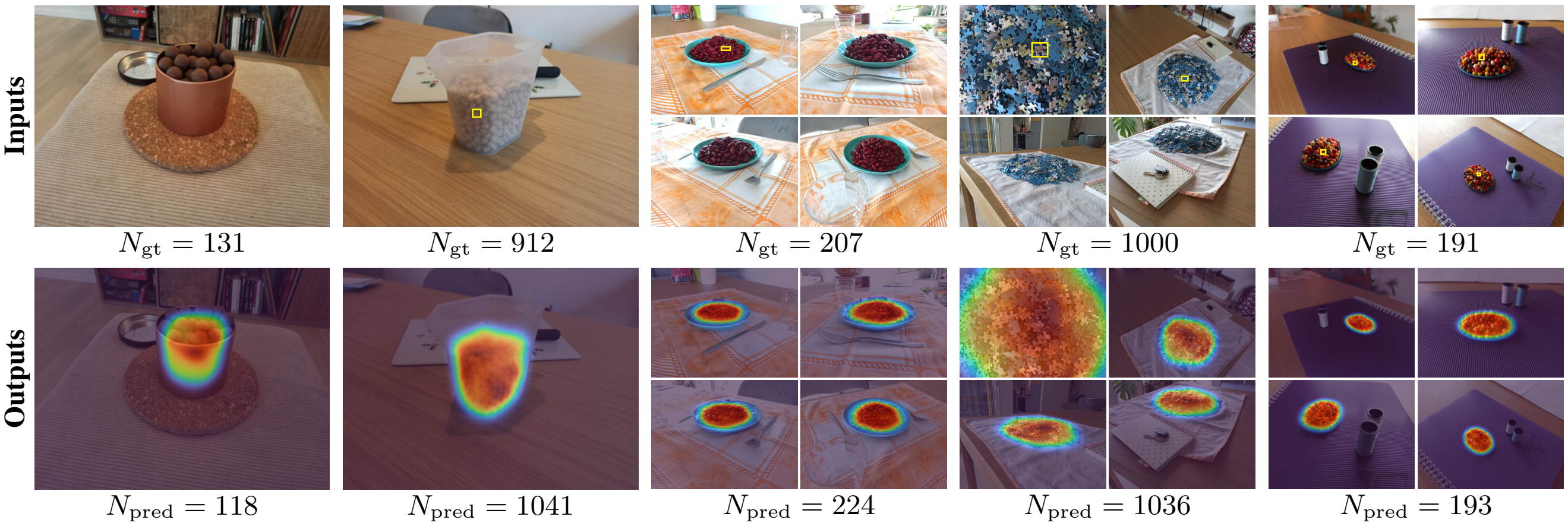}
  \end{minipage}
  \captionsetup{skip=3pt}
  \caption{\textbf{Qualitative results on real scenes.} Predicted density fields and counts for varying numbers of views and exemplars (\textit{yellow}).
  }
  \label{fig:qualitative}
\end{figure*}
\endgroup

\parag{Baselines.} 
To our knowledge, 3DC~\cite{Dumery25b} is the only previous standalone method specifically designed to count both visible and hidden objects. It measures the stack volume $V_\mathrm{s}$ with 3D reconstruction and voxel carving, which requires many calibrated views. If the volume $V_\mathrm{o}$ of a single object is unknown, the same procedure is repeated on a template object. A 2D model then predicts the fraction $\gamma$ of the stack volume occupied by objects, and the count is estimated as $\hat{N} = \gamma V_\mathrm{s} / V_\mathrm{o}$.
We re-run 3DC~\cite{Dumery25b} on 3DC-Real using the released code with all inputs it requires: 30+ calibrated views, per-view stack masks, and the single-object volume $V_\mathrm{o}$.
To lift these constraints and allow a fair comparison, we reimplement 3DC as a feed-forward model, denoted 3DC$^*$, that directly predicts $\gamma$ and the scale-free ratio $V_\mathrm{s}/V_\mathrm{o}$. 3DC$^*$ shares the training data, DINOv3 and DA3 inputs, exemplar appearance encoding, feature pooling, and training protocol of CountField, and replaces the localization and 3D density field with a regression head, whose supervision of $\gamma$, $V_\mathrm{s}/V_\mathrm{o}$, and $\hat{N}$ is detailed in the supplementary.

To assess whether visual reasoning alone can infer hidden objects, we also compare against humans and vision language models (VLMs). 3DC-Real includes single-view count estimates from human annotators, so we report both the mean accuracy of individual annotators (Human) and the accuracy of the human estimates averaged over all annotators (Human avg.). The latter is more accurate because averaging tends to cancel out individual biases.
We evaluate three VLMs in a zero-shot setting. We run two representative open-weight models locally, Gemma~4 12B~\cite{team2026gemma} and Qwen3-VL-8B-Instruct~\cite{bai2025qwen3}, and we also evaluate the proprietary Claude Opus~5.5~\cite{anthropic2026opus55} with medium reasoning effort using the official API, since high effort does not improve its accuracy (supp.~\cref{sup:vlm-evaluation}). Each model receives the exact same one or five views and exemplars as \acron, together with the name of the object category as text, which \acron does not use. We query each model with five prompts and report the mean over prompts. Prompts and inference details are in the supplementary \cref{sup:vlm-evaluation}.

\parag{Metrics.}
For $S$ scenes with true counts $N_s$, predictions $\hat{N}_s$, and errors $e_s=|\hat{N}_s-N_s|$, we compute symmetric mean absolute percentage error (sMAPE) and normalized absolute error (NAE),
\[
\mathrm{sMAPE}=\frac{200}{S}\sum_s\frac{e_s}{\hat{N}_s+N_s},
\quad
\mathrm{NAE}=\frac{1}{S}\sum_s\frac{e_s}{N_s}.
\]
We also report Acc$_{25}$, the percentage of scenes with $e_s/N_s \le 0.25$. These normalized metrics account for large count variations across scenes. Finally, we report the average runtime per scene with preprocessing on one A100 for local methods, and end-to-end API latency for Opus~5.5.

On CountField-Synth, we also evaluate field localization with $\mathrm{TV}_{\mathrm{loc}}$, the mean total variation distance $\frac{1}{2}\sum_m|\hat{\rho}_m-\rho_m|$ between predicted and target cell masses, normalized to unit sum over $\Omega_\kappa$.
Real data lacks 3D annotations, so we report Cov, the average percentage of object-mask pixels inside the 2D projection of $\Omega_\kappa$.

\begin{figure*}[t]
  \centering
  \includegraphics[width=\textwidth]{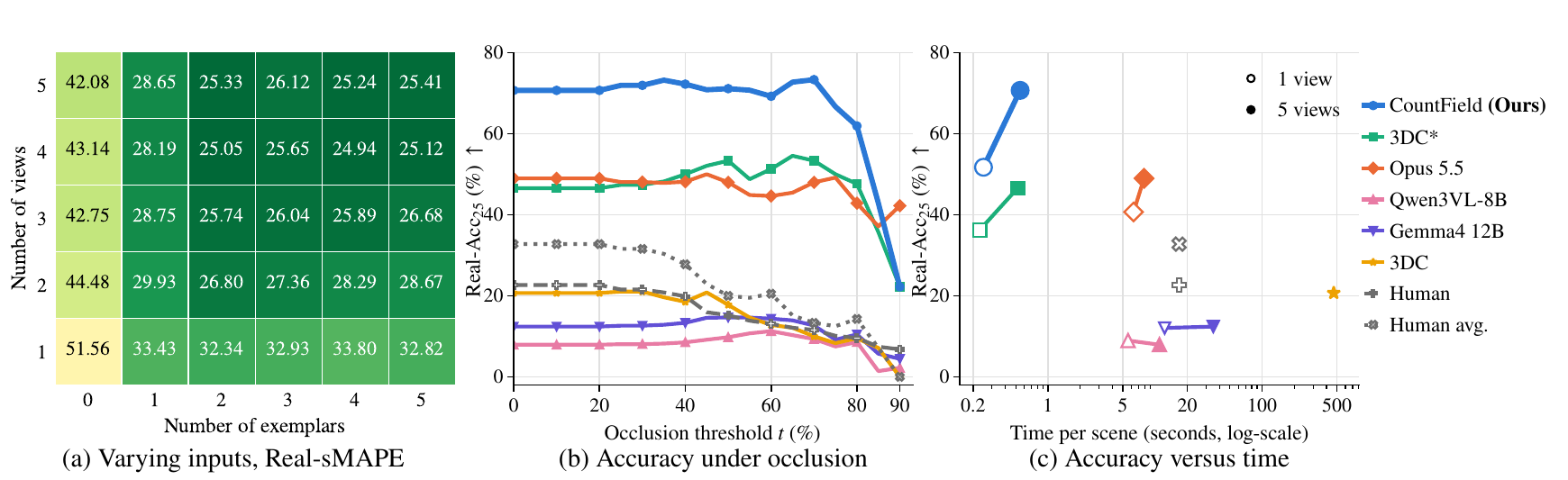}
  \captionsetup{skip=3pt}
  \caption{\textbf{Varying inputs, occlusion, and efficiency on 3DC-Real.}
  (a) CountField sMAPE across numbers of views and exemplars.
  (b) Acc$_{25}$ on scenes with at least $t\%$ of objects occluded.
  (c) Accuracy versus time per scene.}
  \label{fig:input-analysis}
  \label{fig:inputs-occlusion-efficiency}
\end{figure*}

\subsection{Quantitative results}\label{sec:quantitative}

\begin{table}[!t]
\centering
\captionsetup{position=top,skip=3pt}
\caption{\textbf{Counting results on real and synthetic data.} 
We compare our method against 3DC~\cite{Dumery25b}, its feed-forward variant 3DC$^*$, human performance, and three VLMs. \acron, 3DC$^*$, and the VLMs receive one exemplar per view.}
\label{tab:main}
{\fontsize{7}{8.5}\selectfont
\setlength{\tabcolsep}{1pt}
\begin{tabularx}{\columnwidth}{@{}>{\raggedright\arraybackslash}X*{8}{c}@{}}
\toprule
 &  & \multicolumn{4}{c}{3DC-Real~\cite{Dumery25b}} & \multicolumn{3}{c}{CountField-Synth} \\
\cmidrule(lr){3-6}\cmidrule(lr){7-9}
Method & Views & Acc$_{25}$\kern-.1em{\fontsize{5}{6}\selectfont $\uparrow$} & sMAPE\kern-.1em{\fontsize{5}{6}\selectfont $\downarrow$} & NAE\kern-.1em{\fontsize{5}{6}\selectfont $\downarrow$} & Time (s) & Acc$_{25}$\kern-.1em{\fontsize{5}{6}\selectfont $\uparrow$} & sMAPE\kern-.1em{\fontsize{5}{6}\selectfont $\downarrow$} & NAE\kern-.1em{\fontsize{5}{6}\selectfont $\downarrow$} \\
\midrule
3DC~\cite{Dumery25b} & 30+ & 20.69 & 65.17 & 0.478 & 467.0 & - & - & - \\
\midrule
\textbf{Ours} & 5 & \textbf{70.69} & \textbf{25.41} & \textbf{0.249} & 0.55 & \textbf{68.50} & \textbf{20.18} & \textbf{0.205} \\
3DC$^*$ & 5 & 46.55 & 47.44 & 0.811 & \textbf{0.52} & 54.00 & 30.03 & 0.324 \\
Gemma4 12B~\cite{team2026gemma} & 5 & 12.4 & 93.7 & 0.754 & 35.0 & 5.7 & 149.1 & 0.812 \\
Opus 5.5~\cite{anthropic2026opus55} & 5 & 49.0 & 31.9 & 0.281 & 7.9 & 33.7 & 56.5 & 0.430 \\
Qwen3VL-8B~\cite{bai2025qwen3} & 5 & 7.9 & 127.7 & 0.747 & 11.0 & 2.8 & 163.1 & 0.869 \\
\midrule
\textbf{Ours} & 1 & \textbf{51.72} & \textbf{33.43} & \textbf{0.358} & 0.25 & \textbf{53.50} & \textbf{28.54} & \textbf{0.317} \\
Human & 1 & 22.67 & 69.72 & 0.531 & 16.8 & - & - & - \\
Human avg. & 1 & 32.76 & 48.34 & 0.367 & 16.8 & - & - & - \\
3DC$^*$ & 1 & 36.21 & 53.80 & 0.900 & \textbf{0.23} & 45.00 & 40.69 & 0.416 \\
Gemma4 12B~\cite{team2026gemma} & 1 & 12.1 & 94.5 & 0.610 & 12.3 & 4.3 & 141.5 & 0.994 \\
Opus 5.5~\cite{anthropic2026opus55} & 1 & 40.7 & 41.7 & 0.368 & 6.3 & 23.5 & 77.0 & 0.518 \\
Qwen3VL-8B~\cite{bai2025qwen3} & 1 & 9.0 & 114.2 & 0.728 & 5.6 & 2.6 & 163.0 & 0.870 \\
\bottomrule
\end{tabularx}}
\end{table}

\Cref{tab:main} compares the counting accuracy of all methods on real and synthetic scenes using either one or five views, except for 3DC, which requires 30 or more.
\acron outperforms all baselines in Acc$_{25}$, sMAPE, and NAE on both datasets and in both view settings.
On real data, \acron's Acc$_{25}$ rises substantially with more views, from $51.72\%$ with one view to $70.69\%$ with five. In contrast, improvements are smaller both for 3DC$^*$ ($36.21\%$ $\rightarrow$ $46.55\%$) and the best-performing VLM ($40.7\%$ $\rightarrow$ $49.0\%$).
\acron is also substantially faster than 3DC, open-weight VLMs, and proprietary VLMs, with speedups of $\times849$, $\times20$ to $\times64$, and $\times14$ in~\cref{fig:input-analysis}(c). Interestingly, 3DC$^*$ outperforms 3DC (Acc$_{25}$ of $46.55\%$ vs.\ $20.69\%$), which can be explained by our richer training data and by predicting $V_\mathrm{s}/V_\mathrm{o}$ directly, without relying on a potentially inaccurate estimate of $V_\mathrm{o}$. Finally, while \acron degrades only moderately from synthetic to real scenes (sMAPE $20.18 \rightarrow 25.41$ while Acc$_{25}$ improves slightly $68.50 \rightarrow 70.69$), 3DC$^*$ degrades sharply ($30.03 \rightarrow 47.44$, NAE $0.32 \rightarrow 0.81$), suggesting that regressing $\gamma$ and $V_\mathrm{s}/V_\mathrm{o}$ transfers poorly to real data.

\subsection{Qualitative results}\label{sec:qualitative}

\Cref{fig:qualitative} projects the predicted field into the input views, giving interpretable evidence for the count. On real scenes with various objects and containers or piles lying on a flat surface, the density field concentrates within the objects and plausibly fills the occluded interior of containers.

\begin{table}[!t]
\centering
\captionsetup{position=top,skip=3pt}
\caption{\textbf{Ablation study.} We remove components and evaluate with five views and one exemplar per view, reporting count (Acc$_{25}$, sMAPE, NAE) and localization (Cov, $\mathrm{TV}_{\mathrm{loc}}$) metrics.}
\label{tab:ablation}
{\fontsize{7}{8.5}\selectfont
\setlength{\tabcolsep}{1pt}
\begin{tabularx}{\columnwidth}{@{}>{\raggedright\arraybackslash}X*{8}{c}@{}}
\toprule
 & \multicolumn{4}{c}{3DC-Real~\cite{Dumery25b}} & \multicolumn{4}{c}{CountField-Synth} \\
\cmidrule(lr){2-5}\cmidrule(lr){6-9}
Method & Acc$_{25}$\kern-.1em{\fontsize{5}{6}\selectfont $\uparrow$} & sMAPE\kern-.1em{\fontsize{5}{6}\selectfont $\downarrow$} & NAE\kern-.1em{\fontsize{5}{6}\selectfont $\downarrow$} & Cov\kern-.1em{\fontsize{5}{6}\selectfont $\uparrow$} & Acc$_{25}$\kern-.1em{\fontsize{5}{6}\selectfont $\uparrow$} & sMAPE\kern-.1em{\fontsize{5}{6}\selectfont $\downarrow$} & NAE\kern-.1em{\fontsize{5}{6}\selectfont $\downarrow$} & $\mathrm{TV}_{\mathrm{loc}}$\kern-.1em{\fontsize{5}{6}\selectfont $\downarrow$} \\
\midrule
\textbf{Ours} & \textbf{70.69} & \textbf{25.41} & \textbf{0.249} & 99.85 & 68.50 & 20.18 & 0.205 & 0.378 \\
\midrule
finetune DINOv3 & 55.17 & 33.33 & 0.326 & 99.82 & \textbf{82.50} & \textbf{17.78} & \textbf{0.161} & \textbf{0.336} \\
w/o 3D field & 36.21 & 52.10 & 0.683 & - & 26.50 & 55.73 & 0.797 & - \\
w/o features $\mathbf{h}$ & 53.45 & 32.51 & 0.311 & 99.79 & 56.50 & 30.66 & 0.337 & 0.414 \\
w/o residual $\delta$ & 58.62 & 26.77 & 0.275 & 99.83 & 69.50 & 20.11 & 0.200 & 0.391 \\
\bottomrule
\end{tabularx}}
\end{table}

\subsection{Ablation study}\label{sec:ablations}

\parag{Component ablation.}
We quantify the impact of the different components of our method in~\cref{tab:ablation}. 
Since we train exclusively on synthetic data, we keep the DINOv3 encoder frozen during training. As expected, fully finetuning DINOv3 improves synthetic results but lowers real Acc$_{25}$ from $70.69\%$ to $55.17\%$, a sign of overfitting to synthetic appearance.
Regressing the count directly from pooled image features (\textit{w/o 3D field}), without modeling the 3D field $\rho$ with localization and density models causes the largest drop on both datasets. 
Without the features $\mathbf{h}_{mk}$, the voxel features $\mathbf{f}_m$ are built only from the depth residuals $\delta_{mk}$ and the exemplars, and accuracy decreases on both datasets, showing the importance of lifting image features into 3D. 
Conversely, removing $\delta_{mk}$ leaves synthetic results unchanged but reduces real Acc$_{25}$ by 12 points, indicating that this appearance-independent geometric cue mainly helps generalization to real data.
On synthetic data, density field localization $\mathrm{TV}_{\mathrm{loc}}$ follows the same trend as the counting metrics. 
Supp.~\cref{tab:hyperparameters} compares other hyperparameters.

\parag{Varying inputs.} In \cref{fig:input-analysis}(a), we vary the number of views and the total number of exemplars given to \acron on 3DC-Real. Accuracy improves with both, with diminishing returns beyond 3 views and 2 exemplars. Without exemplars, it becomes challenging for the model to infer which objects to count and their size relative to the container.

\parag{Generalization to new objects.}
Ideally, a counting method should work on any kind of object, including ones it never saw during training, and
by design the test set of \textit{CountField-Synth} only contains unseen objects (\textit{Synth-Unseen}). To measure the importance of this and to test the generalization abilities of \acron to new objects, we build an additional set of synthetic scenes \textit{Synth-Seen} featuring only object types that {\it were} seen during training. Since counts and object sizes vary across datasets, we match each of the real scenes (\textit{Real-Unseen}) with two scenes from each synthetic set by object count and exemplar size, such that cross-dataset metrics are comparable. In \Cref{tab:shape-generalization}, we report our results with five views and one exemplar per view. Accuracy decreases moderately from seen to unseen objects (Acc$_{25}$ from $82.76\%$ to $73.28\%$), and slightly further on real images ($70.69\%$), always well ahead of 3DC$^*$.

\begin{table}[ht]
\centering
\captionsetup{position=top,skip=3pt}
\caption{\textbf{Generalization to new objects and real images.}}
\label{tab:shape-generalization}
{\fontsize{7}{8.5}\selectfont
\setlength{\tabcolsep}{1pt}
\begin{tabular*}{\columnwidth}{@{\extracolsep{\fill}}llccc@{}}
\toprule
Dataset & Method & Acc$_{25}$\kern-.1em{\fontsize{5}{6}\selectfont $\uparrow$} & sMAPE\kern-.1em{\fontsize{5}{6}\selectfont $\downarrow$} & NAE\kern-.1em{\fontsize{5}{6}\selectfont $\downarrow$} \\
\midrule
\multirow{2}{*}{Synth-Seen} & CountField & \textbf{82.76} & \textbf{15.14} & \textbf{0.163} \\
 & 3DC$^*$ & 51.72 & 28.50 & 0.351 \\
\midrule
\multirow{2}{*}{Synth-Unseen} & CountField & \textbf{73.28} & \textbf{19.65} & \textbf{0.210} \\
 & 3DC$^*$ & 53.45 & 29.54 & 0.328 \\
\midrule
\multirow{2}{*}{Real-Unseen} & CountField & \textbf{70.69} & \textbf{25.41} & \textbf{0.249} \\
 & 3DC$^*$ & 46.55 & 47.44 & 0.811 \\
\bottomrule
\end{tabular*}}
\end{table}

\subsection{Limitations}\label{sec:limitations}
Our key assumption is that a sufficient fraction of the objects is directly visible without being obstructed by packaging, as stated in Section~\ref{sec:overview}. In \cref{fig:input-analysis}(b), we explicitly quantify robustness to occlusion. We define the occlusion of a scene as the fraction of its objects that are not visible in the reference view, using the visible-object annotations of 3DC-Real, and report Acc$_{25}$ over all scenes with occlusion of at least $t$. \acron maintains an Acc$_{25}$ around $70\%$ up to $t=70\%$, and remains ahead of all baselines up to $t=85\%$. Beyond that, accuracy drops for most methods, but most dramatically for \acron. Upon inspection, scenes more than $90\%$ occluded mostly contain objects inside packaging, where they are almost entirely hidden.
This supports both our hypothesis and the main limitation of \acron: If too few objects are visible, it can fail. In such cases, a VLM can exploit cues, such as printed labels or the indicated weight of the package, which we cannot. This argues for combining the two approaches or turning \acron into a tool that a VLM can invoke.

\section{Conclusion}
\label{sec:conclusion}

We introduced \acron, a feed-forward method that counts stacked objects, including fully hidden ones, by predicting a 3D density field whose integral is the total count. It requires neither the volume of an individual object nor many views, operates from as few as a single image, and improves when additional views or exemplars are available, while the predicted field provides interpretable evidence of where objects lie. Trained only on simulated scenes, \acron generalizes to real images and unseen objects, and outperforms competing baselines while being substantially faster. In future work, combining the geometric reasoning of \acron with semantic cues, such as printed labels on packaging, could further extend its applicability.

\paragraph{LLM usage.}
We used large language models from Anthropic (Claude Opus 5.5) and OpenAI (GPT-6 Astra) to assist with code development, including writing test suites that we reviewed manually, and with manuscript preparation, including checking the text for consistency with the code and between the main paper and the supplementary material. Separately, we benchmark vision-language models on our task as baselines (\cref{sec:experiments}). Figures and tables are generated from data measured by our scripts. The authors take full responsibility for the content and results.

{
    \small
    \bibliographystyle{ieeenat_fullname}
    \bibliography{bib/string,bib/vision,bib/learning,bib/biomed,bib/graphics,bib/misc,bib/new}

\begin{thebibliography}{75}
\providecommand{\natexlab}[1]{#1}
\providecommand{\url}[1]{\texttt{#1}}
\expandafter\ifx\csname urlstyle\endcsname\relax
  \providecommand{\doi}[1]{doi: #1}\else
  \providecommand{\doi}{doi: \begingroup \urlstyle{rm}\Url}\fi

\bibitem[Amini-Naieni and Zisserman(2026{\natexlab{a}})]{AminiNaieni26}
Niki Amini-Naieni and Andrew Zisserman.
\newblock {CountGD++}: Generalized prompting for open-world counting.
\newblock In \emph{Conference on Computer Vision and Pattern Recognition},
  2026{\natexlab{a}}.

\bibitem[Amini-Naieni and Zisserman(2026{\natexlab{b}})]{AminiNaieni26a}
Niki Amini-Naieni and Andrew Zisserman.
\newblock Open-world object counting in videos.
\newblock In \emph{AAAI Conference on Artificial Intelligence}, pages
  2300--2308, 2026{\natexlab{b}}.

\bibitem[Amini-Naieni et~al.(2023)Amini-Naieni, Amini-Naieni, Han, and
  Zisserman]{AminiNaieni23}
Niki Amini-Naieni, Kiana Amini-Naieni, Tengda Han, and Andrew Zisserman.
\newblock Open-world text-specified object counting.
\newblock In \emph{British Machine Vision Conference}, 2023.

\bibitem[Amini-Naieni et~al.(2024)Amini-Naieni, Han, and
  Zisserman]{AminiNaieni24}
Niki Amini-Naieni, Tengda Han, and Andrew Zisserman.
\newblock {CountGD}: Multi-modal open-world counting.
\newblock \emph{Advances in Neural Information Processing Systems},
  37:\penalty0 48810--48837, 2024.

\bibitem[{Anthropic}(2026)]{anthropic2026opus55}
{Anthropic}.
\newblock Introducing claude opus 5.5.
\newblock \url{https://www.anthropic.com/claude-opus-5-5}, 2026.
\newblock Released September 22, 2026.

\bibitem[Arib et~al.(2025)Arib, Akter, Chowdhury, Sourov, and Hasan]{Arib25}
Safaeid~Hossain Arib, Rabeya Akter, Abdul~Monaf Chowdhury, Md~Jubair~Ahmed
  Sourov, and Md~Mehedi Hasan.
\newblock Counting through occlusion: Framework for open world amodal counting.
\newblock \emph{arXiv Preprint}, 2511.12702, 2025.

\bibitem[Arteta. et~al.(2014)Arteta., Lempitsky, Noble, and
  Zisserman]{Arteta14}
C. Arteta., V. Lempitsky, J.A. Noble, and A. Zisserman.
\newblock {Interactive Object Counting}.
\newblock In \emph{European Conference on Computer Vision}, 2014.

\bibitem[Arteta. et~al.(2016)Arteta., Lempitsky, and Zisserman]{Arteta16}
C. Arteta., V. Lempitsky, and A. Zisserman.
\newblock {Counting in the Wild}.
\newblock In \emph{European Conference on Computer Vision}, 2016.

\bibitem[Bai et~al.(2025)Bai, Cai, Chen, Chen, Chen, Cheng, Deng, Ding, Gao,
  Ge, et~al.]{bai2025qwen3}
Shuai Bai, Yuxuan Cai, Ruizhe Chen, Keqin Chen, Xionghui Chen, Zesen Cheng,
  Lianghao Deng, Wei Ding, Chang Gao, Chunjiang Ge, et~al.
\newblock Qwen3-vl technical report.
\newblock \emph{arXiv preprint arXiv:2511.21631}, 2025.

\bibitem[Bhyri et~al.(2026)Bhyri, Quaranto, Yuan, Kim, and Xi]{Bhyri26}
Rishikesh Bhyri, Brian~R Quaranto, Junsong Yuan, Peter~CW Kim, and Nan Xi.
\newblock Chain-of-look spatial reasoning for dense surgical instrument
  counting.
\newblock In \emph{IEEE Winter Conference on Applications of Computer Vision},
  pages 8521--8530, 2026.

\bibitem[Cheng et~al.(2019)Cheng, Li, Dai, Wu, and Hauptmann]{Cheng19a}
Z. Cheng, J. Li, Q. Dai, X. Wu, and A.~G. Hauptmann.
\newblock {Learning Spatial Awareness to Improve Crowd Counting}.
\newblock In \emph{International Conference on Computer Vision}, 2019.

\bibitem[{\c{C}}i{\c{c}}ek et~al.(2016){\c{C}}i{\c{c}}ek, Abdulkadir, Lienkamp,
  Brox, and Ronneberger]{Cicek16}
{\"O}. {\c{C}}i{\c{c}}ek, A. Abdulkadir, S. Lienkamp, T. Brox, and O.
  Ronneberger.
\newblock {3D U-Net: Learning Dense Volumetric Segmentation from Sparse
  Annotation}.
\newblock In \emph{Conference on Medical Image Computing and Computer Assisted
  Intervention}, pages 424--432, 2016.

\bibitem[Dai et~al.(2024)Dai, Liu, and Cheung]{Dai24}
Siyang Dai, Jun Liu, and Ngai-Man Cheung.
\newblock Referring expression counting.
\newblock In \emph{Conference on Computer Vision and Pattern Recognition},
  pages 16985--16995, 2024.

\bibitem[D'Alessandro et~al.(2025)D'Alessandro, Mahdavi-Amiri, and
  Hamarneh]{DAlessandro25a}
Adrian D'Alessandro, Ali Mahdavi-Amiri, and Ghassan Hamarneh.
\newblock Figo: Fine-grained object counting without annotations.
\newblock \emph{arXiv Preprint}, 2504.11705, 2025.

\bibitem[DJuki{\'c} et~al.(2023)DJuki{\'c}, Luke{\v{z}}i{\v{c}}, Zavrtanik, and
  Kristan]{DJukic23}
Nikola DJuki{\'c}, Alan Luke{\v{z}}i{\v{c}}, Vitjan Zavrtanik, and Matej
  Kristan.
\newblock A low-shot object counting network with iterative prototype
  adaptation.
\newblock In \emph{International Conference on Computer Vision}, pages
  18872--18881, 2023.

\bibitem[Dong et~al.(2025)Dong, Chen, Lv, Yu, Zhang, Zhang, Zhu, Tian, Li,
  Moffatt, et~al.]{Dong25}
Zhao Dong, Ka Chen, Zhaoyang Lv, Hong-Xing Yu, Yunzhi Zhang, Cheng Zhang,
  Yufeng Zhu, Stephen Tian, Zhengqin Li, Geordie Moffatt, et~al.
\newblock Digital twin catalog: A large-scale photorealistic 3d object digital
  twin dataset.
\newblock In \emph{Conference on Computer Vision and Pattern Recognition},
  pages 753--763, 2025.

\bibitem[Dumery et~al.(2025)Dumery, Ette, Fan, Li, Xu, Le, and Fua]{Dumery25b}
C. Dumery, N. Ette, A. Fan, R. Li, J. Xu, H. Le, and P. Fua.
\newblock {Counting Stacked Objects}.
\newblock In \emph{International Conference on Computer Vision}, 2025.

\bibitem[Dumery et~al.(2026{\natexlab{a}})Dumery, Amini-Naieni, Naini, and
  Fua]{Dumery26b}
Corentin Dumery, Niki Amini-Naieni, Shervin Naini, and Pascal Fua.
\newblock The mixcount dataset: Bridging the data gap for open-vocabulary
  object counting.
\newblock \emph{arXiv Preprint}, 2605.18063, 2026{\natexlab{a}}.

\bibitem[Dumery et~al.(2026{\natexlab{b}})Dumery, Ett{\'e}, Fan, Li, Xu, Le,
  and Fua]{Dumery26a}
Corentin Dumery, Noa Ett{\'e}, Aoxiang Fan, Ren Li, Jingyi Xu, Hieu Le, and
  Pascal Fua.
\newblock {Automated Counting of Stacked Objects in Industrial Inspection}.
\newblock \emph{Machine Vision and Applications}, 2026{\natexlab{b}}.
\newblock In Press.

\bibitem[D’Alessandro et~al.(2025)D’Alessandro, Mahdavi-Amiri, and
  Hamarneh]{DAlessandro25}
Adriano D’Alessandro, Ali Mahdavi-Amiri, and Ghassan Hamarneh.
\newblock Afreeca: Annotation-free counting for all.
\newblock In \emph{European Conference on Computer Vision}, pages 75--91, 2025.

\bibitem[D’Alessandro et~al.(2023)D’Alessandro, Mahdavi-Amiri, and
  Hamarneh]{DAlessandro23}
Adriano~C D’Alessandro, Ali Mahdavi-Amiri, and Ghassan Hamarneh.
\newblock Learning-to-count by learning-to-rank.
\newblock In \emph{Conference on Robots and Vision}, pages 105--112. IEEE,
  2023.

\bibitem[Farag{\'o} et~al.(2026)Farag{\'o}, Ferencz, P{\'o}lik, T{\"u}ske, and
  Somfai]{Farago26}
Kinga~Bettina Farag{\'o}, Gy{\"o}ngyv{\'e}r Ferencz, Marcell P{\'o}lik, Anna
  T{\"u}ske, and Ell{\'a}k Somfai.
\newblock Vision-based autonomous system for counting and inventory monitoring
  of metal profiles.
\newblock \emph{Electronics}, 15\penalty0 (18):\penalty0 4125, 2026.

\bibitem[Flaccavento et~al.(2011)Flaccavento, Lempitsky, Pope, Barber,
  Zisserman, Noble, and Vojnovic]{Flaccavento11}
G. Flaccavento, Victor Lempitsky, Iestyn Pope, P.~R. Barber, Andrew Zisserman,
  J.~Alison Noble, and B. Vojnovic.
\newblock Learning to count cells: applications to lens-free imaging of large
  fields.
\newblock In \emph{Microscopic Image Analysis with Applications in Biology},
  2011.

\bibitem[Guo et~al.(2021)Guo, Krupa, Stein, Wu, and Krishnamurthy]{Guo21a}
Yue Guo, Oleh Krupa, Jason Stein, Guorong Wu, and Ashok Krishnamurthy.
\newblock Sau-net: A unified network for cell counting in 2d and 3d microscopy
  images.
\newblock \emph{IEEE/ACM transactions on computational biology and
  bioinformatics}, 19\penalty0 (4):\penalty0 1920--1932, 2021.

\bibitem[Huang et~al.(2026)Huang, Nguyen, and Hoai]{Huang26a}
Yifeng Huang, Gia~Khanh Nguyen, and Minh Hoai.
\newblock {CountEx}: Fine-grained counting via exemplars and exclusion.
\newblock \emph{arXiv Preprint}, 2602.19432, 2026.

\bibitem[Huang et~al.(2020)Huang, Ding, Song, Wang, Geng, He, Du, Liu, Tian,
  Liang, et~al.]{Huang20}
Zhongyi Huang, Yao Ding, Guoli Song, Lin Wang, Ruizhe Geng, Hongliang He, Shan
  Du, Xia Liu, Yonghong Tian, Yongsheng Liang, et~al.
\newblock Bcdata: A large-scale dataset and benchmark for cell detection and
  counting.
\newblock In \emph{Conference on Medical Image Computing and Computer Assisted
  Intervention}, pages 289--298, 2020.

\bibitem[Jenkins et~al.(2023)Jenkins, Armstrong, Nelson, Gotad, Jenkins,
  Wilkey, and Watts]{Jenkins23}
P. Jenkins, K. Armstrong, S. Nelson, S. Gotad, J.~S. Jenkins, W.~W. Wilkey, and
  T. Watts.
\newblock {Countnet3D: A 3D Computer Vision Approach to Infer Counts of
  Occluded Objects}.
\newblock \emph{IEEE Winter Conference on Applications of Computer Vision},
  pages 3007--3016, 2023.

\bibitem[Jiang et~al.(2023)Jiang, Liu, and Chen]{Jiang23}
Ruixiang Jiang, Lingbo Liu, and Changwen Chen.
\newblock {CLIP-Count}: Towards text-guided zero-shot object counting.
\newblock In \emph{ACM International Conference on Multimedia}, pages
  4535--4545, 2023.

\bibitem[Kay et~al.(2022)Kay, Kulits, Stathatos, Deng, Young, Beery, Van~Horn,
  and Perona]{Kay22}
Justin Kay, Peter Kulits, Suzanne Stathatos, Siqi Deng, Erik Young, Sara Beery,
  Grant Van~Horn, and Pietro Perona.
\newblock The caltech fish counting dataset: A benchmark for multiple-object
  tracking and counting.
\newblock In \emph{European Conference on Computer Vision}, pages 290--311,
  2022.

\bibitem[Lempitsky and Zisserman(2010)]{Lempitsky10}
V. Lempitsky and A. Zisserman.
\newblock {Learning to Count Objects in Images}.
\newblock In \emph{Advances in Neural Information Processing Systems}, 2010.

\bibitem[Liang and Li(2017)]{liang2017computer}
Yanchao Liang and Jianhua Li.
\newblock Computer vision-based food calorie estimation: dataset, method, and
  experiment.
\newblock \emph{arXiv Preprint}, 2017.

\bibitem[Lin et~al.(2025)Lin, Chen, Liew, Chen, Li, Shi, Feng, and Kang]{Lin25}
Haotong Lin, Sili Chen, Junhao Liew, Donny~Y Chen, Zhenyu Li, Guang Shi, Jiashi
  Feng, and Bingyi Kang.
\newblock Depth anything 3: Recovering the visual space from any views.
\newblock \emph{arXiv Preprint}, 2511.10647, 2025.

\bibitem[Liu et~al.(2019{\natexlab{a}})Liu, Weng, and Mu]{Liu19d}
C. Liu, X. Weng, and Y. Mu.
\newblock {Recurrent Attentive Zooming for Joint Crowd Counting and Precise
  Localization}.
\newblock In \emph{Conference on Computer Vision and Pattern Recognition},
  2019{\natexlab{a}}.

\bibitem[Liu et~al.(2022)Liu, Zhong, Zisserman, and Xie]{Liu22}
Chang Liu, Yujie Zhong, Andrew Zisserman, and Weidi Xie.
\newblock {CounTR}: Transformer-based generalised visual counting.
\newblock \emph{arXiv Preprint}, 2208.13721, 2022.

\bibitem[Liu et~al.(2025)Liu, Zhang, Zhang, and Ke]{Liu25}
Shuai Liu, Peng Zhang, Shiwei Zhang, and Wei Ke.
\newblock {CountSE}: Soft exemplar open-set object counting.
\newblock In \emph{International Conference on Computer Vision}, pages
  21536--21546, 2025.

\bibitem[Liu et~al.(2019{\natexlab{b}})Liu, Salzmann, and Fua]{Liu19a}
W. Liu, M. Salzmann, and P. Fua.
\newblock {Context-Aware Crowd Counting}.
\newblock In \emph{Conference on Computer Vision and Pattern Recognition},
  2019{\natexlab{b}}.

\bibitem[Lu et~al.(2018)Lu, Xie, and Zisserman]{Lu18}
E. Lu, W. Xie, and A. Zisserman.
\newblock {Class-Agnostic Counting}.
\newblock In \emph{Asian Conference on Computer Vision}, 2018.

\bibitem[Mondal et~al.(2025)Mondal, Nag, Zhu, and Dutta]{Mondal25}
Anindya Mondal, Sauradip Nag, Xiatian Zhu, and Anjan Dutta.
\newblock {OmniCount}: Multi-label object counting with semantic-geometric
  priors.
\newblock In \emph{AAAI Conference on Artificial Intelligence}, pages
  19537--19545, 2025.

\bibitem[Mundhenk et~al.(2016)Mundhenk, Konjevod, Sakla, and
  Boakye]{Mundhenk16}
T~Nathan Mundhenk, Goran Konjevod, Wesam~A Sakla, and Kofi Boakye.
\newblock A large contextual dataset for classification, detection and counting
  of cars with deep learning.
\newblock In \emph{European Conference on Computer Vision}, pages 785--800.
  Springer, 2016.

\bibitem[Nguyen et~al.(2022)Nguyen, Pham, Nguyen, and Hoai]{Nguyen22a}
T. Nguyen, C. Pham, K. Nguyen, and M. Hoai.
\newblock {Few-Shot Object Counting and Detection}.
\newblock In \emph{European Conference on Computer Vision}, pages 348--365,
  2022.

\bibitem[Nie et~al.(2026)Nie, Liu, Li, Lu, and Zhang]{Nie26}
Jingzhe Nie, Qun Liu, Tianze Li, Xu Lu, and Liang Zhang.
\newblock Dr-clip: A deformable vision--language model for scale-invariant
  object counting in remote sensing images.
\newblock \emph{Sensors}, 26\penalty0 (6):\penalty0 1863, 2026.

\bibitem[Pelhan et~al.(2024{\natexlab{a}})Pelhan, Luke\v{z}ic, Zavrtanik, and
  Kristan]{Pelhan24a}
Jer Pelhan, Alan Luke\v{z}ic, Vitjan Zavrtanik, and Matej Kristan.
\newblock {DAVE} - a detect-and-verify paradigm for low-shot counting.
\newblock In \emph{Conference on Computer Vision and Pattern Recognition},
  pages 23293--23302, 2024{\natexlab{a}}.

\bibitem[Pelhan et~al.(2024{\natexlab{b}})Pelhan, Luke{\v{z}}i{\v{c}},
  Zavrtanik, and Kristan]{Pelhan24}
Jer Pelhan, Alan Luke{\v{z}}i{\v{c}}, Vitjan Zavrtanik, and Matej Kristan.
\newblock A novel unified architecture for low-shot counting by detection and
  segmentation.
\newblock \emph{Advances in Neural Information Processing Systems},
  37:\penalty0 66260--66282, 2024{\natexlab{b}}.

\bibitem[Pelhan et~al.(2026)Pelhan, Luke{\v{z}}i{\v{c}}, and Kristan]{Pelhan26}
Jer Pelhan, Alan Luke{\v{z}}i{\v{c}}, and Matej Kristan.
\newblock Generalized-scale object counting with gradual query aggregation.
\newblock In \emph{AAAI Conference on Artificial Intelligence}, pages
  8314--8321, 2026.

\bibitem[Perez et~al.(2018)Perez, Strub, de~Vries, Dumoulin, and
  Courville]{Perez18}
E. Perez, F. Strub, H. de Vries, V. Dumoulin, and A.C. Courville.
\newblock {FiLM: Visual Reasoning with a General Conditioning Layer}.
\newblock \emph{AAAI Conference on Artificial Intelligence}, 2018.

\bibitem[Phelan and Lawler(1997)]{Phelan97}
Mary~C Phelan and Gretchen Lawler.
\newblock Cell counting.
\newblock \emph{Current protocols in cytometry}, 1997.

\bibitem[Pothiraj et~al.(2025)Pothiraj, Stengel-Eskin, Cho, and
  Bansal]{pothiraj2025capture}
Atin Pothiraj, Elias Stengel-Eskin, Jaemin Cho, and Mohit Bansal.
\newblock Capture: Evaluating spatial reasoning in vision language models via
  occluded object counting.
\newblock In \emph{2025 IEEE/CVF International Conference on Computer Vision
  (ICCV)}, pages 8001--8010. IEEE, 2025.

\bibitem[Ranjan et~al.(2018)Ranjan, Le, and Hoai]{Ranjan18}
V. Ranjan, H. Le, and M. Hoai.
\newblock {Iterative Crowd Counting}.
\newblock In \emph{European Conference on Computer Vision}, 2018.

\bibitem[Ranjan et~al.(2021)Ranjan, Sharma, Nguyen, and Hoai]{Ranjan21}
V. Ranjan, U. Sharma, T. Nguyen, and M. Hoai.
\newblock {Learning to Count Everything}.
\newblock In \emph{Conference on Computer Vision and Pattern Recognition},
  pages 3393--3402, 2021.

\bibitem[Rim et~al.(2026)Rim, Long, Prashnani, Rosenholtz, Boudaoud,
  Xenopoulos, Wong, Kim, and Jung]{Rim26}
Patrick Rim, Tom Long, Ekta Prashnani, Ruth Rosenholtz, Ben Boudaoud, Peter
  Xenopoulos, Alex Wong, Joohwan Kim, and Jae-Hyun Jung.
\newblock Spatial-iq: Deconstructing spatial intelligence via hierarchical
  capability tests.
\newblock \emph{arXiv Preprint}, 2607.22864, 2026.

\bibitem[Shi et~al.(2022)Shi, Lu, Feng, Liu, and Cao]{Shi22a}
M. Shi, H. Lu, C. Feng, C. Liu, and Z. Cao.
\newblock {Represent, Compare, and Learn: A Similarity-Aware Framework for
  Class-Agnostic Counting}.
\newblock In \emph{Conference on Computer Vision and Pattern Recognition},
  2022.

\bibitem[Shi et~al.(2019)Shi, Mettes, and Snoek]{Shi19b}
Z. Shi, P. Mettes, and C.~G.~M. Snoek.
\newblock {Counting with Focus for Free}.
\newblock In \emph{International Conference on Computer Vision}, 2019.

\bibitem[Sim{\'e}oni et~al.(2025)Sim{\'e}oni, Vo, Seitzer, Baldassarre, Oquab,
  Jose, Khalidov, Szafraniec, Yi, Ramamonjisoa, et~al.]{Simeoni25}
Oriane Sim{\'e}oni, Huy~V Vo, Maximilian Seitzer, Federico Baldassarre, Maxime
  Oquab, Cijo Jose, Vasil Khalidov, Marc Szafraniec, Seungeun Yi, Micha{\"e}l
  Ramamonjisoa, et~al.
\newblock Dinov3.
\newblock \emph{arXiv Preprint}, 2508.10104, 2025.

\bibitem[Sindagi and Patel(2017)]{Sindagi17}
V.A. Sindagi and V.M. Patel.
\newblock {Generating High-Quality Crowd Density Maps Using Contextual Pyramid
  CNNs}.
\newblock In \emph{International Conference on Computer Vision}, pages
  1879--1888, 2017.

\bibitem[Sindagi and Patel(2019)]{Sindagi19a}
V.A. Sindagi and V.M. Patel.
\newblock {Multi-Level Bottom-Top and Top-Bottom Feature Fusion for Crowd
  Counting}.
\newblock In \emph{International Conference on Computer Vision}, 2019.

\bibitem[Sindagi et~al.(2020)Sindagi, Yasarla, and Patel]{Sindagi20b}
V.A. Sindagi, R. Yasarla, and V.M. Patel.
\newblock {JHU-CROWD++: Large-Scale Crowd Counting Dataset and a Benchmark
  Method}.
\newblock \emph{Technical Report}, 2020.

\bibitem[Sindagi et~al.(2019)Sindagi, Yasarla, and Patel]{Sindagi19}
Vishwanath~A Sindagi, Rajeev Yasarla, and Vishal~M Patel.
\newblock Pushing the frontiers of unconstrained crowd counting: New dataset
  and benchmark method.
\newblock In \emph{International Conference on Computer Vision}, pages
  1221--1231, 2019.

\bibitem[Team et~al.(2026)Team, Abd, Aggarwal, Algayres, Andreev, Bachem,
  Ballantyne, Brick, C{\u{a}}rbune, Casbon, et~al.]{team2026gemma}
Gemma Team, Sherif~El Abd, Vaibhav Aggarwal, Robin Algayres, Alek Andreev,
  Olivier Bachem, Ian Ballantyne, Cormac Brick, Victor C{\u{a}}rbune, Michelle
  Casbon, et~al.
\newblock Gemma 4 technical report.
\newblock \emph{arXiv preprint arXiv:2607.02770}, 2026.

\bibitem[Triaridis et~al.(2026)Triaridis, Kaliosis, Nguyen, Xu, Samaras, and
  Le]{Triaridis26}
Kostas Triaridis, Panagiotis Kaliosis, E-Ro Nguyen, Jingyi Xu, Dimitris
  Samaras, and Hieu Le.
\newblock What is the right embedding space for contrastive learning in
  referring expression counting?
\newblock In \emph{European Conference on Computer Vision}, pages 59--78.
  Springer, 2026.

\bibitem[Umeyama(1991)]{Umeyama91}
S. Umeyama.
\newblock {Least-Squares Estimation of Transformation Parameters Between Two
  Point Patterns}.
\newblock \emph{IEEE Transactions on Pattern Analysis and Machine
  Intelligence}, 13\penalty0 (4), 1991.

\bibitem[Wan and Chan(2019)]{Wan19b}
J. Wan and A.~B. Chan.
\newblock {Adaptive Density Map Generation for Crowd Counting}.
\newblock In \emph{International Conference on Computer Vision}, 2019.

\bibitem[Wang et~al.(2019)Wang, Gao, Lin, and Yuan]{Wang19a}
Q. Wang, J. Gao, W. Lin, and Y. Yuan.
\newblock {Learning from Synthetic Data for Crowd Counting in the Wild}.
\newblock In \emph{Conference on Computer Vision and Pattern Recognition},
  2019.

\bibitem[Wang et~al.(2025)Wang, Pan, Peng, Cheng, Xiao, Jiang, and Cao]{Wang25}
Zhicheng Wang, Zhiyu Pan, Zhan Peng, Jian Cheng, Liwen Xiao, Wei Jiang, and
  Zhiguo Cao.
\newblock Exploring contextual attribute density in referring expression
  counting.
\newblock In \emph{Conference on Computer Vision and Pattern Recognition},
  pages 19587--19596, 2025.

\bibitem[Xie et~al.(2018)Xie, Noble, and Zisserman]{Xie18b}
W. Xie, J.~A. Noble, and A. Zisserman.
\newblock {Microscopy Cell Counting and Detection with Fully Convolutional
  Regression Networks}.
\newblock \emph{Computer Methods in Biomechanics and Biomedical Engineering:
  Imaging \& Visualization}, 6:\penalty0 283--292, 2018.

\bibitem[Xu et~al.(2019)Xu, Qiu, Fu, Bai, Xu, and Bai]{Xu19a}
C. Xu, K. Qiu, J. Fu, S. Bai, Y. Xu, and X. Bai.
\newblock {Learn to Scale: Generating Multipolar Normalized Density Maps for
  Crowd Counting}.
\newblock In \emph{International Conference on Computer Vision}, 2019.

\bibitem[Xu et~al.(2023)Xu, Le, Nguyen, Ranjan, and Samaras]{Xu23d}
J. Xu, H. Le, V. Nguyen, V. Ranjan, and D. Samaras.
\newblock {Zero-Shot Object Counting}.
\newblock In \emph{Conference on Computer Vision and Pattern Recognition},
  pages 15548--15557, 2023.

\bibitem[Yang et~al.(2021)Yang, Su, Hsu, and Chen]{Yang21f}
S. Yang, H.-T. Su, W.~H. Hsu, and W.-C. Chen.
\newblock {Class-Agnostic Few-Shot Object Counting}.
\newblock In \emph{Winter Conference on Applications of Computer Vision}, pages
  869--877, 2021.

\bibitem[Zaheer et~al.(2017)Zaheer, Kottur, Ravanbakhsh, Poczos, Salakhutdinov,
  and Smola]{Zaheer17}
Manzil Zaheer, Satwik Kottur, Siamak Ravanbakhsh, Barnabas Poczos, Russ~R
  Salakhutdinov, and Alexander Smola.
\newblock Deep sets.
\newblock \emph{Advances in Neural Information Processing Systems}, 30, 2017.

\bibitem[Zhang et~al.(2015)Zhang, Li, Wang, and Yang]{Zhang15c}
C. Zhang, H. Li, X. Wang, and X. Yang.
\newblock {Cross-Scene Crowd Counting via Deep Convolutional Neural Networks}.
\newblock In \emph{Conference on Computer Vision and Pattern Recognition},
  pages 833--841, 2015.

\bibitem[Zhang and Chan(2020)]{Zhang20b}
Q. Zhang and A.B. Chan.
\newblock {3D Crowd Counting via Multi-View Fusion with 3D Gaussian Kernels}.
\newblock In \emph{AAAI Conference on Artificial Intelligence}, 2020.

\bibitem[Zhang and Chan(2022)]{Zhang22e}
Qi Zhang and Antoni~B Chan.
\newblock Wide-area crowd counting: Multi-view fusion networks for counting in
  large scenes.
\newblock \emph{International Journal of Computer Vision}, 130\penalty0
  (8):\penalty0 1938--1960, 2022.

\bibitem[Zhang et~al.(2025)Zhang, Gong, Xie, Wang, Chan, and Huang]{Zhang25}
Qi Zhang, Yunfei Gong, Zhidan Xie, Zhizi Wang, Antoni~B Chan, and Hui Huang.
\newblock Semi-supervised multi-view crowd counting by ranking multi-view
  fusion models.
\newblock \emph{arXiv Preprint}, 2512.16243, 2025.

\bibitem[Zhang et~al.(2016)Zhang, Zhou, Chen, Gao, and Ma]{Zhang16c}
Y. Zhang, D. Zhou, S. Chen, S. Gao, and Y. Ma.
\newblock {Single-Image Crowd Counting via Multi-Column Convolutional Neural
  Network}.
\newblock In \emph{Conference on Computer Vision and Pattern Recognition},
  pages 589--597, 2016.

\bibitem[Zhang et~al.(2018)Zhang, Hare, and Pr{\"u}gel-Bennett]{Zhang18}
Yan Zhang, Jonathon Hare, and Adam Pr{\"u}gel-Bennett.
\newblock Learning to count objects in natural images for visual question
  answering.
\newblock \emph{arXiv Preprint}, 1802.05766, 2018.

\bibitem[Zou et~al.(2026)Zou, Zhang, and Xu]{Zou26}
Yuda Zou, Zijian Zhang, and Yongchao Xu.
\newblock Decoupling what to count and where to see for referring expression
  counting.
\newblock In \emph{AAAI Conference on Artificial Intelligence}, pages
  14113--14121, 2026.

\end{thebibliography}
}

\clearpage
\setcounter{page}{1}
\twocolumn[{
  \begin{center}
    \Large\textbf{\thetitle}\\[0.5em]
    Supplementary Material
  \end{center}
  \vspace{0.6em}
}]

\section{Additional experiments}
\label{sup:additional-experiments}

\subsection{Inference time}
\label{sup:inference-time}

All timings of our method, and those of locally run methods in \cref{tab:main}, are measured on a single NVIDIA A100 GPU, with a batch size of one and the input images already resident in memory, so that image decoding is excluded and the measurement reflects the method rather than the data pipeline. We report averages over all real captures.

\begin{figure}[h!]
  \centering
  \includegraphics[width=0.85\linewidth]{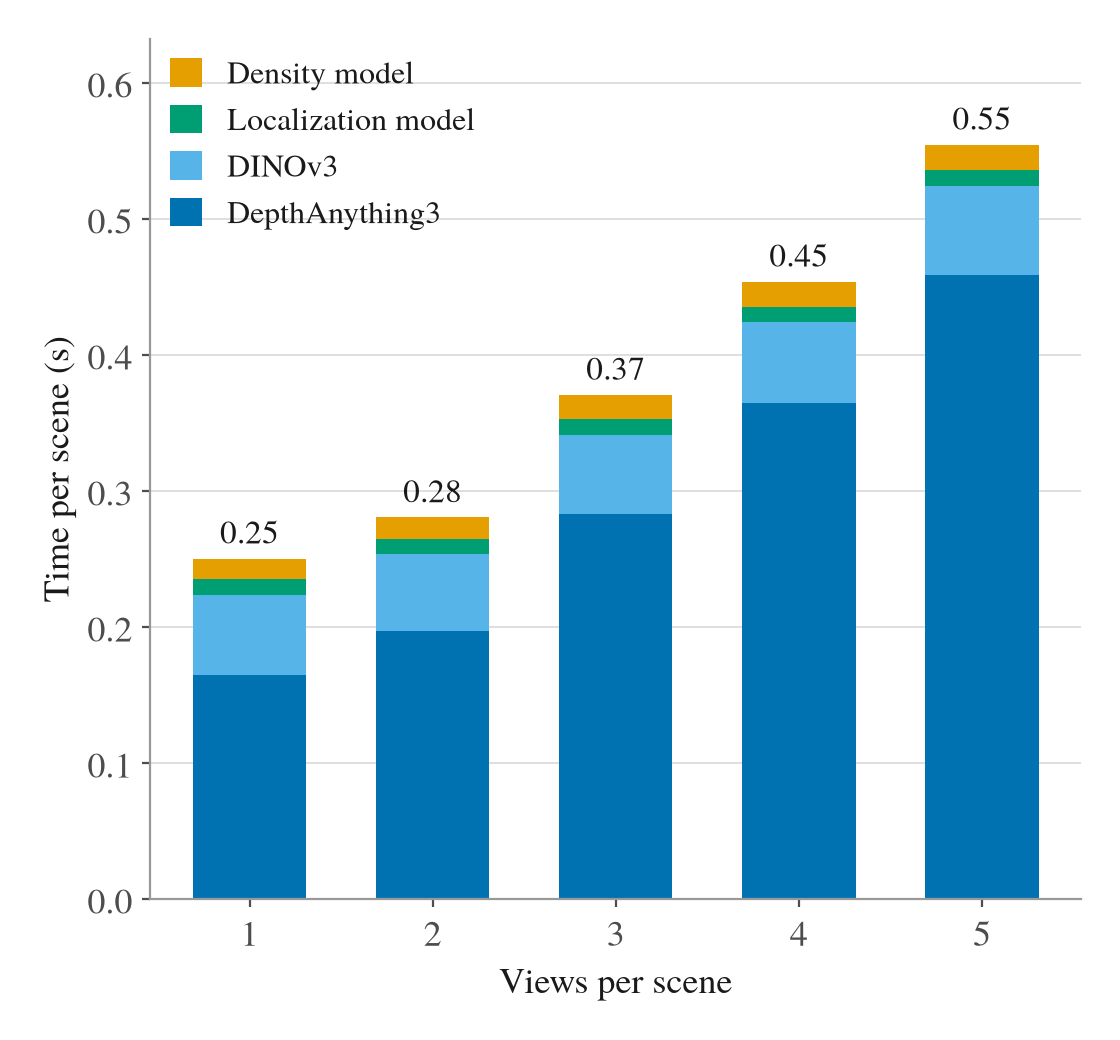}
  \vspace{-1em}
  \caption{\textbf{Inference time breakdown.} Per-scene runtime for one to five
    input views, split into DepthAnything3, DINOv3, localization, and density
    prediction. Labels above the bars give the total time in seconds.}
  \label{fig:time-profile}
\end{figure}

\cref{fig:time-profile} shows that \acron's inference takes $0.25$\,s with one view and $0.55$\,s with five views, a $2.2\times$ increase for five times as many images. DepthAnything3 accounts for most of the runtime and most of its growth with the number of views. DINOv3 contributes approximately $0.06$\,s across these settings, while the localization and density models together take approximately $0.03$\,s and vary little with the view count. Thus, the cost of predicting and integrating the density field is small relative to geometry and feature extraction, with geometry estimation offering the largest scope for reducing inference time. As a result, our method will directly benefit from any future improvements in multi-view depth estimation.

This also explains why our runtime in \cref{tab:main} is close to that of 3DC$^*$, at $0.55$\,s against $0.52$\,s with five views and $0.25$\,s against $0.23$\,s with one. The two share the same geometry and feature extraction stages, and differ only in the prediction head: ours costs $0.029$\,s against $0.006$\,s for 3DC$^*$ at five views. The density field is therefore roughly five times more expensive to evaluate than 3DC$^*$'s regressor, but that difference amounts to under $5\%$ of end-to-end runtime.

\begin{figure*}[t]
  \centering
  \includegraphics[width=\textwidth]{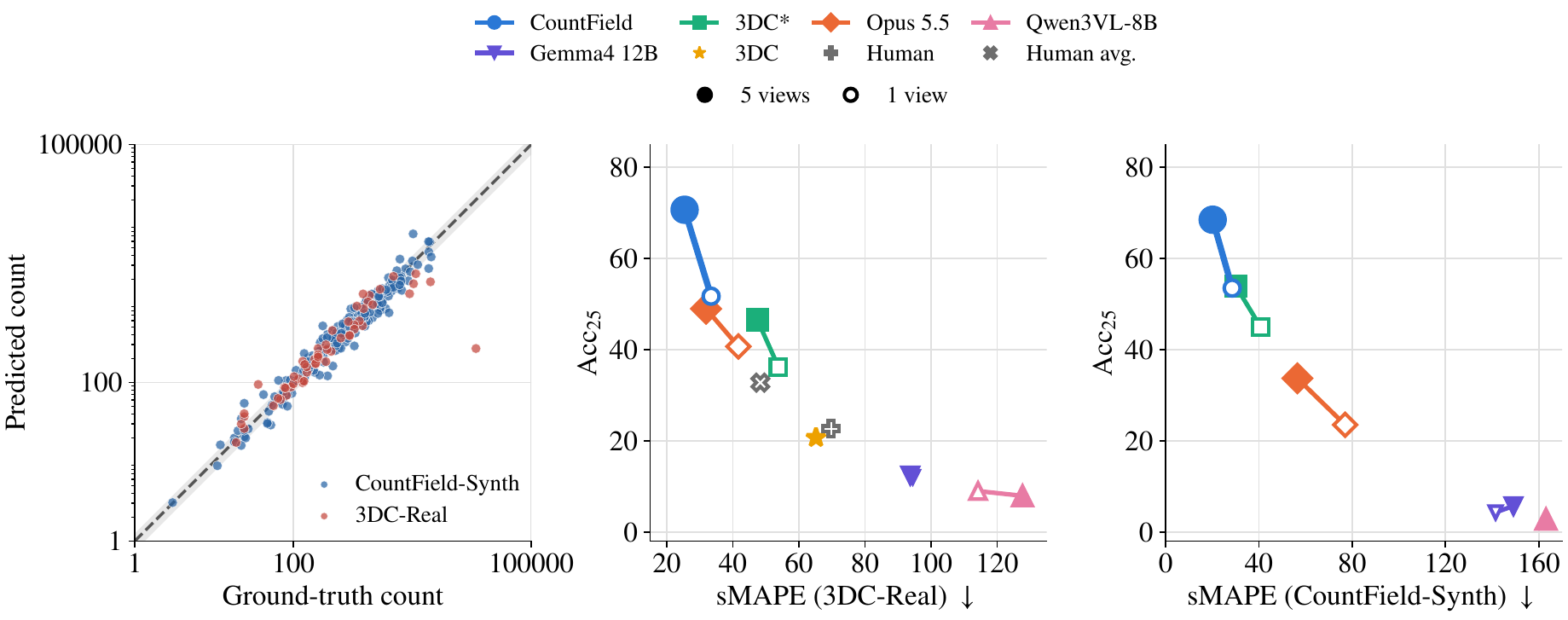}
  \captionsetup{position=bottom,skip=3pt}
  \caption{\textbf{Counting accuracy on real and synthetic data.} Left: CountField five-view predictions versus ground-truth counts on 3DC-Real and CountField-Synth; the dashed line marks exact predictions and the gray band marks a $25\%$ relative-error tolerance. Middle: Acc$_{25}$ versus sMAPE on 3DC-Real. Right: Acc$_{25}$ versus sMAPE on CountField-Synth. In the middle and right panels, lines connect one-view and five-view results. 3DC and human baselines are evaluated only on real data.}
  \label{fig:quantitative-results}
\end{figure*}

\subsection{Main results visualizations}
\label{sup:main-results-analysis}
\Cref{fig:quantitative-results} combines our five-view count predictions with the one- and five-view baseline comparisons. The left panel shows predicted against ground-truth counts, with a dashed identity line and a $25\%$ relative-error band. The middle and right panels compare Acc$_{25}$ with sMAPE on real and synthetic data. On real data, CountField's Acc$_{25}$ rises from $51.72\%$ with one view to $70.69\%$ with five, ahead of the compared counting baselines.

\subsection{Full synthetic test split}
\label{sup:full-test}

\begin{table}[h]
\centering
\captionsetup{position=top,skip=3pt}
\caption{\textbf{Subset and full synthetic test split.} Results of \acron and 3DC$^*$ on the 200 scenes of CountField-Synth used in \cref{tab:main}, and on the full test split.}
\label{tab:full-test}
{\fontsize{7}{8.5}\selectfont
\setlength{\tabcolsep}{1pt}
\begin{tabular*}{\columnwidth}{@{\extracolsep{\fill}}lccccc@{}}
\toprule
Method & Views & Scenes & Acc$_{25}$\kern-.1em{\fontsize{5}{6}\selectfont $\uparrow$} & sMAPE\kern-.1em{\fontsize{5}{6}\selectfont $\downarrow$} & NAE\kern-.1em{\fontsize{5}{6}\selectfont $\downarrow$} \\
\midrule
\multirow{2}{*}{Ours} & 5 & 200 & 68.50 & 20.18 & 0.205 \\
 & 5 & 6000 & 71.85 & 19.72 & 0.219 \\
\multirow{2}{*}{3DC$^*$} & 5 & 200 & 54.00 & 30.03 & 0.324 \\
 & 5 & 6000 & 49.05 & 31.13 & 0.363 \\
\midrule
\multirow{2}{*}{Ours} & 1 & 200 & 53.50 & 28.54 & 0.317 \\
 & 1 & 6000 & 57.48 & 28.35 & 0.360 \\
\multirow{2}{*}{3DC$^*$} & 1 & 200 & 45.00 & 40.69 & 0.416 \\
 & 1 & 6000 & 43.62 & 38.39 & 0.482 \\
\bottomrule
\end{tabular*}}
\end{table}

The synthetic results of \cref{tab:main} are computed on 200 random scenes of the CountField-Synth test split, because evaluating the VLMs on all of them would be too costly. \Cref{tab:full-test} evaluates \acron and 3DC$^*$, whose cost is not an issue, on the full test split as well. On the full split, \acron retains a consistent advantage over 3DC$^*$, while both methods have higher per-scene NAE than on the 200-scene subset.

\subsection{Remaining failure modes}
\label{sup:failure-modes}

\begingroup
\newlength{\failgap}
\setlength{\failgap}{2pt}
\newcommand{\failimage}[2]{%
  \begin{tikzpicture}
    \node[anchor=south west,inner sep=0] (im) at (0,0)
      {\includegraphics[width=\dimexpr(\textwidth-4\failgap)/5\relax]{images/failure_modes/#1.png}};
    \ifx\relax#2\relax\else
      \node[anchor=north west,fill=white,fill opacity=.8,text opacity=1,inner sep=1.5pt,font=\scriptsize]
        at ([xshift=2pt,yshift=-2pt]im.north west) {#2};
    \fi
  \end{tikzpicture}%
}
\begin{figure*}[t]
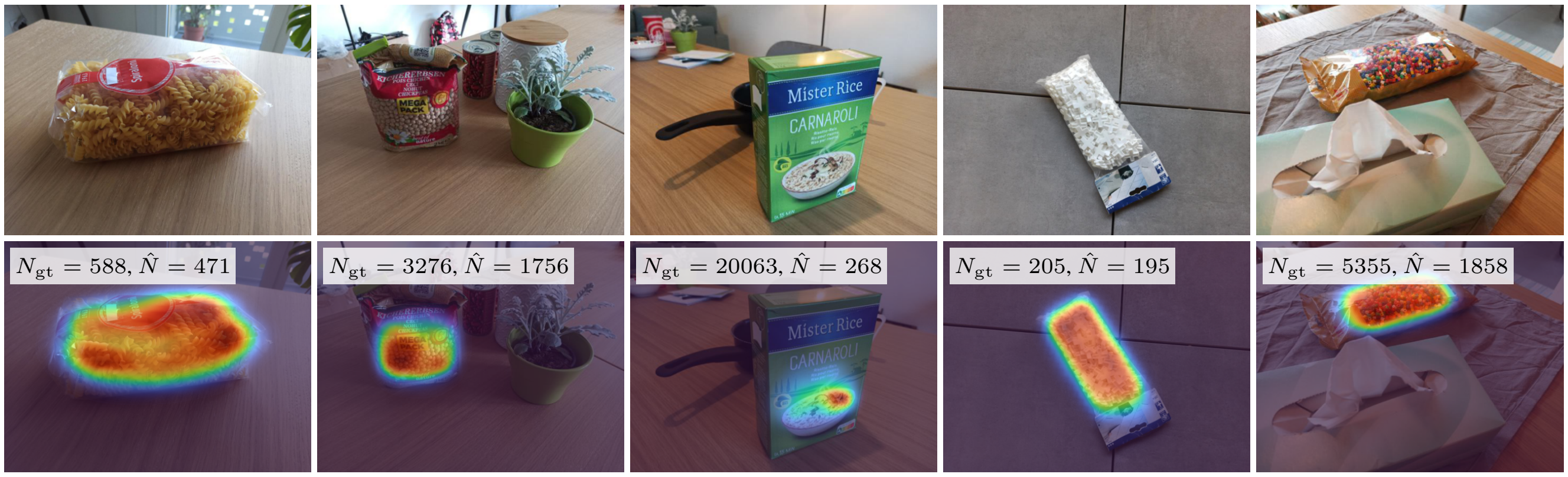

  \centering
  \offinterlineskip
  \failimage{pasta_rgb}{}\hspace{\failgap}%
  \failimage{chickpeas_rgb}{}\hspace{\failgap}%
  \failimage{rice_rgb}{}\hspace{\failgap}%
  \failimage{crosses_rgb}{}\hspace{\failgap}%
  \failimage{diy_rgb}{}\\[\failgap]
  \failimage{pasta_density}{$N_{\mathrm{gt}}=588$, $\hat{N}=471$}\hspace{\failgap}%
  \failimage{chickpeas_density}{$N_{\mathrm{gt}}=3276$, $\hat{N}=1756$}\hspace{\failgap}%
  \failimage{rice_density}{$N_{\mathrm{gt}}=20063$, $\hat{N}=268$}\hspace{\failgap}%
  \failimage{crosses_density}{$N_{\mathrm{gt}}=205$, $\hat{N}=195$}\hspace{\failgap}%
  \failimage{diy_density}{$N_{\mathrm{gt}}=5355$, $\hat{N}=1858$}
  \captionsetup{skip=3pt}
  \caption{\textbf{Scenes with packaging.} The top row shows one input view and the bottom row the corresponding projected predicted density for five packaged scenes of 3DC-Real. \acron receives all five views and their exemplars, and only one view is shown.}
  \label{fig:failure-modes}
\end{figure*}
\endgroup

\begin{table}[h]
\centering
\captionsetup{position=top,skip=3pt}
\caption{\textbf{Counting results on 3DC-Real with and without packaging.} Same predictions as \cref{tab:main}, split into the 50 scenes whose objects are directly visible and the 8 scenes where they are inside packaging.}
\label{tab:packaging-split}
{\fontsize{7}{8.5}\selectfont
\setlength{\tabcolsep}{1pt}
\begin{tabularx}{\columnwidth}{@{}>{\raggedright\arraybackslash}X*{7}{c}@{}}
\toprule
 &  & \multicolumn{3}{c}{Without packaging} & \multicolumn{3}{c}{With packaging} \\
\cmidrule(lr){3-5}\cmidrule(lr){6-8}
Method & Views & Acc$_{25}$\kern-.1em{\fontsize{5}{6}\selectfont $\uparrow$} & sMAPE\kern-.1em{\fontsize{5}{6}\selectfont $\downarrow$} & NAE\kern-.1em{\fontsize{5}{6}\selectfont $\downarrow$} & Acc$_{25}$\kern-.1em{\fontsize{5}{6}\selectfont $\uparrow$} & sMAPE\kern-.1em{\fontsize{5}{6}\selectfont $\downarrow$} & NAE\kern-.1em{\fontsize{5}{6}\selectfont $\downarrow$} \\
\midrule
3DC~\cite{Dumery25b} & 30+ & 24.00 & 60.82 & 0.457 & 0.00 & 92.34 & 0.608 \\
\midrule
\textbf{Ours} & 5 & \textbf{76.00} & \textbf{19.40} & \textbf{0.219} & 37.50 & 62.98 & 0.438 \\
3DC$^*$ & 5 & 50.00 & 38.62 & 0.560 & 25.00 & 102.57 & 2.385 \\
Gemma4 12B~\cite{team2026gemma} & 5 & 11.6 & 88.8 & 0.765 & 17.5 & 124.6 & 0.688 \\
Opus 5.5~\cite{anthropic2026opus55} & 5 & 49.2 & 31.0 & 0.270 & \textbf{47.5} & \textbf{37.6} & \textbf{0.353} \\
Qwen3VL-8B~\cite{bai2025qwen3} & 5 & 6.8 & 126.0 & 0.732 & 15.0 & 137.9 & 0.846 \\
\midrule
\textbf{Ours} & 1 & \textbf{56.00} & \textbf{27.61} & 0.335 & 25.00 & 69.76 & 0.502 \\
Human & 1 & 23.55 & 66.28 & 0.501 & 17.16 & 91.24 & 0.721 \\
Human avg. & 1 & 34.00 & 45.69 & 0.350 & 25.00 & 64.93 & \textbf{0.473} \\
3DC$^*$ & 1 & 38.00 & 45.11 & 0.556 & 25.00 & 108.12 & 3.053 \\
Gemma4 12B~\cite{team2026gemma} & 1 & 11.6 & 90.4 & 0.595 & 15.0 & 120.1 & 0.706 \\
Opus 5.5~\cite{anthropic2026opus55} & 1 & 42.4 & 39.9 & \textbf{0.334} & \textbf{30.0} & \textbf{52.7} & 0.584 \\
Qwen3VL-8B~\cite{bai2025qwen3} & 1 & 8.4 & 113.6 & 0.719 & 12.5 & 118.3 & 0.788 \\
\bottomrule
\end{tabularx}}
\end{table}

Some scenes of 3DC-Real show the objects inside their packaging, such as the bags and the box of \cref{fig:failure-modes}. The objects are then seen only through the packaging, or not at all, which is particularly challenging for our method since it relies on visible cues, namely the size, shape, and arrangement of the visible objects. As discussed in the limitations (\cref{sec:limitations}), these scenes are also among the most occluded, and half of the eight packaged scenes exceed $90\%$ occlusion, up to $99.8\%$ for rice. \acron still counts objects that remain visible through a transparent bag, such as crosses and pasta, but strongly underestimates when an opaque box hides them or when only the front layer of a bag is visible, as for rice, chickpeas, and diy.

VLMs do better in this setting. They often read the weight printed on the package, or even the count itself when it is written on it, as for crosses. \Cref{tab:packaging-split} splits the results of \cref{tab:main} between scenes with and without packaging. On the 50 scenes without packaging, \acron reaches an Acc$_{25}$ of $76.00\%$ with five views, against $49.2\%$ for Opus, whereas on the eight packaged scenes Opus leads with $47.5\%$ against $37.50\%$.

\subsection{Hyperparameter choice}
\label{sup:hyperparameters}

\begin{table}[h]
\centering
\captionsetup{position=top,skip=3pt}
\caption{\textbf{Hyperparameter choice.} Each row changes one setting of our default configuration ($\alpha = 0.04$, $\kappa = 4$, $M = 32^3$) and is retrained from scratch, evaluated with five input views as in \cref{tab:ablation}. $^*$$\mathrm{TV}_{\mathrm{loc}}$ is measured against each row's own target, whose smoothness depends on $\alpha$, so it is not comparable across kernel widths.}
\label{tab:hyperparameters}
{\fontsize{7}{8.5}\selectfont
\setlength{\tabcolsep}{1pt}
\begin{tabularx}{\columnwidth}{@{}>{\raggedright\arraybackslash}X*{8}{c}@{}}
\toprule
 & \multicolumn{4}{c}{3DC-Real~\cite{Dumery25b}} & \multicolumn{4}{c}{CountField-Synth} \\
\cmidrule(lr){2-5}\cmidrule(lr){6-9}
Method & Acc$_{25}$\kern-.1em{\fontsize{5}{6}\selectfont $\uparrow$} & sMAPE\kern-.1em{\fontsize{5}{6}\selectfont $\downarrow$} & NAE\kern-.1em{\fontsize{5}{6}\selectfont $\downarrow$} & Cov\kern-.1em{\fontsize{5}{6}\selectfont $\uparrow$} & Acc$_{25}$\kern-.1em{\fontsize{5}{6}\selectfont $\uparrow$} & sMAPE\kern-.1em{\fontsize{5}{6}\selectfont $\downarrow$} & NAE\kern-.1em{\fontsize{5}{6}\selectfont $\downarrow$} & $\mathrm{TV}_{\mathrm{loc}}$\kern-.1em{\fontsize{5}{6}\selectfont $\downarrow$} \\
\midrule
\textbf{Ours} & \textbf{70.69} & \textbf{25.41} & \textbf{0.249} & 99.85 & 68.50 & 20.18 & 0.205 & 0.378 \\
\midrule
$\alpha = 0.02$ & 58.62 & 26.72 & 0.268 & 99.72 & 71.00 & 20.71 & 0.204 & 0.512$^*$ \\
$\alpha = 0.08$ & 68.97 & 25.96 & 0.256 & \textbf{99.96} & 72.50 & 20.25 & 0.200 & 0.276$^*$ \\
\midrule
$\kappa = 3$ & 65.52 & 27.61 & 0.280 & 99.71 & 70.50 & 20.36 & 0.206 & 0.374 \\
$\kappa = 5$ & 58.62 & 27.86 & 0.270 & 99.88 & \textbf{74.00} & \textbf{19.99} & \textbf{0.199} & 0.381 \\
\midrule
$M = 16^3$ & 55.17 & 28.21 & 0.288 & 99.80 & 69.00 & 20.84 & 0.205 & 0.330 \\
$M = 64^3$ & 63.79 & 28.43 & 0.278 & 99.84 & 68.50 & 21.26 & 0.206 & 0.392 \\
\midrule
w/o spatial loss & \textbf{70.69} & 25.53 & 0.256 & 99.81 & 66.50 & 21.10 & 0.212 & 0.999 \\
w/o mag. loss & 0.00 & 190.18 & 0.974 & 99.88 & 0.00 & 191.48 & 0.976 & 0.342 \\
\bottomrule
\end{tabularx}}
\end{table}

\begin{figure*}[t]
  \centering
  \includegraphics[width=\textwidth]{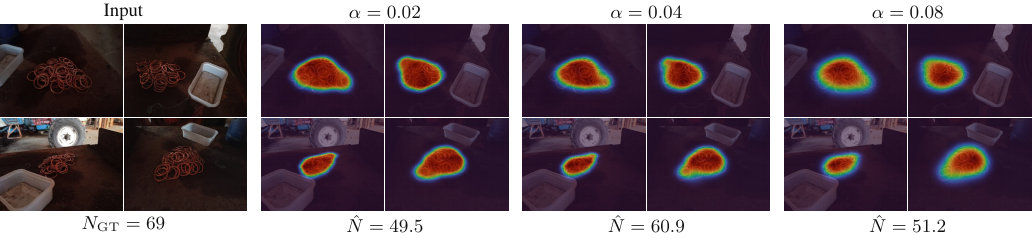}
  \caption{\textbf{Effect of the kernel width on the predicted field.} Four of the five input views of a real capture (left), and the density predicted by three models trained with $\sigma = \alpha\,\lVert \mathbf{r}\rVert$ for $\alpha \in \{0.02, 0.04, 0.08\}$, all other settings being equal. $\alpha = 0.04$ is our default. Overlays show the maximum predicted density along each camera ray, normalized separately for each model with one scale shared across its views, with the turbo colormap at constant opacity and no thresholding. Counts integrate the full 3D density field over all five views.}
  \label{fig:sigma-fields}
\end{figure*}

We vary the settings of the density target and of its discretization one at a time around our default configuration, and retrain each variant from scratch with everything else unchanged. These are the kernel width $\sigma = \alpha\,\lVert \mathbf{r}\rVert$, where $\mathbf{r}$ holds the predicted half-extents of the tight box of object centers, the box margin $\kappa$, and the grid resolution $M$. We also remove each of the two loss terms in turn. Results are reported in \cref{tab:hyperparameters}.

The method is robust to all three settings. Across the six variants, synthetic sMAPE stays within $19.99$ and $21.26$, against $20.18$ for our default, and real sMAPE within $25.96$ and $28.43$, against $25.41$. No variant improves on the default on real data. The finer $64^3$ grid does not help either, which is consistent with the cell-integrated target being mass exact at any resolution, while it costs eight times the memory of $32^3$. A wider kernel ($\alpha = 0.08$) comes closest to the default on real data, while halving it ($\alpha = 0.02$) lowers real Acc$_{25}$ from $70.69$ to $58.62$. \Cref{fig:sigma-fields} shows the impact of $\alpha$ on the shape of the predicted field. A narrow kernel yields a nearly uniform field with sharp boundaries, while a wide kernel yields a smoother field with softer boundaries.

The last two rows show that the two loss terms are not interchangeable. Without the magnitude term, the spatial term only compares normalized fields, so the total mass is unconstrained and counting collapses, while $\mathrm{TV}_{\mathrm{loc}}$ stays at $0.342$. The field is still correctly placed, but arbitrarily scaled. Without the spatial term, counting is only slightly affected but $\mathrm{TV}_{\mathrm{loc}}$ rises to $0.999$, so the model reaches the right total by spreading mass arbitrarily within $\Omega_\kappa$. We keep it because the field, not the count alone, is what makes the prediction interpretable.

\subsection{Additional baselines}
\label{sup:additional-baselines}

To compare with a trivial baseline on this task, we evaluate the mean estimator. For a constant prediction $N_0$, we minimize mean sMAPE, $\frac{1}{S}\sum_s 2|N_0-N_s|/(N_0+N_s)$, with a one-dimensional search over $N_0>0$. This is not generally the arithmetic mean. The synthetic optimum is fit on the $120{,}000$-scene training split and then evaluated on the real test scenes. The real oracle uses those same real labels to choose $N_0$, so it is a diagnostic reference rather than a deployable baseline. On this set, its optimum is $205$, which coincides with the median real count. For comparison, we also show the five-view result of our method from \cref{tab:main}. Results are in \cref{tab:additional-baselines}.

\begin{table}[h]
\centering
\captionsetup{position=top,skip=3pt}
\caption{\textbf{Trivial baselines on 3DC-Real.}}
\label{tab:additional-baselines}
{\fontsize{7}{8.5}\selectfont
\setlength{\tabcolsep}{1pt}
\begin{tabular}{@{}lrrrr@{}}
\toprule
Estimator & Constant $\hat{N}$ & Acc$_{25}$\kern-.1em{\fontsize{5}{6}\selectfont $\uparrow$} & sMAPE\kern-.1em{\fontsize{5}{6}\selectfont $\downarrow$} & NAE\kern-.1em{\fontsize{5}{6}\selectfont $\downarrow$} \\
\midrule
Synthetic arithmetic mean & 699.75 & 15.52 & 107.63 & 5.424 \\
Synthetic sMAPE-optimal constant & 486.00 & 12.07 & 99.25 & 3.632 \\
\midrule
Real oracle sMAPE-optimal constant & 205.00 & 20.69 & 84.54 & 1.414 \\
\midrule
\textbf{Ours (5 views)} & -- & \textbf{70.69} & \textbf{25.41} & \textbf{0.249} \\
\bottomrule
\end{tabular}}
\end{table}

\section{Additional method details}
\label{sup:training}

\subsection{Training details}
\label{sup:training-details}
We train with AdamW, a weight decay of $0.01$, and constant learning rates of $10^{-3}$ for the localization model and $5.5\times10^{-5}$ for the density model. We use a batch size of 8 scenes, gradient clipping at norm 1, mixed precision, and an exponential moving average (EMA) of the weights with decay $0.9998$. For each batch, the number of views $K$ is drawn uniformly from $\{1,\dots,5\}$, and the $K$ views of each scene are drawn at random among its five. Each exemplar is dropped independently with probability $0.25$, and all exemplars of a scene are dropped with probability $0.25$. Training runs for 10 epochs on a single NVIDIA A100 GPU, and we keep the EMA weights of the epoch with the lowest single-view sMAPE on the validation set. The learning rates, the kernel width $\alpha$, and the pinball quantile $\tau$ were selected with a hyperparameter sweep on the validation set, which gave $\alpha = 0.0395$ and $\tau = 0.832$, rounded to $0.04$ and $0.83$ in the main paper. For the finetuned DINOv3 variant of \cref{tab:ablation}, the backbone is trained with a learning rate of $2.7\times10^{-6}$.

\parag{Alignment of the ground truth.} The object positions are known in the frame of the simulation, while \acron operates in the frame of DA3, whose pose and scale are arbitrary. As described in \cref{sec:dataset}, we therefore run DA3 on each synthetic scene and map the object centers into its frame with a similarity transform, estimated by an Umeyama fit~\cite{Umeyama91} between the simulated and the DA3 camera centers. During training only, we discard a scene when this alignment is unreliable, namely when the RMS residual of the camera centers exceeds $7\%$ of the diagonal of the bounding box of the object centers, when the angle between a transformed simulated camera rotation and the DA3 one exceeds $6^\circ$ in any view, or when the focal length predicted by DA3 deviates from the true one by more than $5\%$ in any view. The rotations and focal lengths are not used by the fit, so they provide an independent check of it. A similarity transform cannot be estimated from a single camera center, so when training on a single view, DA3 is still run on the five views, and only its outputs for the selected view are passed to the model.

\parag{Alignment to gravity.} The true gravity $\mathbf{g}$ is the downward vertical of the simulation, mapped into the DA3 frame by the rotation of the same similarity transform, so it is unit-norm and unaffected by the DA3 scale. Given a predicted gravity vector, the axes of the ROI are built as follows. The vertical axis is $\mathbf{u} = -\mathbf{g}$, the first horizontal axis $\mathbf{x}$ is the $x$ axis of the DA3 frame projected onto the plane orthogonal to $\mathbf{u}$ and normalized, with a fallback axis in the rare case where it is nearly vertical, and the second horizontal axis is $\mathbf{u}\times\mathbf{x}$.
Aligning the box with gravity rather than with the DA3 axes, which are arbitrary with respect to the scene, makes it tighter and helps the model understand that objects are often found underneath others.

\subsection{Mass conservation}
\label{sup:mass}
Each cell value $\rho_m$ is the exact integral of the Gaussians of \cref{eq:density} over that cell, so $\sum_m \rho_m \Delta v = \int_\Omega \rho(\bx)\,d\bx$ holds at any grid resolution and for any $\sigma$. The only approximation in \cref{eq:discrete} is the mass of the Gaussian tails falling outside $\Omega$. This is one of the reasons that $\Omega_\kappa$ grows the box of object centers by $\kappa\sigma$ along each axis, rather than by a fraction of its extents: the centers of a single layer of objects are nearly coplanar, and a relative margin would then stay close to zero along the vertical axis. For the ground-truth box, every object center lies at least $\kappa\sigma$ from each face of $\Omega_\kappa$, so each Gaussian loses at most $1-(1-2\Phi(-\kappa))^3 < 2\times10^{-4}$ of its mass for $\kappa = 4$, where $\Phi$ is the standard normal CDF. With predicted boxes, localization errors add to this loss, and on CountField-Synth $\Omega_\kappa$ retains on average $99.39\%$ of the target mass.

\subsection{Model details}
\label{sup:model-details}
\parag{Inputs.} We use the \texttt{DA3-GIANT-1.1} checkpoint of DA3 and run it pose-free, on synthetic and real images alike, so that it estimates the camera poses and intrinsics of all input views jointly with their depth. For DINOv3, the images are resized to $384\times512$ pixels. We use the ViT-L/16 checkpoint pretrained on LVD-1689M, kept frozen, which yields a $24\times32$ grid of patch features. The localization model reads this grid directly, while the density model interpolates it to the resolution of the DA3 geometry, as described below. Exemplar crops are cut from the full-resolution image, padded to a $224\times224$ square, encoded by the same DINOv3 backbone, and mean-pooled over their patches.

\parag{Reference frame.} DA3 reconstructs each scene with an arbitrary origin and scale, so both models express 3D quantities relative to an anchor $\mathbf{a}$ and a length unit $L$ computed from their inputs. The anchor is the mean DA3 point inside the exemplar boxes or, when no exemplar is given, the median DA3 point of a central patch spanning a quarter of the image height and width, averaged over views. The length unit $L$ is the median distance from the camera centers to $\mathbf{a}$.

\parag{Exemplar descriptor.} The localization and density models encode the exemplars with the same architecture and separate weights. Each exemplar box is described by its DINOv3 appearance and by geometric channels that represent its relative position $\mathbf{p} = (\bar{\bx}-\mathbf{a})/L$ of the mean DA3 point $\bar{\bx}$ inside the box and its norm, the width and height of the box as fractions of the image. A two-layer MLP of width 128 embeds each exemplar, mean and max pooling aggregate the exemplars of a scene, and a linear layer projects the result to 64 channels.

\parag{Localization model.} The localization model predicts a center in the form of an offset $\Delta\bc$ from the mean DA3 point, log extents $\boldsymbol{\ell}$, and an unnormalized gravity vector, from which $\hat{\bc}_\Omega = \mathbf{a} + L\,\Delta\bc$, $\hat{\mathbf{e}} = L\exp(\boldsymbol{\ell})$, and $\hat{\mathbf{g}}$ is obtained by normalization. Each DINOv3 token is described by its appearance projected to 64 channels, the relative position $\mathbf{p} = (\bx-\mathbf{a})/L$ of the corresponding DA3 point $\bx$ and its norm, its normalized image coordinates, the log DA3 confidence, the camera offset $(\mathbf{o}_k-\mathbf{a})/L$ of its view. A shared two-layer MLP of width 128 embeds each token. Max and attention pooling aggregate the tokens of each view, a linear layer maps the result to 192 channels, and max and attention pooling then aggregate the views. The resulting scene descriptor is concatenated with the exemplar descriptor and passed to a head MLP of width 256 with nine outputs, namely $\Delta\bc$, $\boldsymbol{\ell}$, and the gravity. The bias of $\boldsymbol{\ell}$ is initialized to $0.2$, so that the initial box tends to be on the large side, and that of the gravity output to the mean gravity of the training set.

\parag{Density model.} The per-view embeddings $\mathbf{h}_{mk}$ are sampled from a 2D map computed for each view at the $128\times128$ resolution of the DA3 geometry. DINOv3 features projected to 32 channels and bilinearly upsampled to this resolution are concatenated with the RGB values, the relative DA3 points $(\bx_{ij}-\mathbf{a})/L$, and the log DA3 confidence, then processed by two blocks of $3\times3$ convolution, GroupNorm, and GELU with 32 channels. Besides the pooled view features, each voxel receives its normalized position in $\Omega_\kappa$ and the logarithm of the ratio between its side length and $\sigma$ along each axis. The FiLM layers are initialized to the identity, so that the exemplar conditioning starts as a no-op. The final $1\times1\times1$ convolution predicts two channels per voxel, a gate logit $z_m$ and a log-magnitude $w_m$, and the density is $\hat\rho(\bx_m) = \operatorname{sigmoid}(z_m)\exp(w_m)/|\Omega_\kappa|$, where $|\Omega_\kappa|$ is the volume of the ROI.

\parag{Model size.} The localization and density models have $0.57$M and $1.81$M learnable parameters, including their exemplar encoders, for $2.38$M in total, against $303$M for the frozen DINOv3 backbone.

\subsection{Baseline details}
We re-run 3DC on 3DC-Real with its released code. For 3DC$^*$, we reuse CountField's synthetic training split, DA3 and DINOv3 features, visual exemplar encoder, and permutation-invariant pooling over views and exemplars. A 128-unit MLP replaces the localization and density heads and predicts occupancy $\hat\gamma$ and the scale-free volume ratio $\widehat{V_\mathrm{s}/V_\mathrm{o}}$, giving $\hat{N}=\hat\gamma\,\widehat{V_\mathrm{s}/V_\mathrm{o}}$. We supervise these factors with L1 occupancy loss and relative L1 volume-ratio loss, and also apply the log-count L1 loss. Targets are taken directly from the synthetic annotations. Training uses the learning rate of CountField's density model, batch size, epoch budget, optimizer settings, and validation-based checkpoint selection. We evaluate with the same one- and five-view inputs and exemplars. The VLMs use the prompts described in \cref{sup:vlm-evaluation}. Human annotations come from the 3DC~\cite{Dumery25b} dataset, where at least 30 participants guessed the total number of objects in each scene.

\subsection{{Visualizing 3D density fields}}
\label{sup:density-visualization}
To visualize a predicted 3D density field in an input image, we cast a ray through each pixel using the corresponding DA3 camera. Along the part of the ray inside the predicted ROI, we sample the field at 256 uniformly spaced locations using trilinear interpolation and retain the maximum density, $M_k(u)=\max_j\hat{\rho}(\bx_{k,u,j})$, where $k$ indexes the view, $u$ the pixel, and $\bx_{k,u,j}$ the sampled 3D points. Rays that miss the ROI receive zero. We do not stop rays at the observed surface, so the projection includes density inferred behind visible objects and container walls. We divide these maps by their maximum over all rendered views of the same scene, using one shared linear scale per scene. The normalized values are mapped through the Turbo colormap, from dark blue at low density through green and yellow to red at high density, and blended over the RGB image with constant opacity 0.5. This maximum projection highlights where dense regions occur without accumulating density along longer ray paths. All reported counts are obtained by integrating the original 3D field, independently of this visualization.

\begingroup
\newlength{\famhalf}
\setlength{\famhalf}{\dimexpr(\textwidth-10pt)/2\relax}
\newlength{\famimg}
\setlength{\famimg}{\dimexpr(\famhalf-48pt-4pt)/3\relax}
\newcommand{\famrow}[2]{%
  \hbox to \famhalf{%
    \includegraphics[width=\famimg]{images/synthetic_families/train/#1/cam_000.jpg}\hskip2pt%
    \includegraphics[width=\famimg]{images/synthetic_families/train/#1/cam_001.jpg}\hskip2pt%
    \includegraphics[width=\famimg]{images/synthetic_families/train/#1/cam_002.jpg}%
    \hskip6pt\raisebox{0.5\famimg}{\footnotesize $N=#2$}\hfil%
  }%
  \vskip2pt%
}
\begin{figure*}[t]
  \centering
  \hbox to \textwidth{%
    \vbox{%
      \offinterlineskip
      \famrow{D1_scene_12679}{4}%
      \famrow{D1_scene_12681}{14}%
      \famrow{D1_scene_12683}{35}%
    }%
    \hfil%
    \vbox{%
      \offinterlineskip
      \famrow{D3_scene_4995}{376}%
      \famrow{D3_scene_4999}{1128}%
      \famrow{D3_scene_5003}{2028}%
    }%
  }%
  \captionsetup{skip=3pt}
  \caption{\textbf{Incremental filling.} Two training scenes, each rendered at three stages of the filling process, from the first stage (top) to the last (bottom), with the first three of the five views. The container, the object class, the surroundings and the cameras stay fixed, and only the number of objects poured into the container grows. Left: from $4$ to $35$ objects. Right: from $376$ to $2{,}028$ objects.}
  \label{fig:incremental_filling}
\end{figure*}
\endgroup

\begin{figure*}[t]
  \centering
  \includegraphics[width=\textwidth]{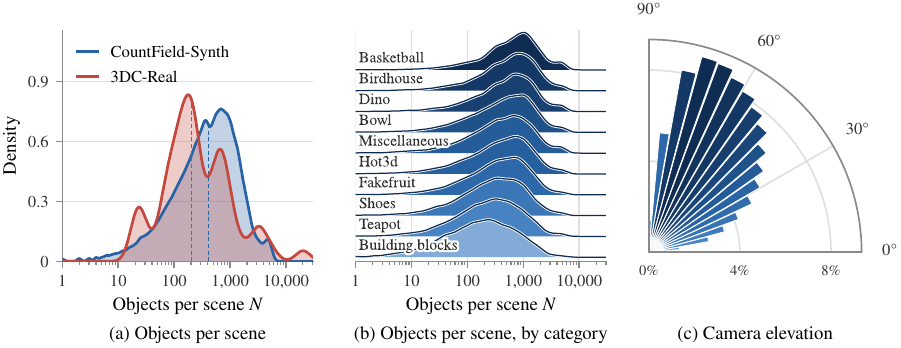}
  \captionsetup{skip=3pt}
  \caption{\textbf{Statistics of the CountField-Synth training split.}
  (a) Distribution of the number of objects per scene, as a kernel density over $\log N$, against the scenes of 3DC-Real. Dashed lines mark the medians.
  (b) The same distribution for the ten most frequent object categories, sorted and shaded by their median count.
  (c) Elevation of the cameras above the floor, the radius giving the share of views.}
  \label{fig:dataset-statistics}
\end{figure*}

\section{Large scale synthetic dataset}
\label{sup:suppl}
\subsection{Data generator}

The generator is a Blender script driven by a configuration file, and the extension to stacked scenes reuses the asset sampling, material and rendering code of MixCount while replacing the placement stage. A container mesh is sampled from a weighted pool of asset groups, among which a \texttt{no\_container} entry of weight $0.1$ leaves the objects to pile up on the open floor. The count is an outcome of the filling process, which runs at most $25$ batches of $1$ to $400$ objects. Each batch is baked over $130$ frames with two solver substeps, noticeably longer than in the 2D setting since objects have to settle into a pile rather than onto a plane, and we never interrupt a bake early. A final pass lets the whole assembly relax once filling has stopped, so that no object is left in mid-air or interpenetrating a neighbor. Objects are discarded when their bounding box leaves the container footprint or drops below the floor. No visibility test takes part in this decision. 

Alongside the renders, we export the pose of every retained object together with one canonical template mesh per class, so that the full arrangement, including the buried interior, can be reconstructed. We also record the packing density $\gamma$, the summed volume of the objects over the volume of the convex hull of the stack, whose median is $0.205$ over the training split. Together with the ratio $V_\mathrm{s}/V_\mathrm{o}$ between that hull volume and the volume of a single object, it provides the supervision of 3DC$^*$. As in the 2D setting we also scatter a small number of distractor objects on the floor around the container. They are drawn from the same asset pools, kept clear of the counted objects by a margin on their bounding boxes, rejected when they would cover more than a quarter of any view, and recorded separately in the annotations so that they clutter the image without ever entering the count. 
Since filling proceeds in batches, intermediate states of the same container are worth
rendering too. Once a scene is complete, more objects are poured into it and the result is
rendered again, up to ten times, so that the container, the object class and the
surroundings are shared while the count grows, as shown in \cref{fig:incremental_filling}.
This provides scenes that differ almost only in how deep the stack goes, which is exactly
the quantity the occluded interior hides. All stages of a scene are assigned to the same
split since they share the same object class, so near duplicates never leak between training and evaluation.

\subsection{Dataset statistics}

The dataset contains $120{,}000$ training scenes, $6{,}000$ validation scenes, and $6{,}000$ test scenes. Each scene is rendered from five viewpoints, yielding $600{,}000$ training images and $30{,}000$ images in each of the validation and test splits. The complete dataset therefore comprises $132{,}000$ scenes and $660{,}000$ RGB images.

In the training split, filling stops at a randomly drawn batch in $79.3\%$ of the scenes, when the stack reaches the delimiter placed above the container in $17.9\%$, and at the limit of $25$ batches in $2.3\%$. A scene receives a median of $4$ batches, with a median of $115$ objects per batch, and $91.2\%$ of the poured objects are kept, the others being discarded by the geometric test described above.

The training split holds $83{,}052{,}959$ objects in total, from $1$ to $6{,}707$ per scene, with a median of $412$ and a mean of $692$. For comparison, 3DC-Real ranges from $19$ to $20{,}063$ objects per scene, with a median of $205$ (\cref{fig:dataset-statistics}a). The count distribution is similar across object categories (\cref{fig:dataset-statistics}b), so the category alone does not determine the count. The objects are poured into $275$ distinct container meshes, or onto the bare floor in the $7.4\%$ of scenes without a container, and the scenes are lit by $3{,}196$ environment maps over $857$ floor textures. The cameras have a median elevation of $54^\circ$ above the floor, with $90\%$ of the views between $16^\circ$ and $81^\circ$ (\cref{fig:dataset-statistics}c), and a field of view between $25^\circ$ and $70^\circ$. The median view does not show $31.9\%$ of the objects of its scene, and $27.2\%$ of all objects are visible in none of the five views.

\section{Additional benchmarking details}

\subsection{Vision-Language-Models evaluation}
\label{sup:vlm-evaluation}
\parag{Prompt design.}
We evaluate five prompts with increasingly explicit counting instructions.
P1 (\texttt{howmany}) asks for a count without further guidance.
P2 (\texttt{estimate}) additionally considers occluded objects.
P3 (\texttt{total}) explicitly requests the total count, including partially or completely hidden objects.
P4 (\texttt{total\_reason}) further introduces step-by-step reasoning.
P5 (\texttt{visible\_hidden}) instead decomposes counting
into the number $v$ of visible objects and the estimated
number $h$ of hidden objects per visible one, yielding $\hat N=v(1+h)$.

For each scene view, we crop a close-up of one example object from that view, using the same exemplar boxes as \acron,
and prepend these crops to the input images as visual exemplars. Each prompt has single-view and multi-view variants,
containing one and $n$ scene views, respectively, in addition to one exemplar per view. The prompts explicitly distinguish the exemplar from the scene images to be counted.

In the prompt definitions below, $\langle\textit{object}\rangle$ and
$\langle\textit{objects}\rangle$ denote the singular and plural target names, while $\langle n\rangle$ denotes
the number of scene views, excluding the exemplar. Shared fragments are expanded verbatim, with separate
definitions for single-view and multi-view settings where applicable.

\begin{table*}[h]
\centering
\caption{\textbf{VLM prompt templates with visual exemplars.}
Each prompt is shown for single-view and multi-view
counting. One cropped exemplar per scene view is prepended
to the scene images and excluded from the count; $k$ is the
number of exemplars, which equals the number of views $n$
unless a view has no exemplar annotation.
Shared fragments below are expanded verbatim.}
\label{tab:vlm-prompts}

\begingroup

\newcommand{\vlmtt}[1]{%
  {\fontencoding{T1}\ttfamily #1}}
\newcommand{\vlmvar}[1]{%
  {\normalfont$\langle$\textit{#1}$\rangle$}}

\fontsize{7.1}{8.2}\selectfont
\setlength{\tabcolsep}{0pt}
\renewcommand{\arraystretch}{1.03}

\begin{tabularx}{\dimexpr\textwidth-3pt\relax}
{@{}>{\raggedright\arraybackslash}X
@{\hspace{11pt}}
>{\raggedright\arraybackslash}X@{}}

\toprule

\multicolumn{2}{@{}l}{
  {\fontsize{8.2}{9}\selectfont
   \textbf{P1 \quad howmany}}
  \quad \emph{Plain question}
} \\

\textbf{$n$ views} & \textbf{1 view} \\
\cmidrule(r){1-1}\cmidrule(l){2-2}

\vlmtt{\vlmvar{exemplar\_n}
The other \vlmvar{n} images show the same
\vlmvar{objects} from different viewpoints.
How many \vlmvar{objects} are there in total?}
&
\vlmtt{\vlmvar{exemplar\_1}
How many \vlmvar{objects} are there in total?}
\\

\addlinespace[3pt]\midrule

\multicolumn{2}{@{}l}{
  {\fontsize{8.2}{9}\selectfont
   \textbf{P2 \quad estimate}}
  \quad \emph{Occlusion-aware estimate}
} \\

\textbf{$n$ views} & \textbf{1 view} \\
\cmidrule(r){1-1}\cmidrule(l){2-2}

\vlmtt{\vlmvar{exemplar\_n}
\vlmvar{views}
Estimate the number of \vlmvar{objects},
counting each \vlmvar{object} once even
if it appears in several images,
and including the ones you cannot see
in any image because they are underneath
or behind others, or inside a container.
Answer with a single integer only.}
&
\vlmtt{\vlmvar{exemplar\_1}
Estimate the number of \vlmvar{objects}
in the second image, including the ones
you cannot see because they are underneath
or behind others, or inside a container.
Answer with a single integer only.}
\\

\addlinespace[3pt]\midrule

\multicolumn{2}{@{}l}{
  {\fontsize{8.2}{9}\selectfont
   \textbf{P3 \quad total}}
  \quad \emph{Explicit total count}
} \\

\textbf{$n$ views} & \textbf{1 view} \\
\cmidrule(r){1-1}\cmidrule(l){2-2}

\vlmtt{\vlmvar{exemplar\_n}
\vlmvar{task\_n} \vlmvar{finish}}
&
\vlmtt{\vlmvar{exemplar\_1}
\vlmvar{task\_1} \vlmvar{finish}}
\\

\addlinespace[3pt]\midrule

\multicolumn{2}{@{}l}{
  {\fontsize{8.2}{9}\selectfont
   \textbf{P4 \quad total\_reason}}
  \quad \emph{Step-by-step reasoning}
} \\

\textbf{$n$ views} & \textbf{1 view} \\
\cmidrule(r){1-1}\cmidrule(l){2-2}

\vlmtt{\vlmvar{exemplar\_n}
\vlmvar{task\_n} \vlmvar{reason}}
&
\vlmtt{\vlmvar{exemplar\_1}
\vlmvar{task\_1} \vlmvar{reason}}
\\

\addlinespace[3pt]\midrule

\multicolumn{2}{@{}l}{
  {\fontsize{8.2}{9}\selectfont
   \textbf{P5 \quad visible\_hidden}}
  \quad \emph{Structured decomposition}
} \\

\textbf{$n$ views} & \textbf{1 view} \\
\cmidrule(r){1-1}\cmidrule(l){2-2}

\vlmtt{\vlmvar{exemplar\_n}
\vlmvar{views}
Reply only with JSON:
\{"visible": <\vlmvar{v\_n}>,
"hidden\_per\_visible": <\vlmvar{h\_n}>\}}
&
\vlmtt{\vlmvar{exemplar\_1}
Reply only with JSON:
\{"visible": <\vlmvar{v\_1}>,
"hidden\_per\_visible": <\vlmvar{h\_1}>\}}
\\

\bottomrule
\end{tabularx}

\par\vspace{3pt}\noindent

\setlength{\tabcolsep}{3pt}

\begin{tabularx}{\dimexpr\textwidth-3pt\relax}
{@{}l>{\raggedright\arraybackslash}X@{}}

\multicolumn{2}{@{}l}{
  \textbf{Shared fragments}
} \\

\vlmvar{exemplar\_1} &
\vlmtt{The first image is a close-up of
one example \vlmvar{object}.}
\\

\vlmvar{exemplar\_n} &
\vlmtt{The first \vlmvar{k} images are close-ups of
one example \vlmvar{object} each.}
\\

\vlmvar{hidden} &
\vlmtt{including the ones that are partially or
completely hidden (underneath or behind others,
or inside a container)}
\\

\vlmvar{reason} &
\vlmtt{Reason step by step, then give your best
estimate. End with exactly one line:
Total: <integer>}
\\

\vlmvar{views} &
\vlmtt{The other \vlmvar{n} images show the same
\vlmvar{objects} from \vlmvar{n}
different viewpoints.}
\\

\vlmvar{task\_1} &
\vlmtt{How many \vlmvar{objects} are there in total
in the second image? Count every \vlmvar{object},
\vlmvar{hidden}.}
\\

\vlmvar{task\_n} &
\vlmtt{\vlmvar{views}
How many \vlmvar{objects} are there in total?
Count every \vlmvar{object} once, even if it
appears in several images, \vlmvar{hidden}.}
\\

\vlmvar{finish} &
\vlmtt{Give your best estimate of the total number.
Answer with a single integer only.}
\\

\vlmvar{v\_1} &
\vlmtt{number of \vlmvar{objects} you can
at least partly see in the second image}
\\

\vlmvar{v\_n} &
\vlmtt{number of \vlmvar{objects} you can
at least partly see in at least one image,
each counted once}
\\

\vlmvar{h\_1} &
\vlmtt{for each visible \vlmvar{object},
how many more are completely hidden
under or behind the others;
0 if there is only one layer}
\\

\vlmvar{h\_n} &
\vlmtt{for each visible \vlmvar{object},
how many more are completely hidden in
all the images, under or behind the others;
0 if there is only one layer}
\\

\end{tabularx}\par

\endgroup
\end{table*}

\begin{table*}[h]
\centering
\begingroup
\colorlet{plcolor}{black}
\captionsetup{position=top,skip=3pt}

\caption{\textbf{VLM counting results across prompts with visual exemplars.}
We report Acc$_{25}$ (\%, $\uparrow$), sMAPE (\%, $\downarrow$), and
NAE ($\downarrow$).
Qwen3-VL-8B, Gemma 4 12B and Opus receive the prompt together with
one exemplar crop per view, prepended to the scene images.
Time (s, $\downarrow$) is measured once on an A100-80GB for
open-weight models and through the official API for Opus.
Avg. averages the five prompts.}
\label{tab:vlm-prompt-results}

\fontsize{7.2}{8.2}\selectfont
\setlength{\tabcolsep}{0.9pt}
\renewcommand{\arraystretch}{1.06}

\newcommand{\best}[1]{\textbf{#1}}
\newcommand{\mhead}[1]{\textbf{#1}}
\newcommand{\realdata}[1]{%
  \shortstack[l]{\textbf{3DC-Real}\\\textit{#1}}}
\newcommand{\synthdata}[1]{%
  \shortstack[l]{\textbf{CountField-}\\\textbf{Synth}\\\textit{#1}}}

\begin{tabular*}{0.98\textwidth}{@{\extracolsep{\fill}}ll*{4}{cccc}@{}}
\toprule
& & \multicolumn{4}{c}{\textbf{Qwen3-VL-8B}}
    & \multicolumn{4}{c}{\textbf{Gemma 4 12B}}
    & \multicolumn{4}{c}{\textbf{Opus-M}}
    & \multicolumn{4}{c}{\textbf{Opus-H}} \\
\cmidrule(lr){3-6}
\cmidrule(lr){7-10}
\cmidrule(lr){11-14}
\cmidrule(l){15-18}
\textbf{Dataset} & \textbf{Prompt}
& \mhead{Acc$_{25}$} & \mhead{sMAPE} & \mhead{NAE} & \mhead{Time}
& \mhead{Acc$_{25}$} & \mhead{sMAPE} & \mhead{NAE} & \mhead{Time}
& \mhead{Acc$_{25}$} & \mhead{sMAPE} & \mhead{NAE} & \mhead{Time}
& \mhead{Acc$_{25}$} & \mhead{sMAPE} & \mhead{NAE} & \mhead{Time} \\
\midrule

\multirow[c]{6}{*}{\realdata{5 views}}
& P1
& 6.9 & 141.8 & 0.789 & 13.7
& 8.6 & 127.8 & 0.725 & 24.3
& 36.2 & 49.0 & \best{0.385} & \best{13.1}
& \best{39.7} & \best{42.3} & 0.408 & 17.5 \\
& P2
& 10.3 & 99.2 & 0.617 & \best{3.1}
& 13.8 & 77.8 & 0.528 & 18.9
& \best{51.7} & \best{28.1} & \best{0.265} & 4.9
& 43.1 & 31.4 & 0.305 & 6.6 \\
& P3
& 10.3 & 110.6 & 0.661 & \best{3.1}
& 8.6 & 82.4 & 0.549 & 19.0
& 51.7 & \best{30.0} & 0.275 & 4.9
& \best{53.4} & 31.0 & \best{0.267} & 6.3 \\
& P4
& 8.6 & 117.7 & 0.779 & 31.3
& 20.7 & 74.8 & 0.515 & 42.2
& 48.3 & \best{28.1} & \best{0.248} & \best{11.0}
& \best{58.6} & 28.5 & 0.257 & 14.5 \\
& P5
& 3.4 & 169.1 & 0.891 & \best{3.7}
& 10.3 & 105.6 & 1.454 & 70.5
& \best{56.9} & \best{24.4} & \best{0.232} & 5.5
& 44.8 & 29.2 & 0.280 & 8.6 \\
\cmidrule(l){2-18}
& \textbf{Avg.}
& 7.9 & 127.7 & 0.747 & 11.0
& 12.4 & 93.7 & 0.754 & 35.0
& \best{49.0} & \best{31.9} & \best{0.281} & \best{7.9}
& 47.9 & 32.5 & 0.304 & 10.7 \\

\addlinespace[3pt]\midrule
\multirow[c]{6}{*}{\realdata{1 view}}
& P1
& 13.8 & 122.7 & 0.703 & 5.7
& 3.4 & 138.3 & 0.784 & \best{4.8}
& 27.6 & 57.8 & 0.456 & 10.1
& \best{32.8} & \best{54.0} & \best{0.427} & 11.3 \\
& P2
& 6.9 & 96.2 & 0.620 & \best{0.8}
& 17.2 & 80.1 & 0.532 & 3.3
& \best{44.8} & 37.4 & 0.357 & 3.9
& \best{44.8} & \best{35.2} & \best{0.326} & 4.5 \\
& P3
& 12.1 & 90.3 & 0.574 & \best{0.8}
& 8.6 & 89.9 & 0.587 & 3.3
& 43.1 & 38.1 & 0.338 & 3.7
& \best{53.4} & \best{31.7} & \best{0.280} & 4.7 \\
& P4
& 12.1 & 91.7 & 0.808 & 19.1
& 22.4 & 63.7 & 0.481 & 19.9
& \best{46.6} & \best{35.2} & \best{0.317} & \best{8.9}
& 37.9 & 39.0 & 0.369 & 10.4 \\
& P5
& 0.0 & 170.2 & 0.937 & \best{1.4}
& 8.6 & 100.3 & 0.667 & 30.4
& 41.4 & 39.9 & 0.372 & 5.0
& \best{44.8} & \best{38.5} & \best{0.359} & 6.4 \\
\cmidrule(l){2-18}
& \textbf{Avg.}
& 9.0 & 114.2 & 0.728 & \best{5.6}
& 12.1 & 94.5 & 0.610 & 12.3
& 40.7 & 41.7 & 0.368 & 6.3
& \best{42.8} & \best{39.7} & \best{0.352} & 7.5 \\

\addlinespace[3pt]\midrule
\multirow[c]{6}{*}{\synthdata{5 views}}
& P1
& 2.0 & 167.4 & 0.887 & 22.2
& 4.0 & 170.8 & 0.891 & 24.7
& \best{28.0} & 69.9 & 0.477 & \best{11.7}
& \best{28.0} & \best{67.0} & \best{0.460} & 14.3 \\
& P2
& 4.5 & 151.6 & 0.823 & 8.5
& 7.0 & 135.0 & 0.759 & 19.4
& 34.0 & 52.0 & 0.421 & \best{5.0}
& \best{39.0} & \best{49.7} & \best{0.386} & 5.7 \\
& P3
& 4.5 & 153.8 & 0.830 & 8.6
& 7.5 & 138.3 & 0.773 & 19.3
& 33.5 & 57.8 & 0.422 & \best{4.8}
& \best{39.0} & \best{53.3} & \best{0.398} & 6.6 \\
& P4
& 1.5 & 161.6 & 0.868 & 35.9
& 7.5 & 134.1 & 0.758 & 46.6
& \best{33.0} & \best{54.2} & \best{0.408} & \best{10.5}
& 31.0 & 54.4 & 0.429 & 13.1 \\
& P5
& 1.5 & 181.1 & 0.935 & 9.2
& 2.5 & 167.5 & 0.880 & 47.8
& \best{40.0} & 48.5 & \best{0.422} & \best{5.8}
& 39.0 & \best{47.7} & 0.427 & 7.4 \\
\cmidrule(l){2-18}
& \textbf{Avg.}
& 2.8 & 163.1 & 0.869 & 16.9
& 5.7 & 149.1 & 0.812 & 31.5
& 33.7 & 56.5 & 0.430 & \best{7.6}
& \best{35.2} & \best{54.4} & \best{0.420} & 9.4 \\

\addlinespace[3pt]\midrule
\multirow[c]{6}{*}{\synthdata{1 view}}
& P1
& 3.0 & 164.2 & 0.873 & 5.4
& 1.5 & 156.6 & 0.852 & \best{4.5}
& 14.0 & 99.5 & 0.614 & 9.6
& \best{17.0} & \best{97.5} & \best{0.598} & 10.1 \\
& P2
& 3.0 & 156.0 & 0.847 & \best{1.6}
& 6.5 & 132.5 & 0.755 & 3.3
& \best{28.0} & 70.8 & \best{0.487} & 3.6
& 26.0 & \best{67.7} & 0.490 & 4.0 \\
& P3
& 3.0 & 154.8 & 0.843 & \best{1.6}
& 5.5 & 136.2 & 0.774 & 3.3
& \best{23.0} & 72.3 & 0.497 & 4.3
& 22.0 & \best{70.6} & \best{0.488} & 4.6 \\
& P4
& 3.0 & 152.4 & 0.834 & 15.1
& 5.0 & 121.2 & 0.748 & 20.4
& \best{24.5} & \best{75.0} & \best{0.500} & \best{8.4}
& 20.0 & 75.4 & 0.507 & 9.9 \\
& P5
& 1.0 & 187.4 & 0.956 & \best{2.1}
& 3.0 & 161.0 & 1.840 & 16.1
& \best{28.0} & 67.4 & 0.490 & 4.8
& \best{28.0} & \best{66.1} & \best{0.483} & 6.2 \\
\cmidrule(l){2-18}
& \textbf{Avg.}
& 2.6 & 163.0 & 0.870 & \best{5.2}
& 4.3 & 141.5 & 0.994 & 9.5
& \best{23.5} & 77.0 & 0.518 & 6.1
& 22.6 & \best{75.5} & \best{0.513} & 6.9 \\

\bottomrule
\end{tabular*}%

\endgroup
\end{table*}

\parag{VLM baseline results.}
We evaluate Qwen3-VL-8B, Gemma~4 12B, and Claude Opus~5.5 (medium/high reasoning effort) on
\textit{3DC-Real} and \textit{CountField-Synth}, using the same one and five-view settings as the other baselines. Each scene is evaluated independently, with one exemplar crop per view, as for \acron. For single-view evaluation, only the first scene view and its exemplar are provided, while all five views and their exemplars are jointly provided for multi-view evaluation.

The open-weight models run in FP32 using their official chat template, without system prompts. Qwen3-VL uses the original image resolution, while  Gemma 4 uses 1120 visual tokens per image, with thinking disabled. Opus is queried through the official API with extended thinking enabled, without tools or conversation history. The open-weight models are limited to 2048 output tokens, and Opus to 32{,}000.
Inference times are measured on a single A100-80GB for open-weight models and through the official API for Opus.

In \cref{tab:vlm-prompt-results}, the best prompt varies across models. P1 gives the highest sMAPE for Opus in every setting and for Gemma in three of the four, whereas P5 is the worst prompt for Qwen in all four.
P4 gives Gemma its lowest sMAPE in all four settings, at the cost of longer inference than P1 to P3.

\parag{Reasoning effort.} Surprisingly, raising the reasoning effort of Opus from medium to high barely changes its accuracy. With five views on 3DC-Real, the high setting is even slightly worse, with an Acc$_{25}$ of $47.9\%$ against $49.0\%$ and an sMAPE of $32.5$ against $31.9$. In the three other settings, it lowers sMAPE by at most $2.1$ points and raises Acc$_{25}$ by at most $2.1$ points, except on CountField-Synth with one view, where its Acc$_{25}$ is lower ($22.6\%$ against $23.5\%$). Meanwhile, the high setting is $1.1$ to $1.4$ times slower. Additional reasoning therefore does not seem to help. We therefore report the medium setting in \cref{tab:main}, which is as accurate and faster.

\parag{Parsing.}
We apply the same deterministic, rule-based parser to all models. For P1-P3, the free-text parser normalizes numerical expressions (including number words, multipliers, and range midpoints), filters incidental numbers such as view indices and measurements, and prioritizes explicit estimates, answer labels, and concluding statements. Explicit absence of target objects is interpreted as zero. For P4, we extract the last valid \texttt{Total:} line, falling back to free-text parsing if absent. For P5, we extract \texttt{visible} ($v$) and \texttt{hidden\_per\_visible} ($h$), computing $\hat N=\operatorname{round}(v(1+h))$. The parser tolerates minor JSON formatting errors and uses the first parseable element when $h$ is a list, but does not fall back if either field is invalid. We do not manually correct implausible predictions, unparseable responses are assigned $\hat N=0$ rather than excluded from evaluation.

\subsection{Real test set} The scenes of 3DC-Real contain 30 to 84 views each. We keep five views per scene, selected by farthest-point sampling on the COLMAP camera centers and seeded with the view of the first exemplar. In some scenes, we replaced some of the selected views by hand to ensure that the objects are sufficiently visible. We draw one exemplar box by hand in each of the five views. These five views and their exemplars are the same for \acron and for every baseline evaluated with one or five views, so the selection favors no method. 3DC instead receives all the views of each scene, as its reconstruction requires.

\setbox0\hbox{%
\includegraphics{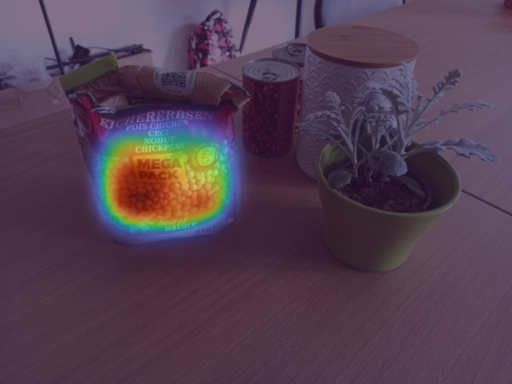}%
\includegraphics{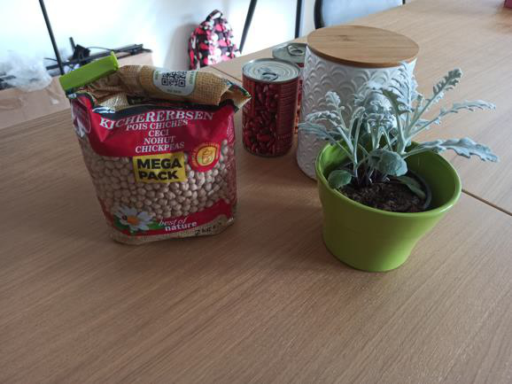}%
\includegraphics{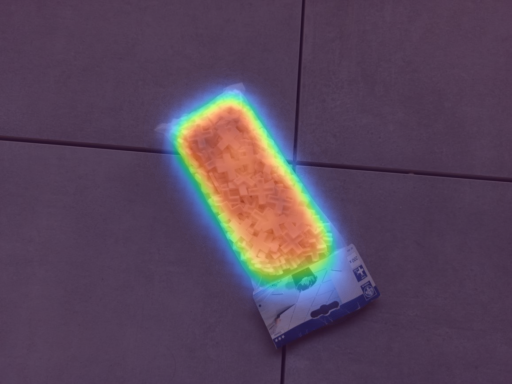}%
\includegraphics{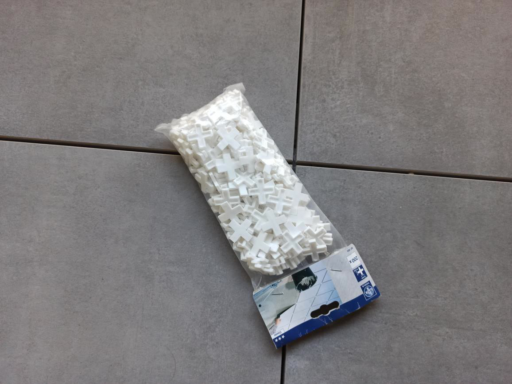}%
\includegraphics{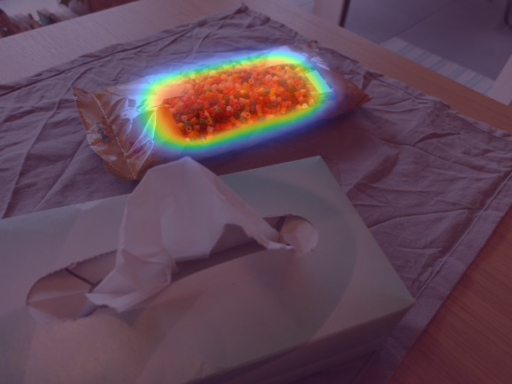}%
\includegraphics{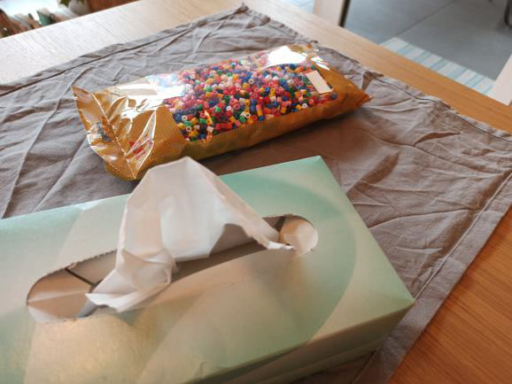}%
\includegraphics{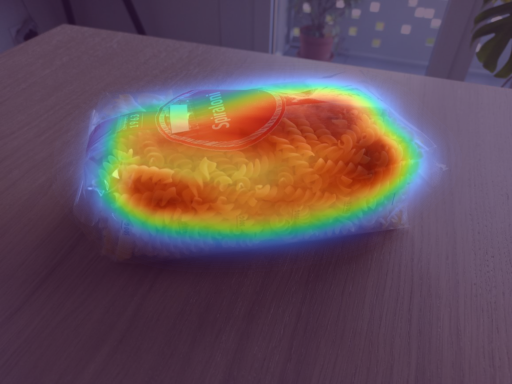}%
\includegraphics{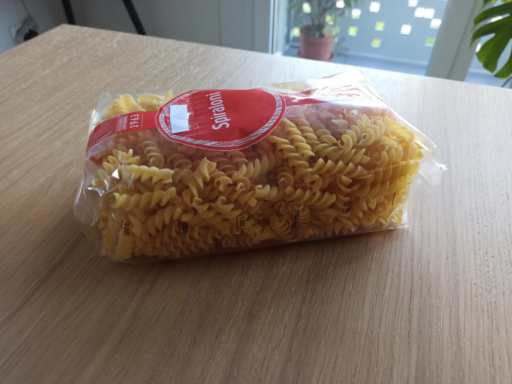}%
\includegraphics{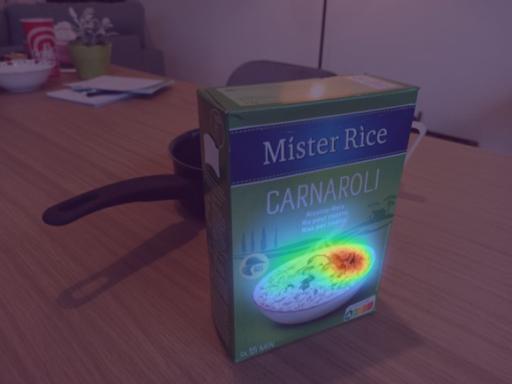}%
\includegraphics{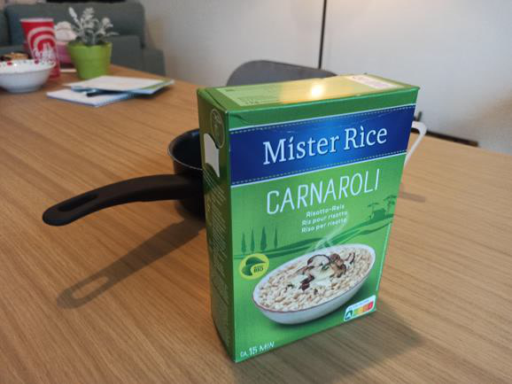}%
\includegraphics{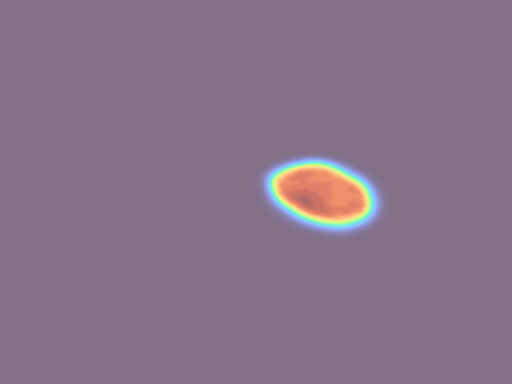}%
\includegraphics{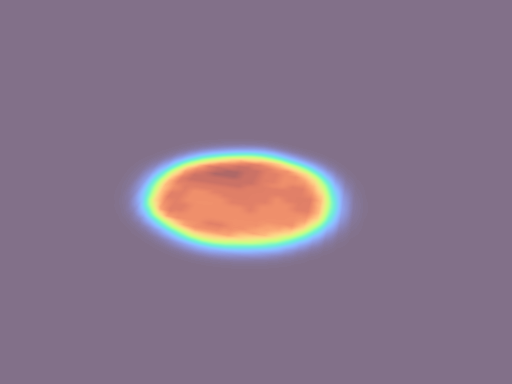}%
\includegraphics{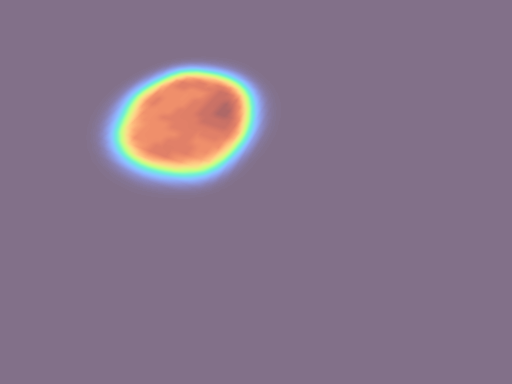}%
\includegraphics{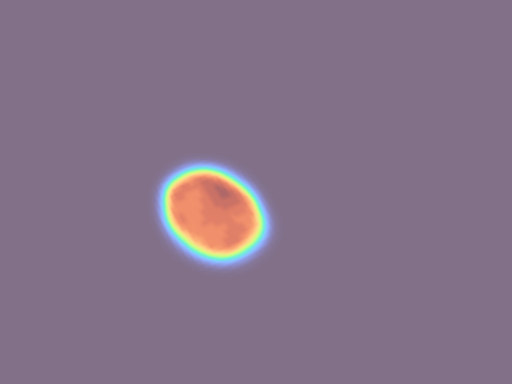}%
\includegraphics{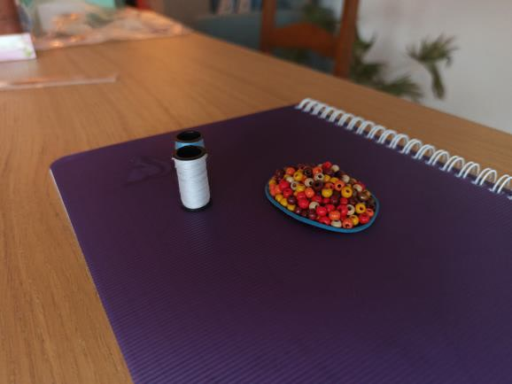}%
\includegraphics{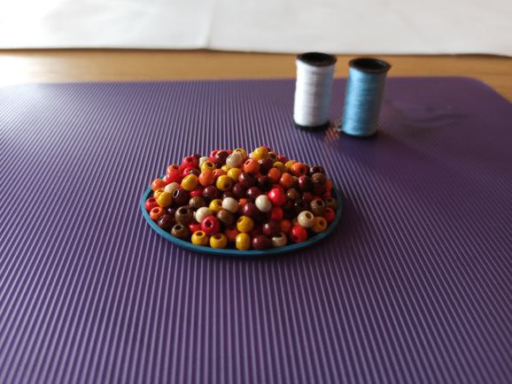}%
\includegraphics{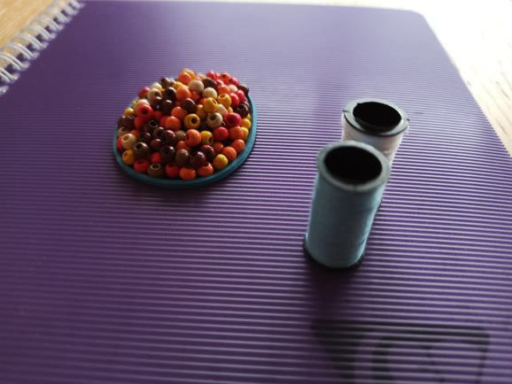}%
\includegraphics{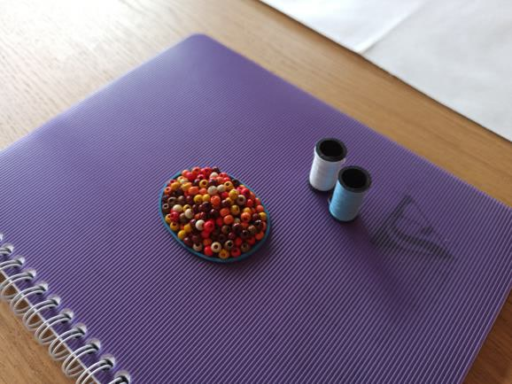}%
\includegraphics{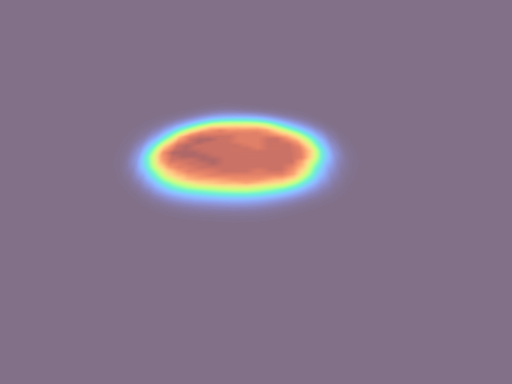}%
\includegraphics{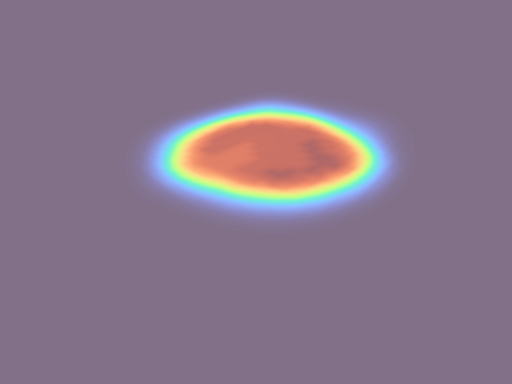}%
\includegraphics{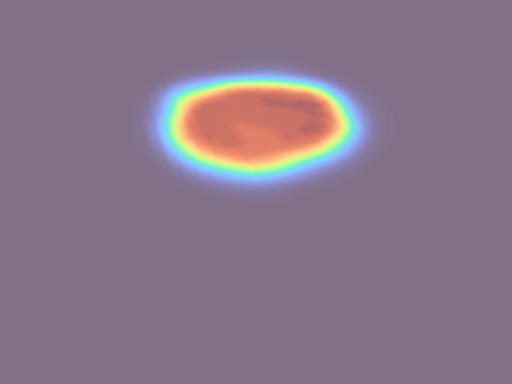}%
\includegraphics{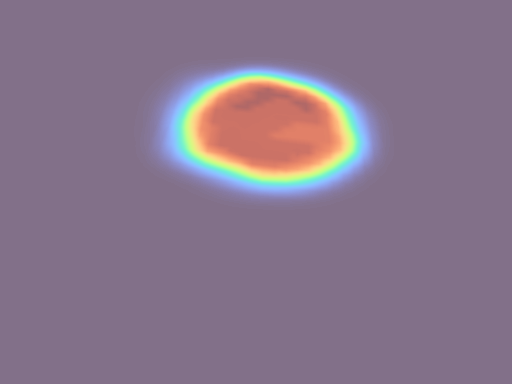}%
\includegraphics{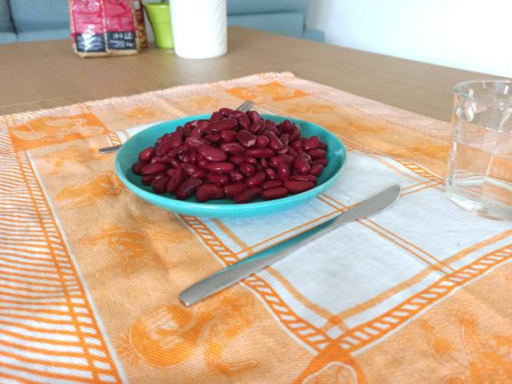}%
\includegraphics{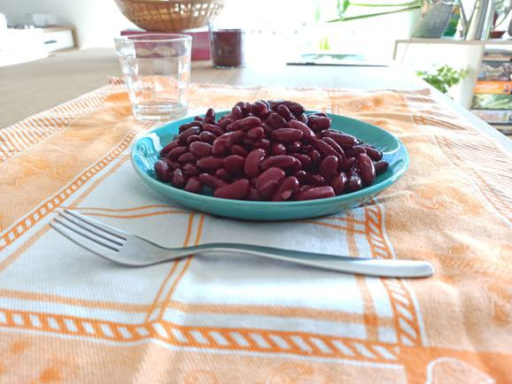}%
\includegraphics{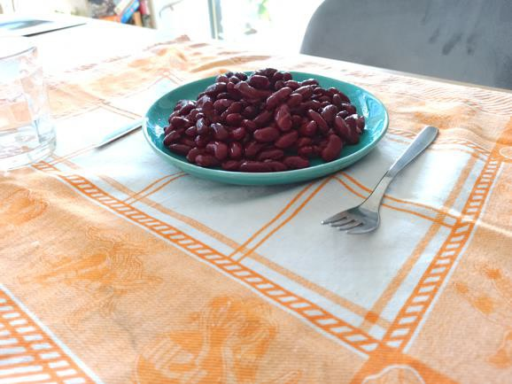}%
\includegraphics{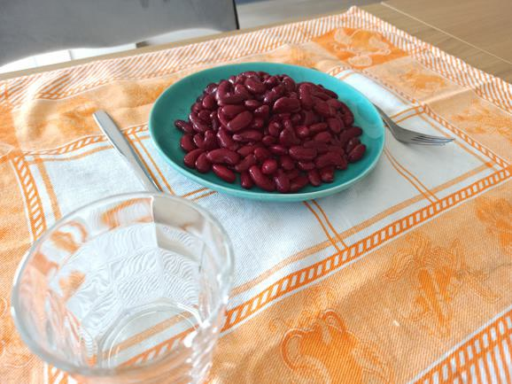}%
\includegraphics{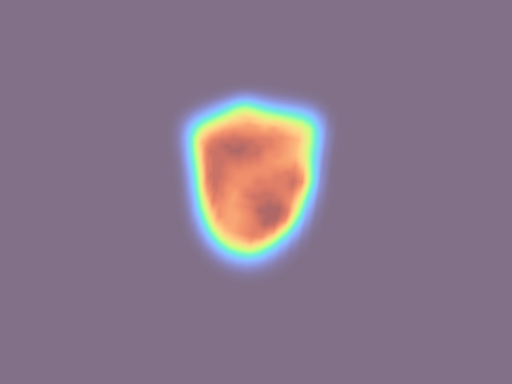}%
\includegraphics{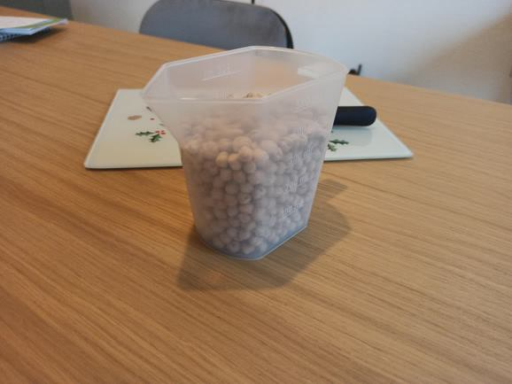}%
\includegraphics{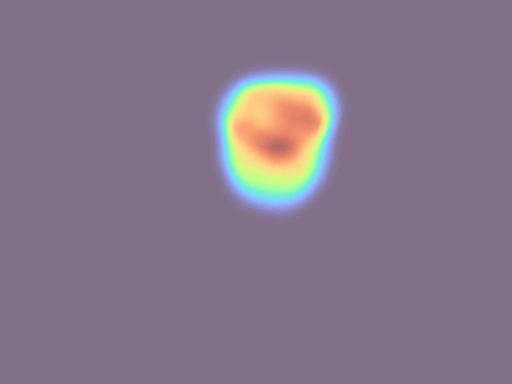}%
\includegraphics{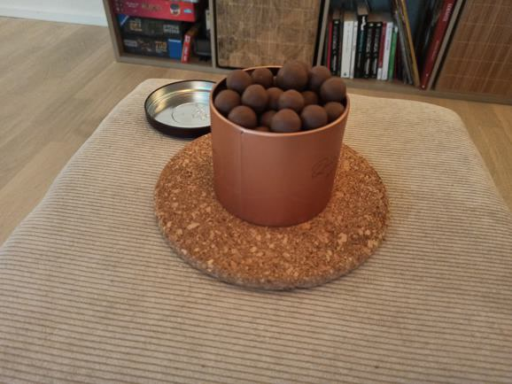}%
\includegraphics{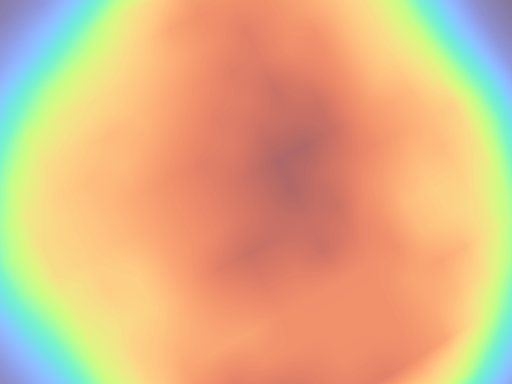}%
\includegraphics{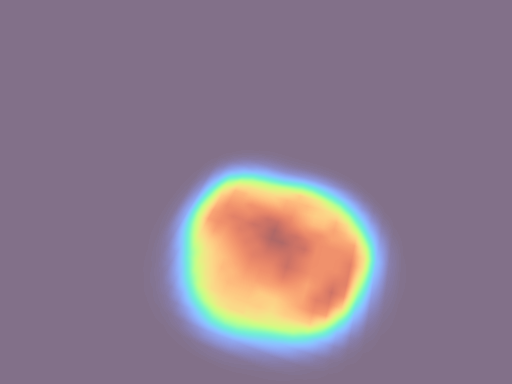}%
\includegraphics{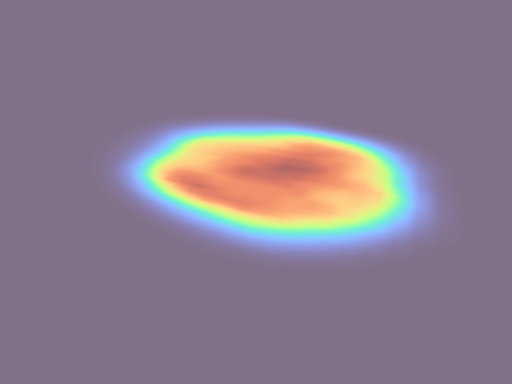}%
\includegraphics{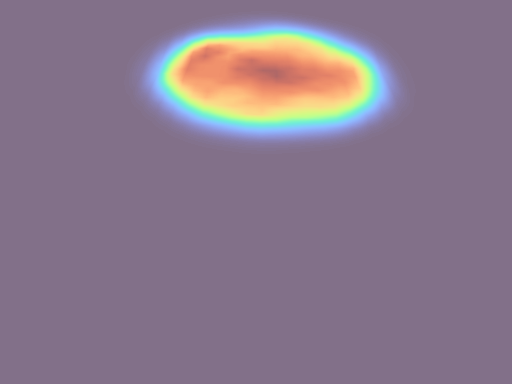}%
\includegraphics{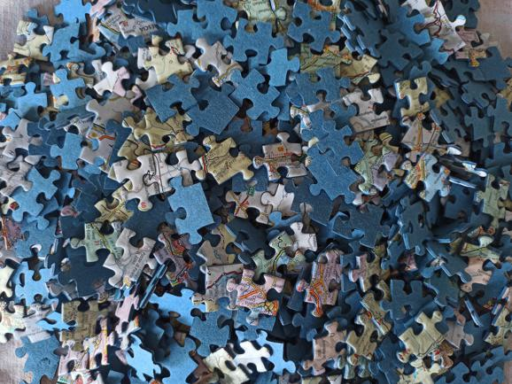}%
\includegraphics{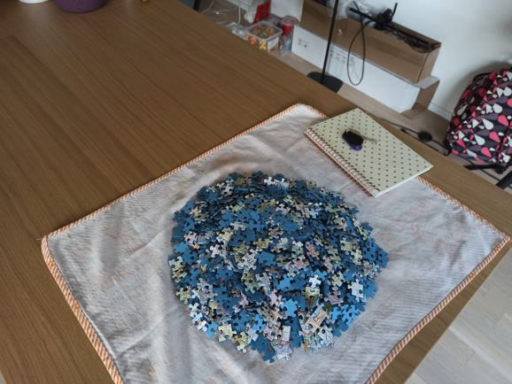}%
\includegraphics{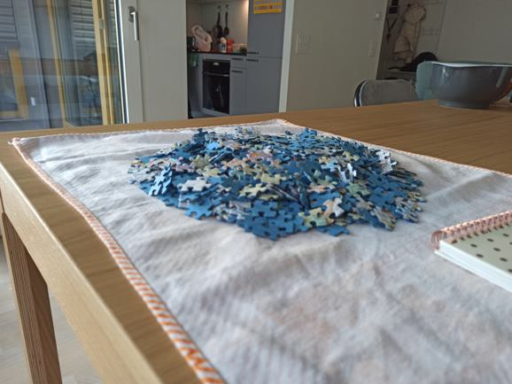}%
\includegraphics{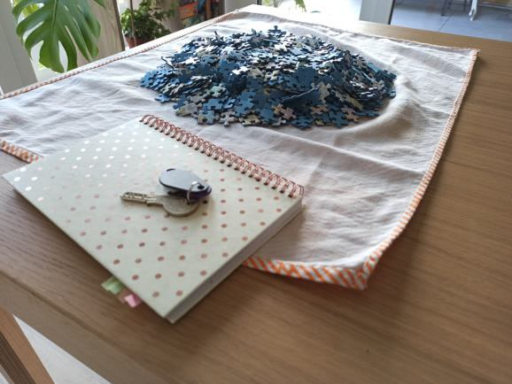}%
\includegraphics{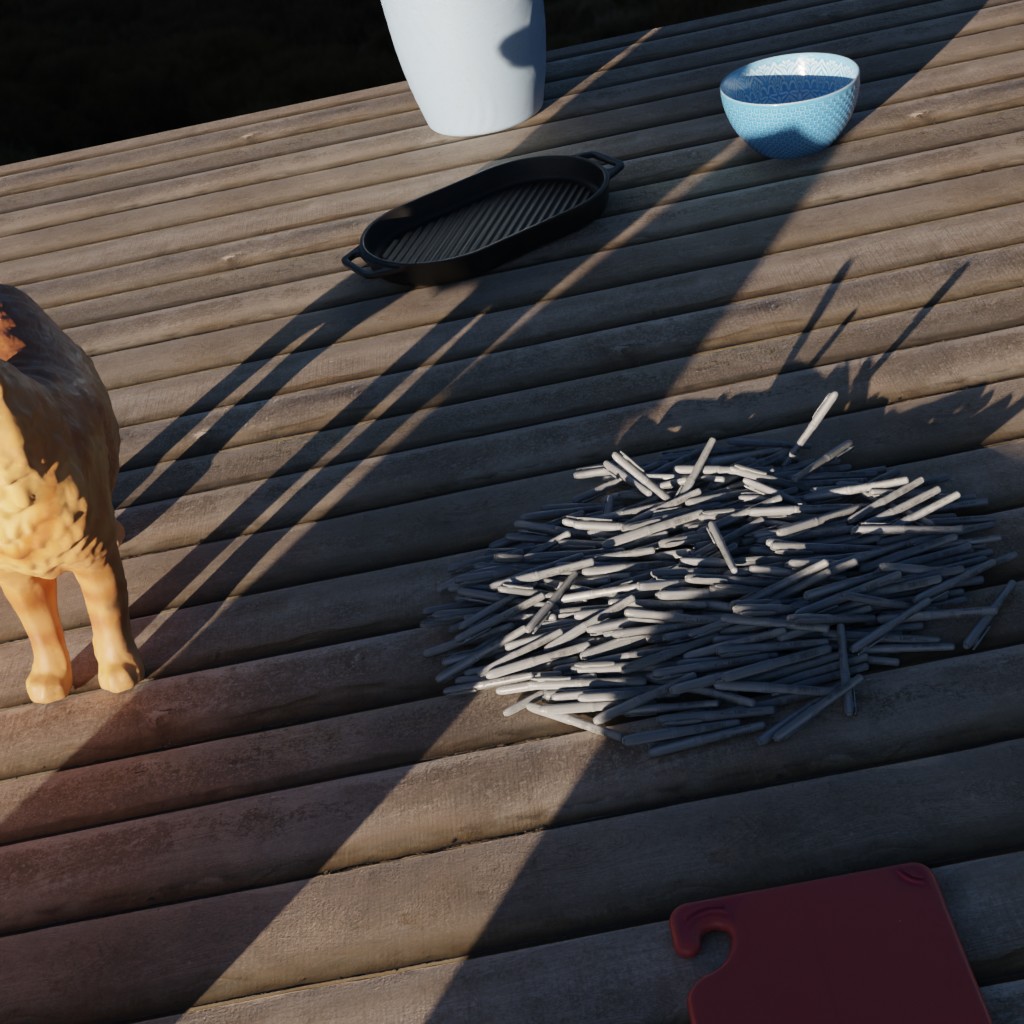}%
\includegraphics{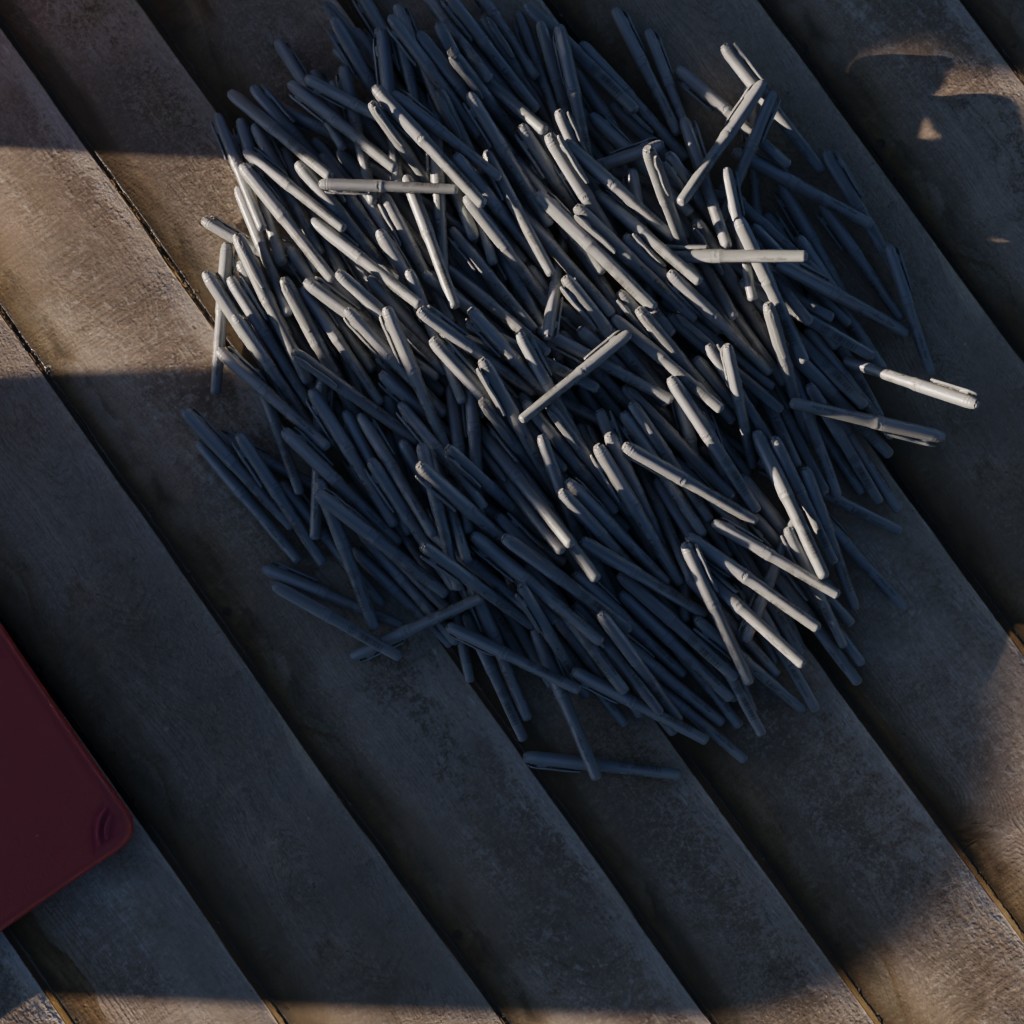}%
\includegraphics{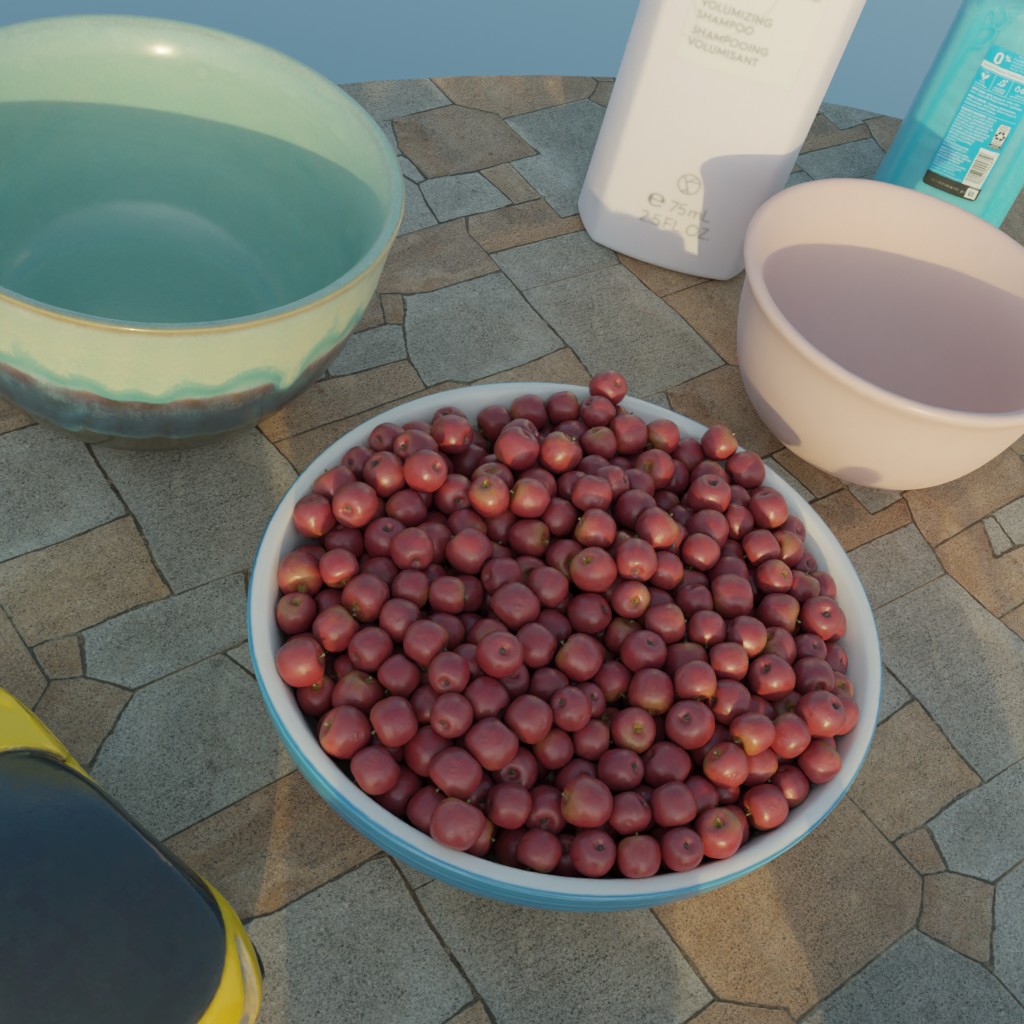}%
\includegraphics{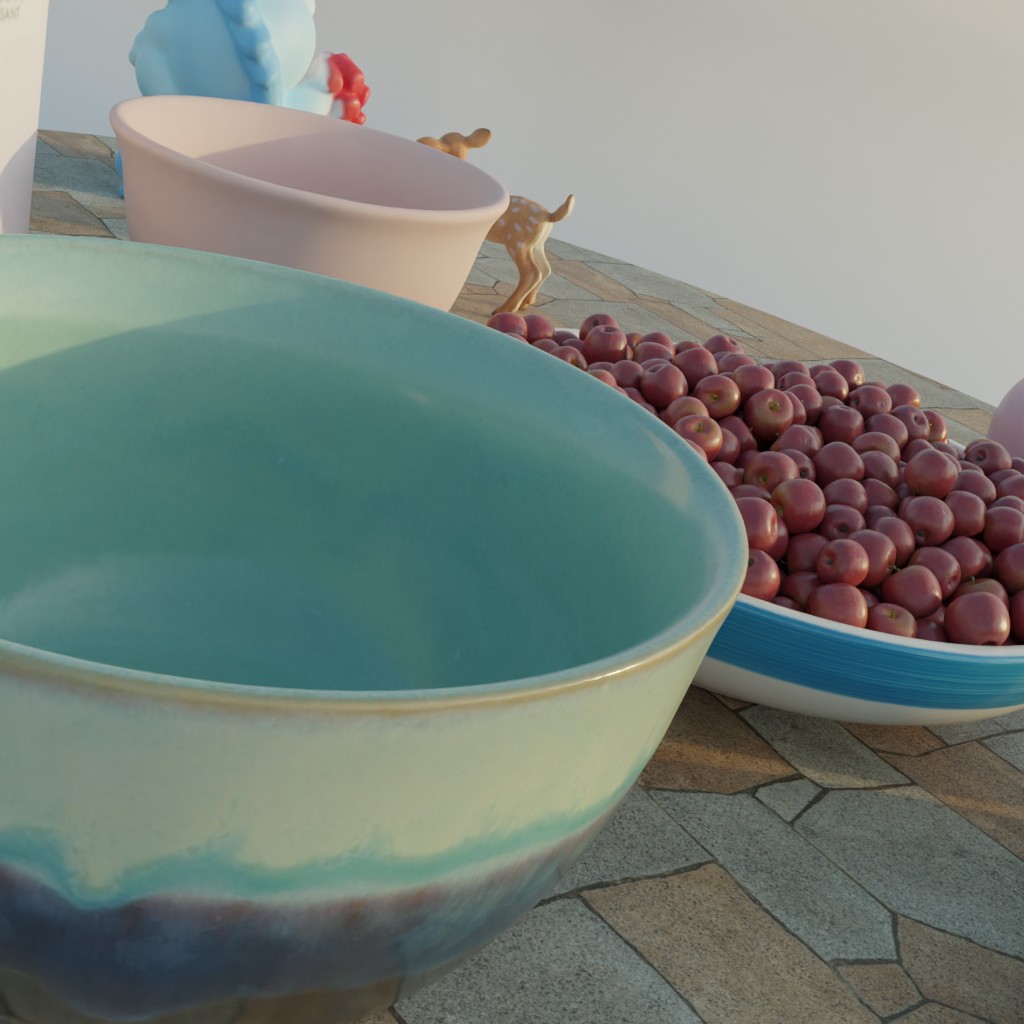}%
\includegraphics{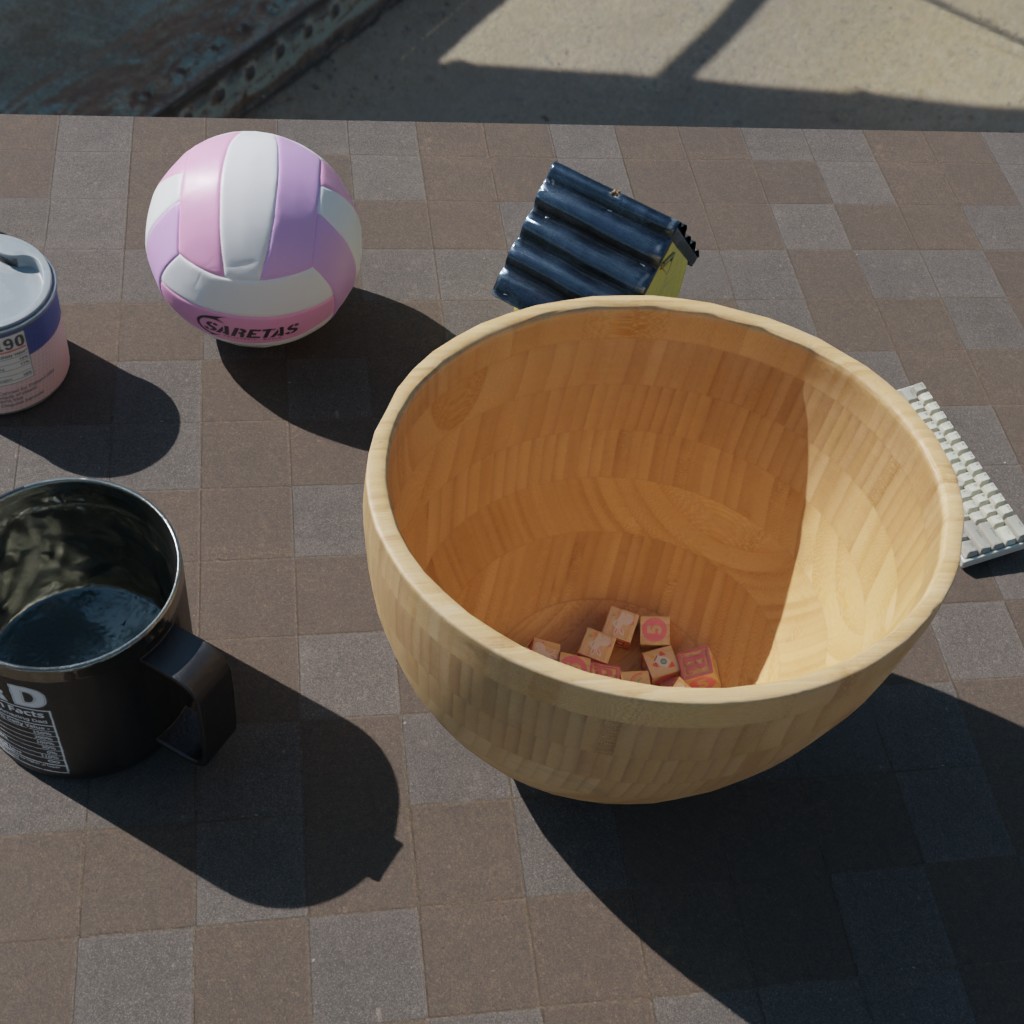}%
\includegraphics{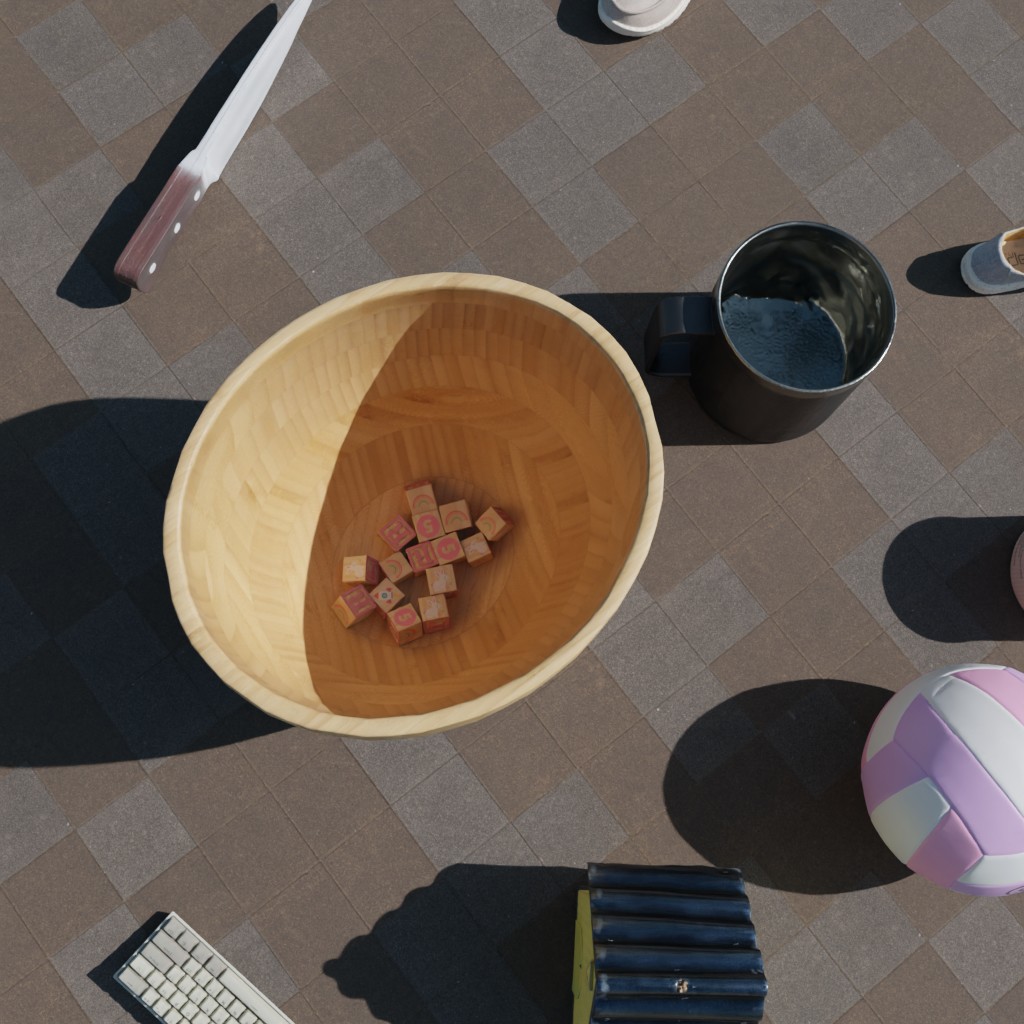}%
\includegraphics{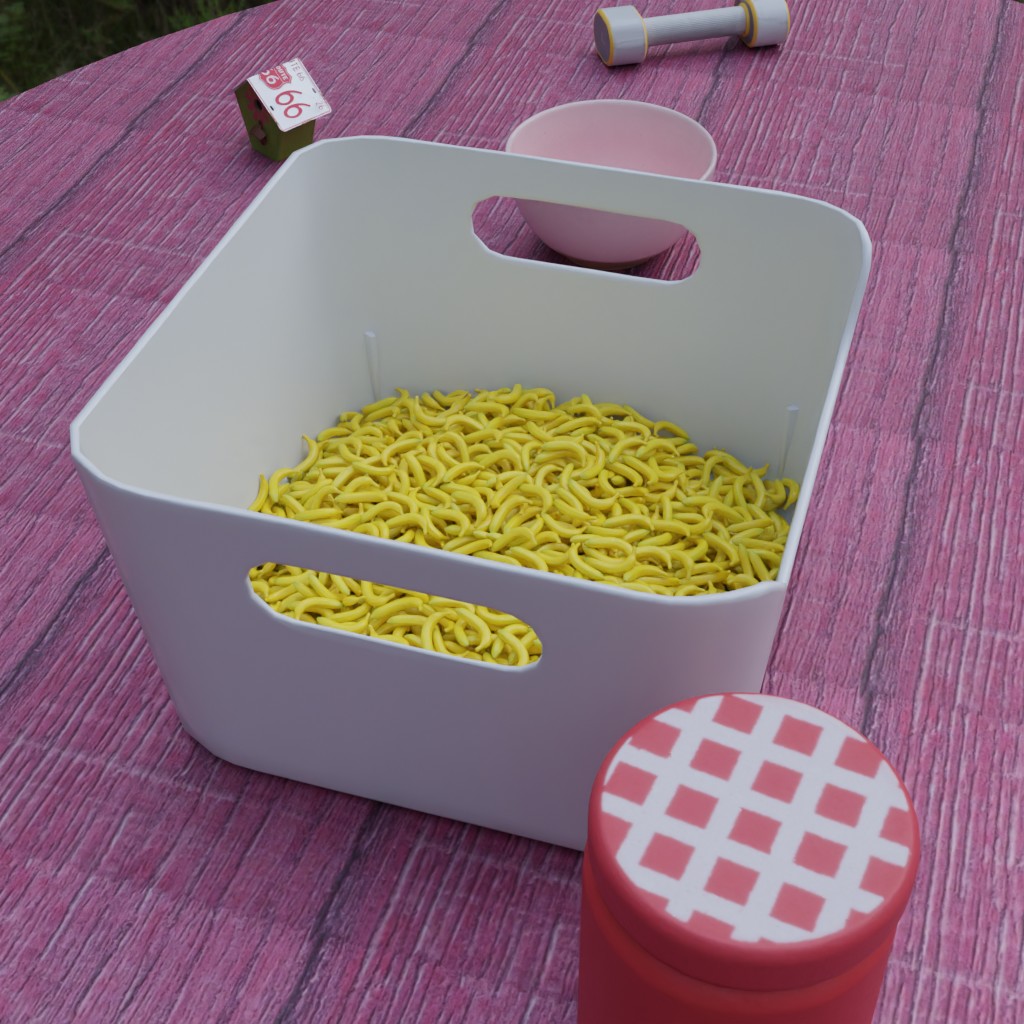}%
\includegraphics{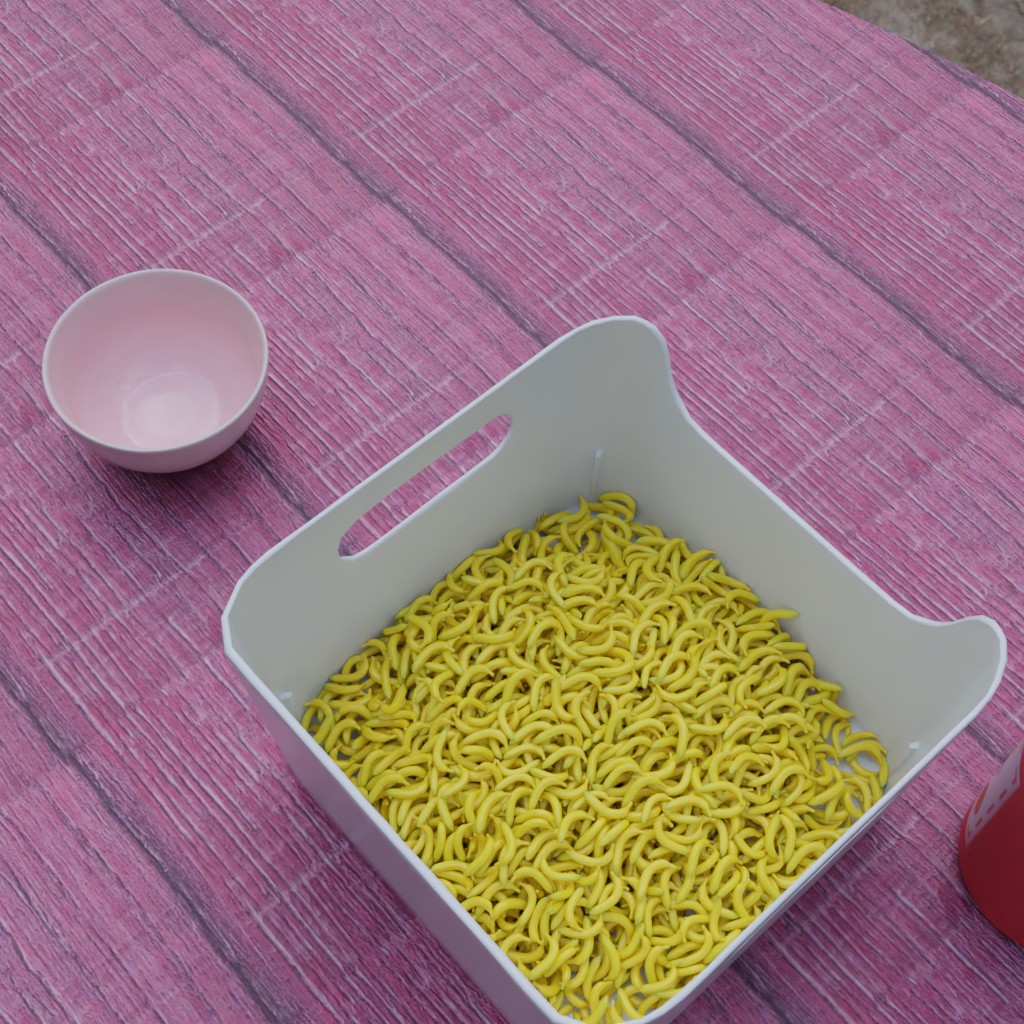}%
\includegraphics{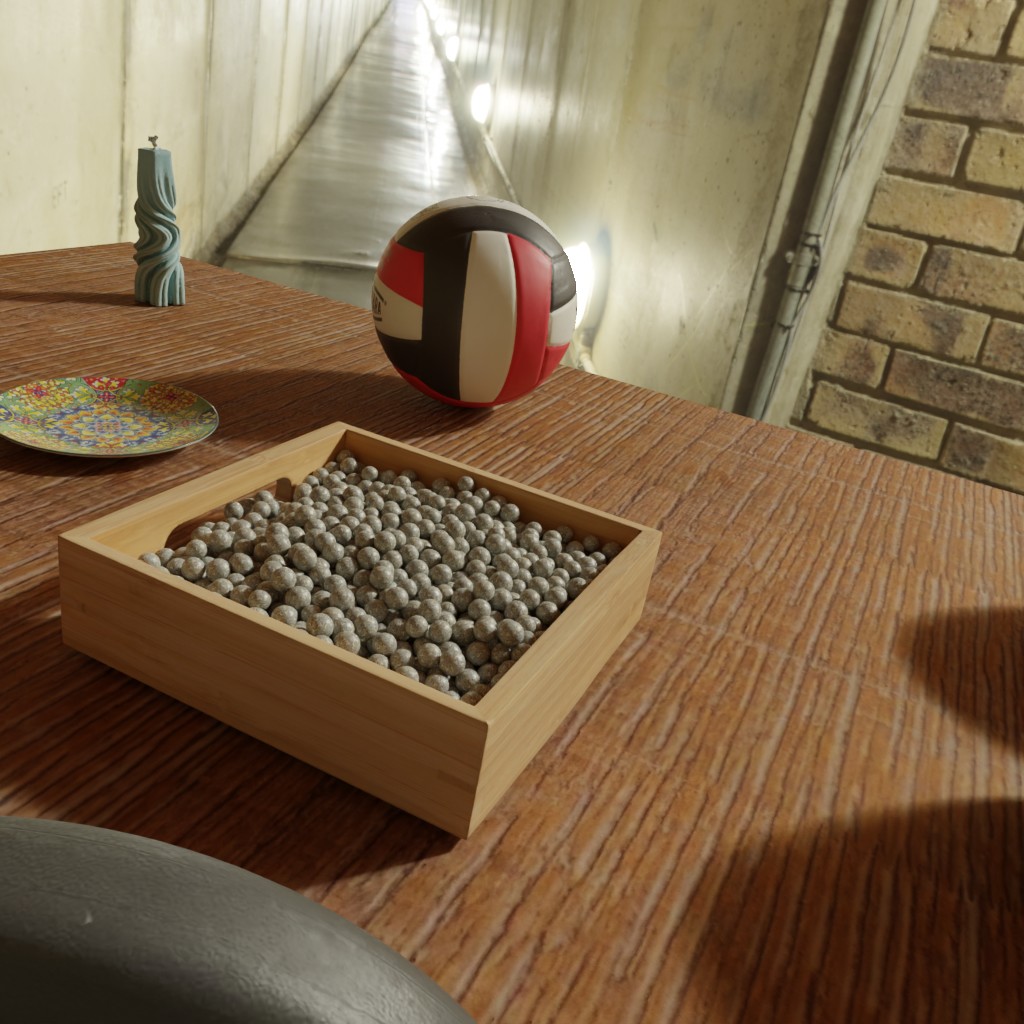}%
\includegraphics{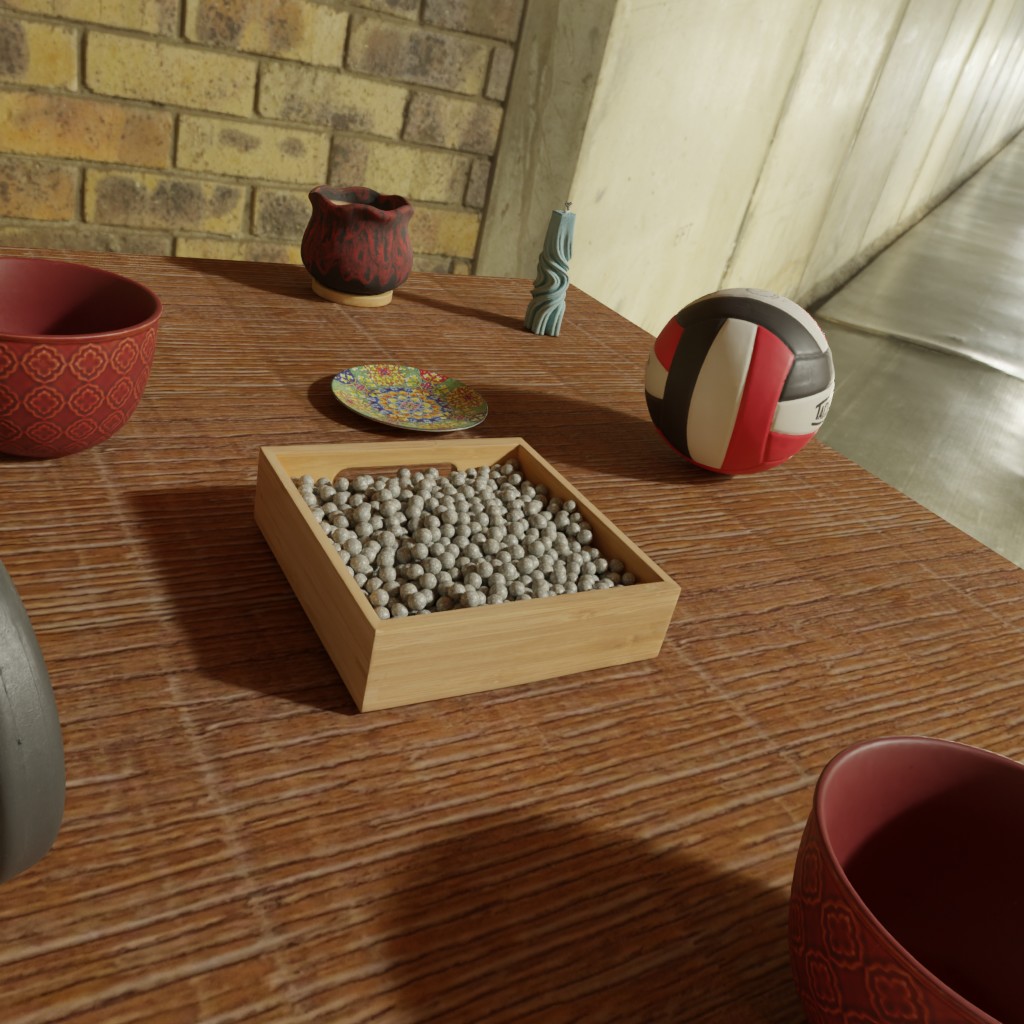}%
\includegraphics{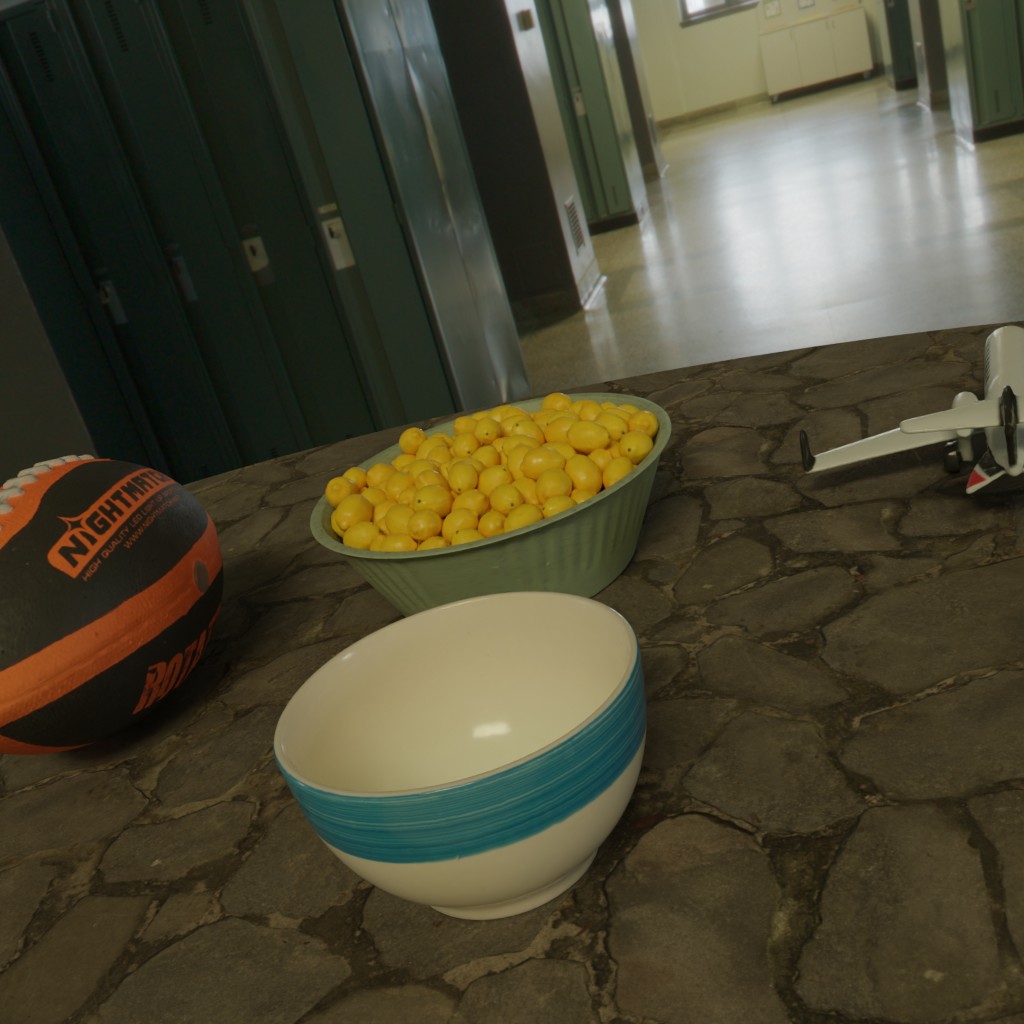}%
\includegraphics{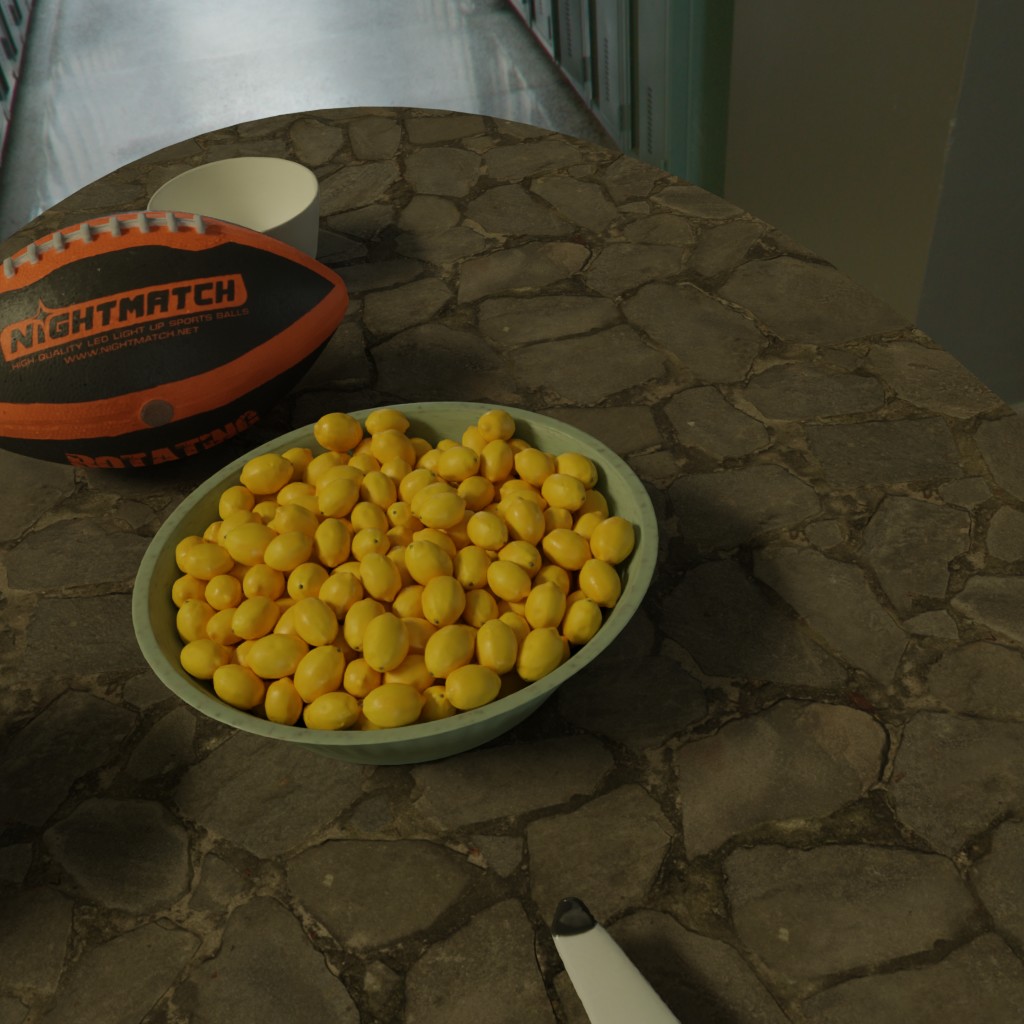}%
\includegraphics{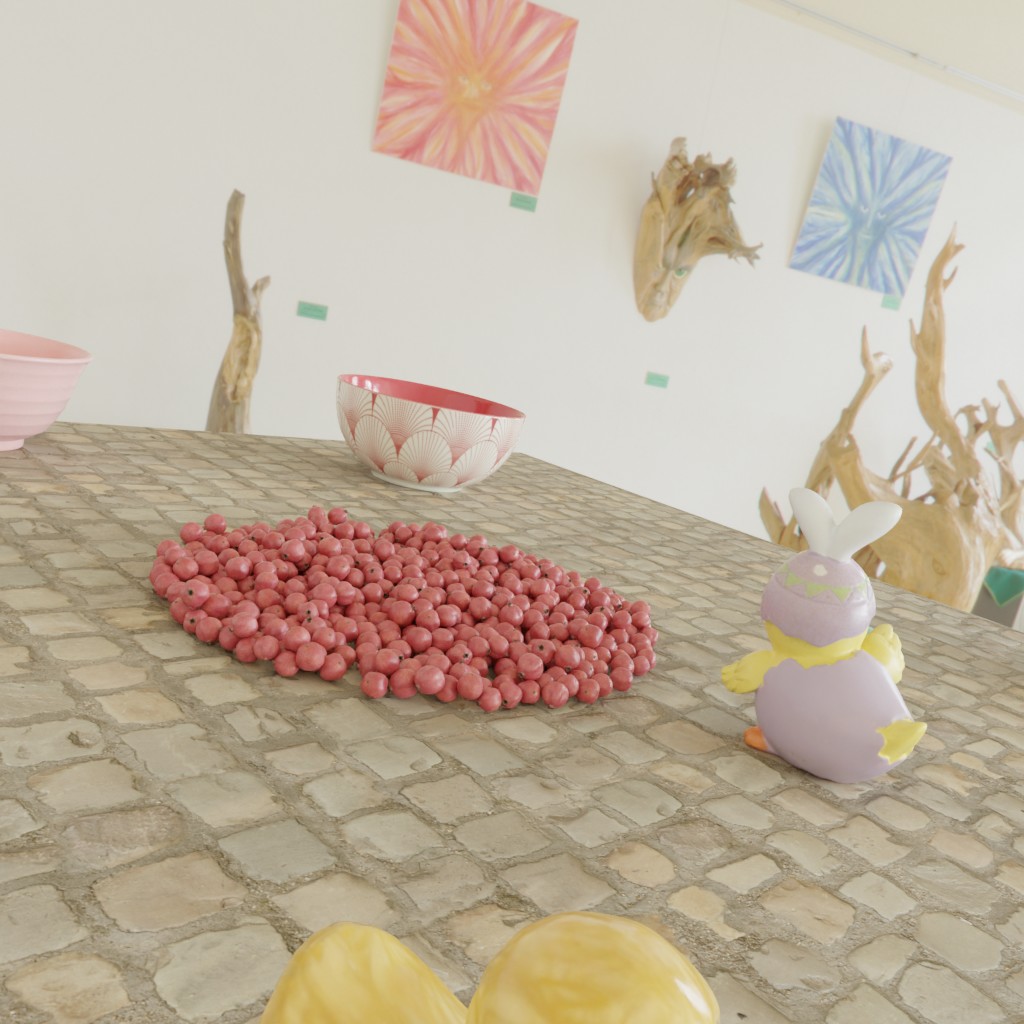}%
\includegraphics{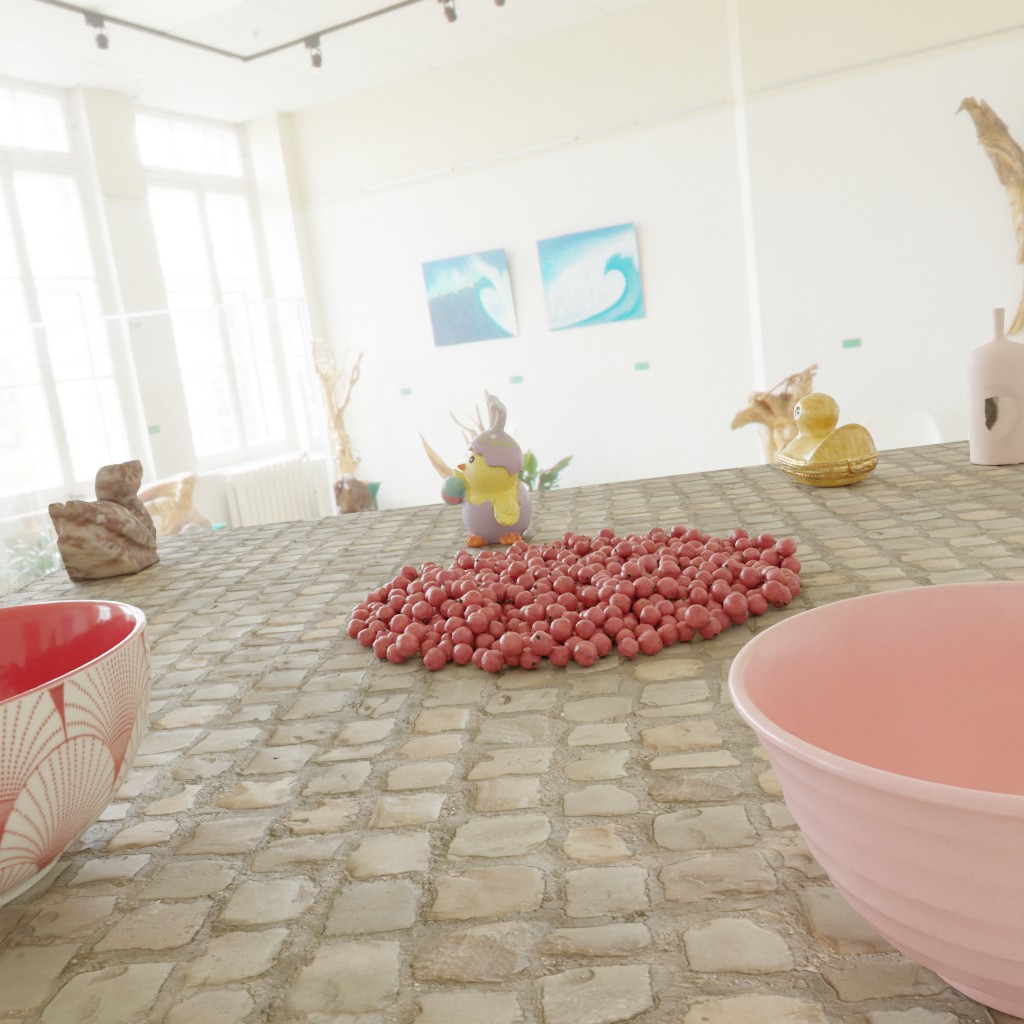}%
\includegraphics{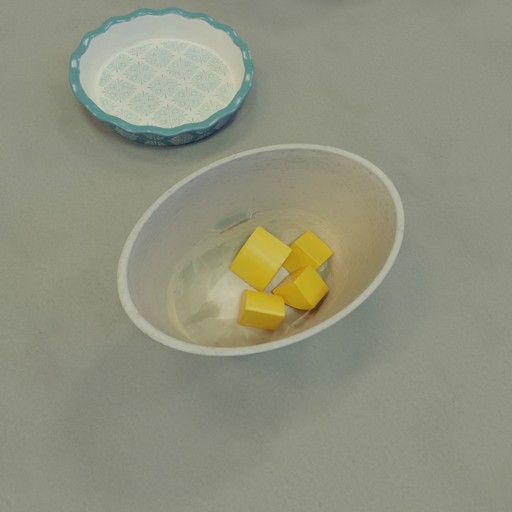}%
\includegraphics{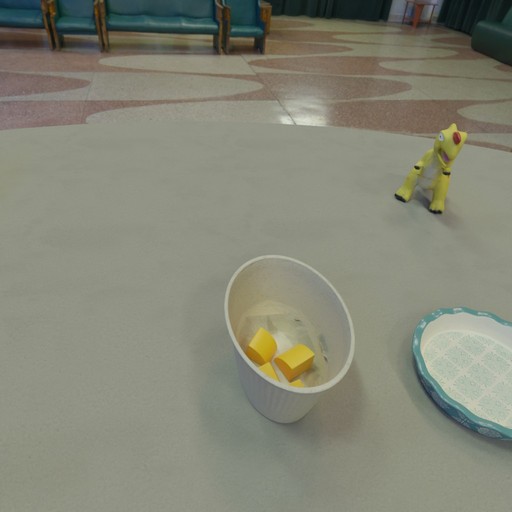}%
\includegraphics{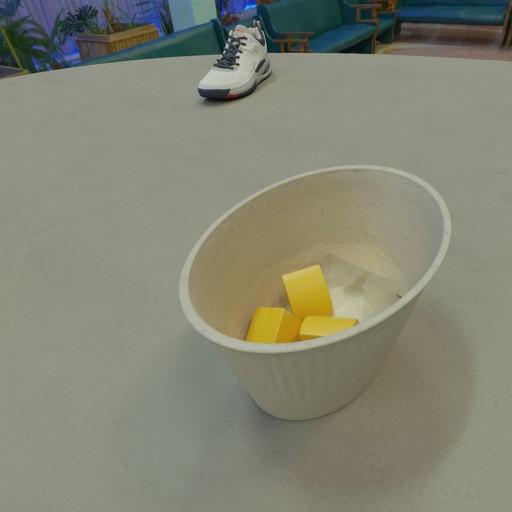}%
\includegraphics{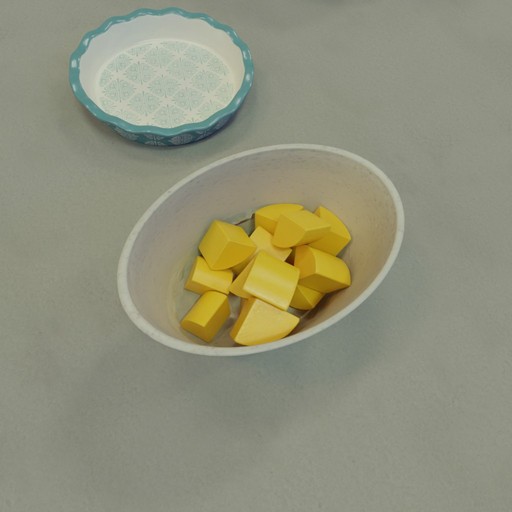}%
\includegraphics{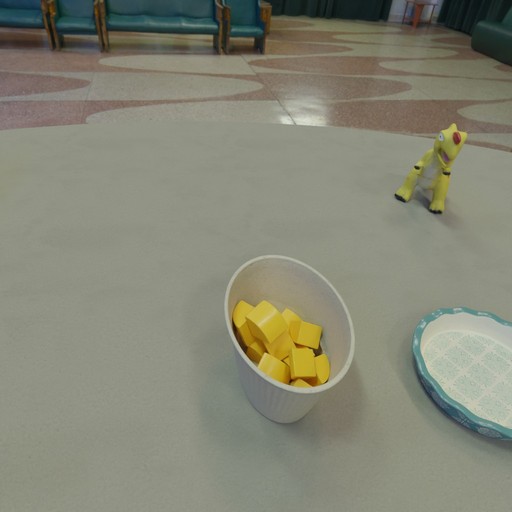}%
\includegraphics{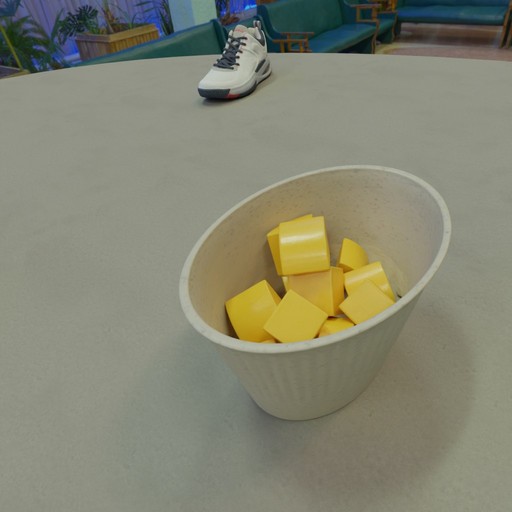}%
\includegraphics{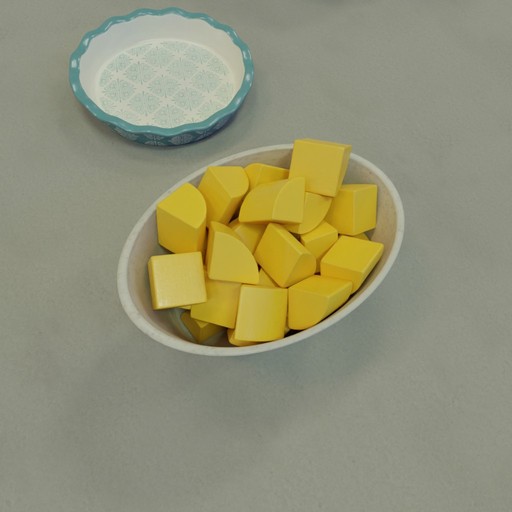}%
\includegraphics{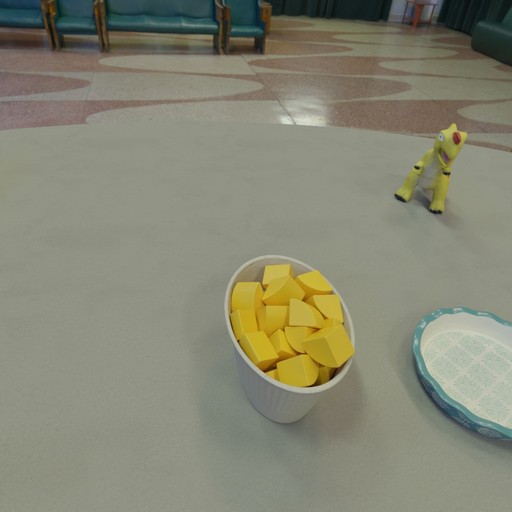}%
\includegraphics{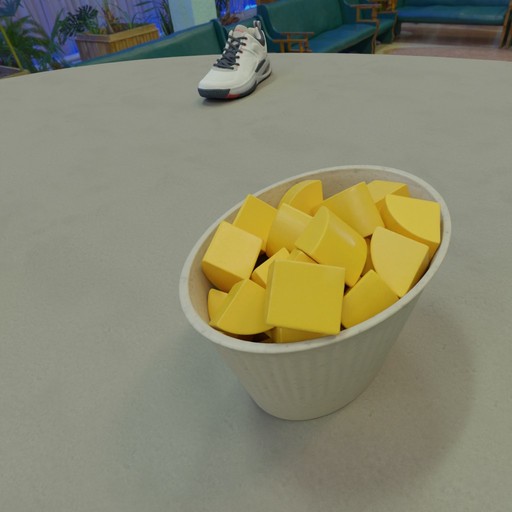}%
\includegraphics{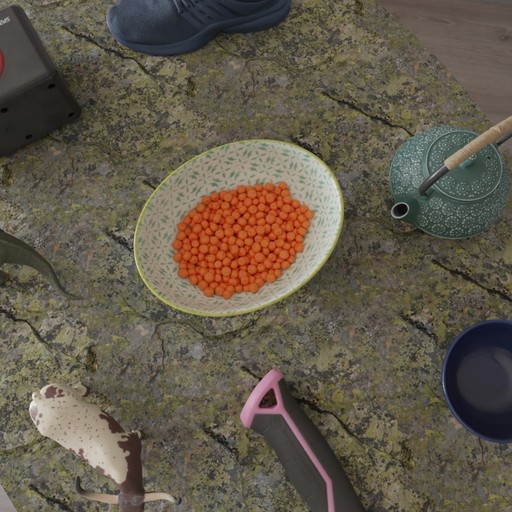}%
\includegraphics{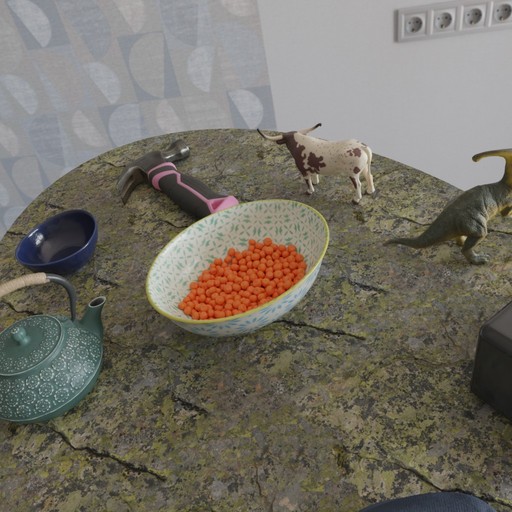}%
\includegraphics{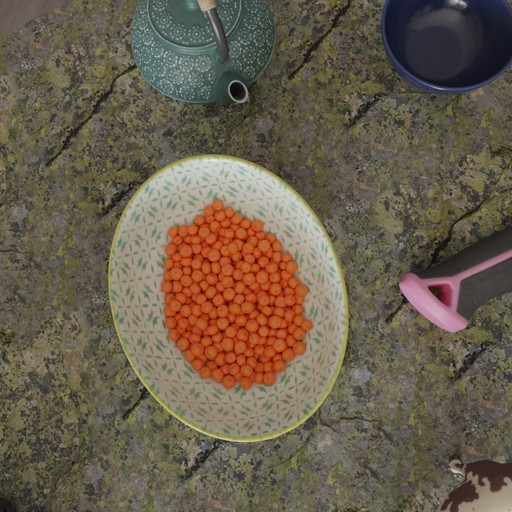}%
\includegraphics{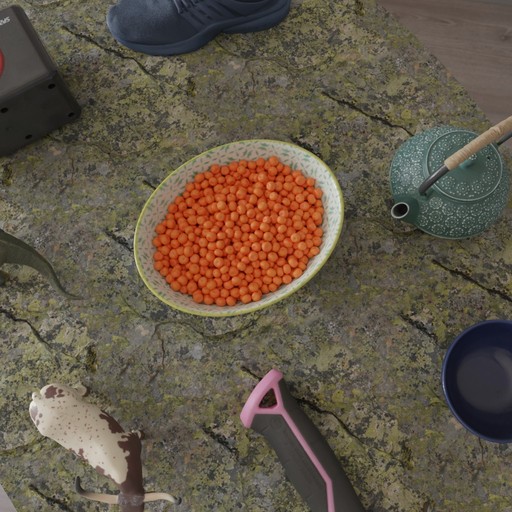}%
\includegraphics{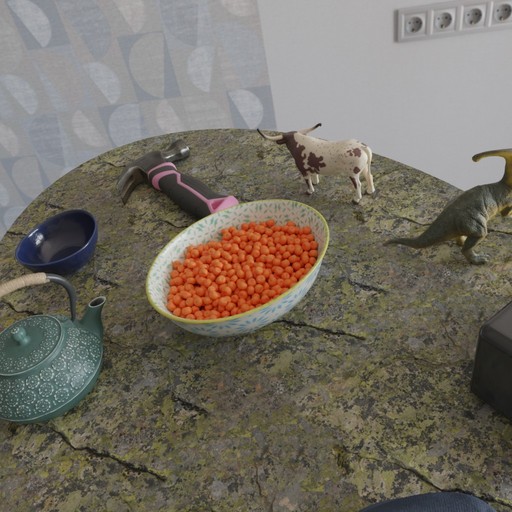}%
\includegraphics{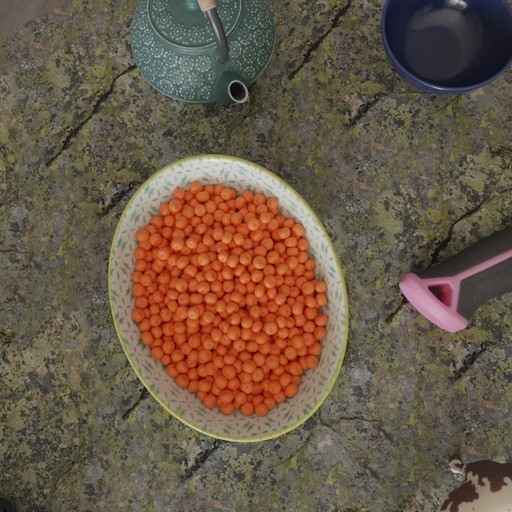}%
\includegraphics{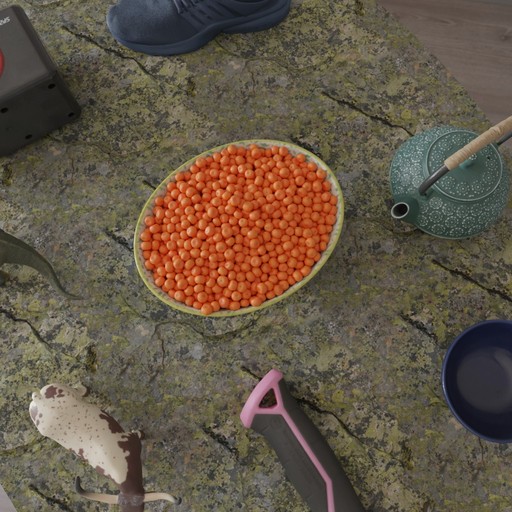}%
\includegraphics{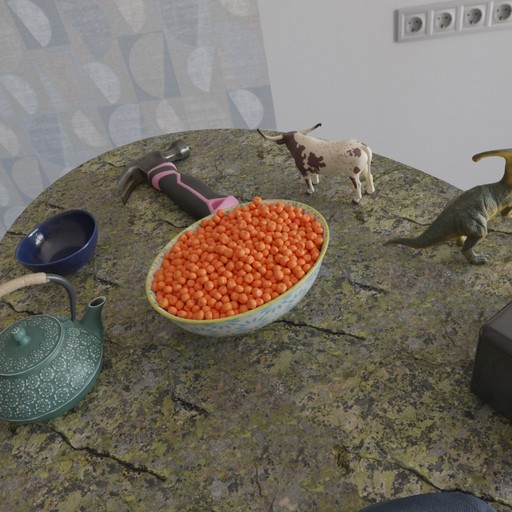}%
\includegraphics{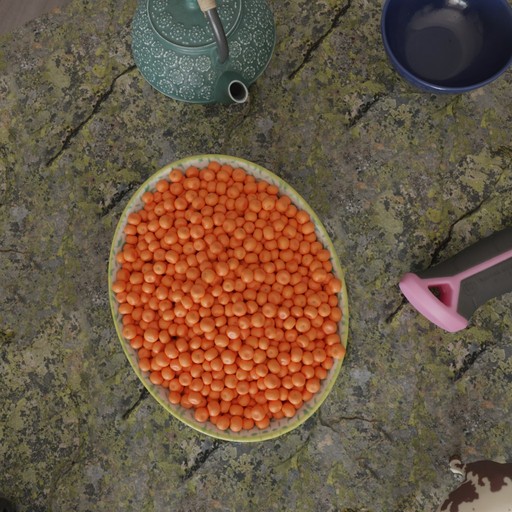}%
\includegraphics{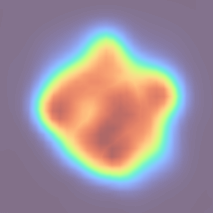}%
\includegraphics{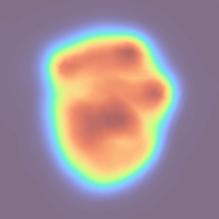}%
\includegraphics{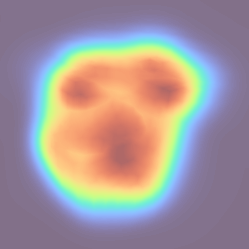}%
\includegraphics{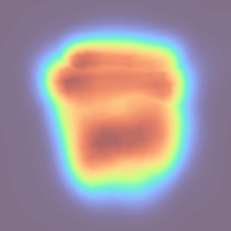}%
\includegraphics{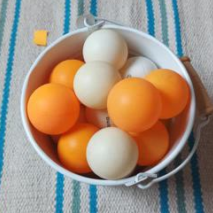}%
\includegraphics{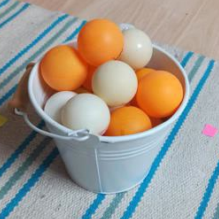}%
\includegraphics{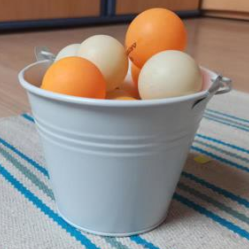}%
\includegraphics{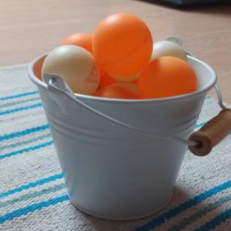}%
\includegraphics{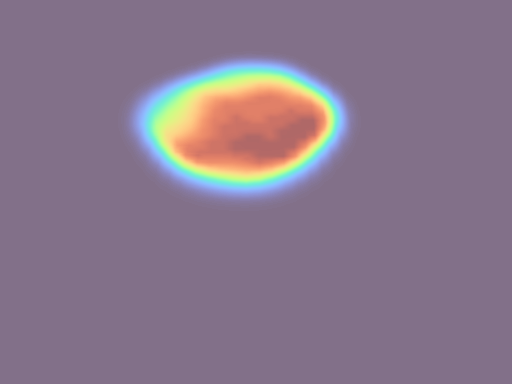}%
\includegraphics{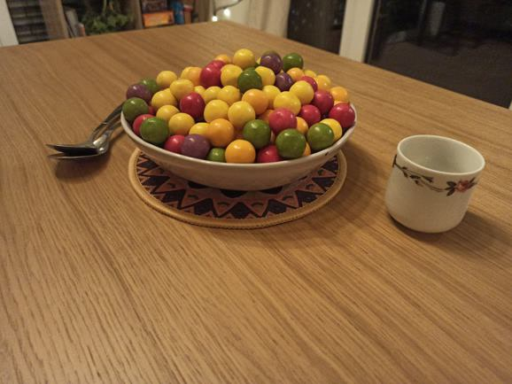}%
\includegraphics{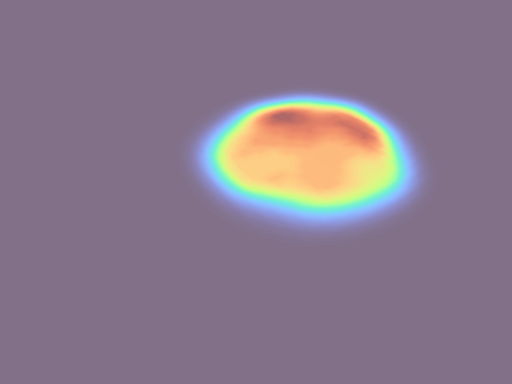}%
\includegraphics{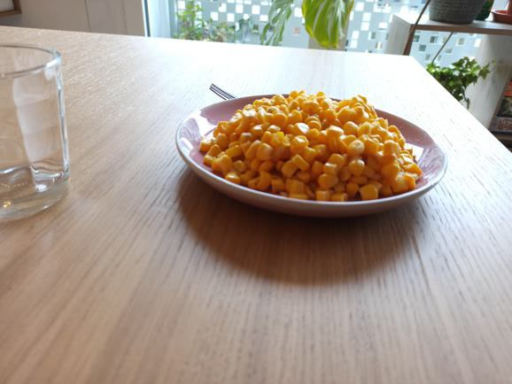}%
}

\end{document}